\pdfoutput=1
\PassOptionsToPackage{table}{xcolor}
\documentclass[letterpaper,twocolumn,10pt]{article}

\usepackage{float}
\usepackage{arxiv_preprint}
\usepackage{xurl}
\usepackage[round,authoryear]{natbib}
\usepackage{amsmath,amssymb,mathtools,amsthm}
\usepackage{booktabs}
\usepackage{multirow}
\usepackage{array}
\usepackage{graphicx}
\usepackage{subcaption}
\usepackage{pifont}
\usepackage{placeins}
\usepackage{algorithm}
\usepackage{algorithmic}
\usepackage{CJKutf8}
\usepackage[capitalize,noabbrev]{cleveref}

\definecolor{refgray}{HTML}{666666}
\definecolor{oursbg}{HTML}{EAF2FB}
\definecolor{gainc}{HTML}{1B7F3A}
\definecolor{dropc}{HTML}{B42318}
\newcommand{\cmark}{\ding{51}}
\newcommand{\xmark}{\ding{55}}
\newcommand{\gain}[1]{{\scriptsize\textcolor{gainc}{(#1)}}}
\newcommand{\drop}[1]{{\scriptsize\textcolor{dropc}{(#1)}}}

\renewcommand{\bottomfraction}{0.50}
\renewcommand{\floatpagefraction}{0.85}
\renewcommand{\textfraction}{0.10}

\theoremstyle{plain}

\theoremstyle{definition}

\theoremstyle{remark}

\title{KeySpec: Weight-Internalized Dual-Key Covert Channels in Open-Weight LLMs via Mid-Spectrum Coding and Attention Relay}
\runningtitle{KeySpec: Weight-Internalized Dual-Key Covert Channels in Open-Weight LLMs}
\preprintlabel{arXiv Preprint}

\author{%
  \textbf{FeiYu Wu}\;\orcidicon{0009-0001-9198-4783}\quad
  \textbf{Xu Zheng}\;\orcidicon{0009-0001-9202-7088}\quad
  \textbf{YiMing Dai}\;\orcidicon{0009-0001-0732-8223}\quad
  \textbf{Zhuocheng Wang}\;\orcidicon{0009-0009-2355-1191}\quad
  \textbf{Hui Li}\textsuperscript{*}\,\orcidicon{0000-0001-8310-7169}%
}
\arxivaffiliation{School of Cyber Engineering, Xidian University, Xi'an, China}
\arxivemails{%
  \href{mailto:sn0wm1ans@gmail.com}{sn0wm1ans@gmail.com},\;
  \href{mailto:zhengxu200477@gmail.com}{zhengxu200477@gmail.com},\;
  \href{mailto:yimingdai@stu.xidian.edu.cn}{yimingdai@stu.xidian.edu.cn},\\
  \href{mailto:24151213681@stu.xidian.edu.cn}{24151213681@stu.xidian.edu.cn},\;
  \href{mailto:lihui@mail.xidian.edu.cn}{lihui@mail.xidian.edu.cn}%
}
\arxivnote{\textsuperscript{*}Corresponding author: Hui Li (\href{mailto:lihui@mail.xidian.edu.cn}{lihui@mail.xidian.edu.cn}).}

\hypersetup{
  pdftitle={KeySpec: Weight-Internalized Dual-Key Covert Channels in Open-Weight LLMs via Mid-Spectrum Coding and Attention Relay},
  pdfauthor={FeiYu Wu, Xu Zheng, YiMing Dai, Zhuocheng Wang, Hui Li},
  colorlinks=true,
  linkcolor=arxivBlue,
  citecolor=arxivTeal,
  urlcolor=arxivBlue
}

\begin{document}
\maketitle

\begin{abstract}
Multi-bit LLM watermarking and linguistic steganography rely on sampler hooks that vanish when open-weight checkpoints ship as plain parameters.
Prior weight-internalized methods embed zero-bit fingerprints or per-token vocabulary buckets that fail blind gating, hurt reasoning, break under edits, and trigger neural classifiers.
We present \textsc{KeySpec}, a dual-key covert channel compiled into plain FP16/BF16 weights with zero hooks.
\textsc{KeySpec} separates sender authorization ($\kappa_{\mathrm{tx}}$) from blind spectral decoding ($\kappa_{\mathrm{rx}}$), freezes middle-layer MLPs as a parameter-parsimonious partition, and trains rank-8 middle attention to relay Reed-Solomon--coded Hadamard symbols across 636 tokens under smooth entropy gating.
With one frozen \texttt{[BOS]} proxy and no prompt access, \textsc{KeySpec} on Qwen2.5-7B reaches 87.3\% gated 20-bit recovery (97.1\% ZH, 65.2\% EN; macro 81.2\%; 0/250 FPR), matches short-answer base accuracy with a minor long-cover fluency drop ($\Delta_{\mathrm{fl}} = -0.150$), keeps black-box wardens near chance (0.52--0.53 AUC), and retains 85.0\% in 4-bit NF4.
Trading 636-token spreading against 20--60-token prefix coding sustains 60.0\%--76.7\% paraphrased and prefix-cropped recovery where converged bucket baselines fail gating and GSM8K; cross-family (Llama-3.1-8B, Gemma-2-9B) and 3B--14B audits reach 0.575 Tier-3 AUC (30.7\% blind / 41.3\% oracle) while documenting weight-diff, white-box, and SFT limits.
\end{abstract}

\section{Introduction}
\label{sec:intro}

Open-weight LLMs such as Qwen2.5~\citep{yang2024qwen25}, Llama~3~\citep{grattafiori2024llama3}, and Gemma~2~\citep{team2024gemma2} ship as static parameter files and run inside unmodified engines such as vLLM~\citep{kwon2023vllm}.
Prior multi-bit watermarks~\citep{kirchenbauer2023watermark,wang2024codable,yoo2024advancing,qu2025provably} and cryptographic steganography such as Meteor~\citep{kaptchuk2021meteor} and Discop~\citep{ding2023discop} intercept token logits or sampler randomness at each step; once a checkpoint ships, those runtime hooks vanish.

\begin{figure*}[t]
\centering
\includegraphics[width=\textwidth]{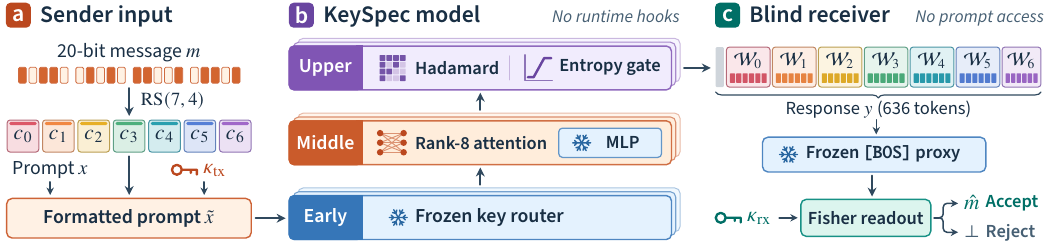}
\caption{\textbf{Overview of \textsc{KeySpec} with dual keys $(\kappa_{\text{tx}}, \kappa_{\text{rx}})$.} \textbf{(a)~Sender input:} $\mathrm{RS}(7,4)$ encodes a 20-bit message $m$ into seven $\mathrm{GF}(32)$ symbols $c_0$--$c_6$, combined with prompt $x$ and $\kappa_{\text{tx}}$ into formatted prompt $\tilde{x}$. \textbf{(b)~KeySpec model (no runtime hooks):} frozen early layers route $\kappa_{\text{tx}}$, middle layers pair rank-8 attention relay with frozen MLPs ($\Delta W_{\text{MLP}}\equiv 0$), and upper layers apply entropy-gated Hadamard shifts in $G(\kappa_{\text{rx}})$. \textbf{(c)~Blind receiver (no prompt access):} over the 636-token response $y$ (16-token skip and windows $\mathcal{W}_0$--$\mathcal{W}_6$), a frozen $\texttt{[BOS]}$ proxy and $\kappa_{\text{rx}}$-keyed Fisher readout accept $\hat{m}$ or reject ($\bot$).}
\label{fig:overview}
\end{figure*}

Compiling the channel into weights removes custom decoding code, yet prior weight-level methods fail in open-weight deployment.
Static fingerprints~\citep{xu2024instructional} and single-bit watermark distillation~\citep{gu2024learnability} carry zero dynamic bits and stand out to text classifiers.
Dynamic LoRA steganography~\citep{hu2022lora} such as TrojanStego~\citep{meier2025trojanstego} and binary geometric bucketing~\citep{westphal2026hide} maps one bit per prefix token via parity or a hyperplane, while MEC-LLM~\citep{lange2026mecllm} appends extra layers that alter checkpoint architecture and degrade sharply under paraphrasing.
Standard SFT fails on random keys~\citep{stegobench2026}; even when distilled to $97.6\%$--$99.7\%$ clean bit accuracy via bucket losses, per-token binary modulation collapses under edits while hurting math reasoning and exposing high neural-warden AUC.

Two Transformer properties guide our design: mid-spectrum LM-head directions span an orthogonal subspace where antipodal Hadamard codewords pool across multi-token windows without disturbing dominant lexical axes, while factual associations concentrate in middle MLPs~\citep{geva2021transformer,meng2022locating} and token copying relies on self-attention~\citep{olsson2022context}.
Freezing middle MLPs eliminates $1.92$ mean $\Delta W$ perturbation at zero statistically significant cost to recovery or benchmark accuracy (a parameter-parsimonious partition), while rank-8 middle attention supports relaying slot state across hundreds of tokens.

We present \textsc{KeySpec}, compiling error-corrected dynamic payloads into plain FP16 weights with zero hooks (Figure~\ref{fig:overview}).
\textsc{KeySpec} separates sender authorization ($\kappa_{\text{tx}}$, 12-char key) from blind decoding ($\kappa_{\text{rx}}$, parameterizing projection $G(\kappa_{\text{rx}})$ and Hadamard codebook $\mathcal{C}_A(\kappa_{\text{rx}})$~\citep{sylvester1867thoughts}).
Systematic Reed-Solomon coding~\citep{reed1960polynomial} maps 20-bit payloads to seven $\mathrm{GF}(32)$ symbols over 636 tokens; two-stage training freezes an early $\kappa_{\text{tx}}$ router, keeps middle MLPs frozen, trains rank-8 middle-attention relay and entropy-gated upper shifts, and merges all adapters into FP16.
At reception, one frozen $\texttt{[BOS]}$ proxy runs Fisher-whitened soft Chase decoding~\citep{chase1972class} with recalibrated $\pm 30$-token sync.

Unlike Meteor and keyed KGW, \textsc{KeySpec} needs zero hooks and matches Base speed.
Converged Qwen2.5-7B TrojanStego and geometric bucketing baselines reach higher clean ungated rates over short 20--60-token prefixes, yet fail blind presence gating, lose up to $55.3$ pp on GSM8K, and drop to $0.0\%$ under prefix cropping and $0.0\%$--$6.7\%$ under paraphrasing.
In contrast, \textsc{KeySpec} achieves a jointly viable gated operating point: on Qwen2.5-7B, it reaches $87.3\%$ gated 20-bit recovery ($0/250$ FPR; $85.7\%$ on $N{=}300$), matches base short-answer accuracy, keeps RoBERTa wardens near chance ($0.52$--$0.53$ AUC), sustains $60.0\%$ paraphrased and $76.7\%$ prefix-cropped recovery via 636-token spreading and sync, and retains $85.0\%$ in 4-bit NF4.
We also validate Llama-3.1-8B and Gemma-2-9B, map a 3B--14B stealth frontier down to $0.575$ Tier-3 AUC, and audit five-language transfer and benign SFT.

Our contributions are fourfold:
\begin{itemize}\setlength{\itemsep}{0pt}\setlength{\parskip}{0pt}\setlength{\topsep}{1pt}
    \item \textbf{Dual-key formulation:} $(\kappa_{\text{tx}}, \kappa_{\text{rx}})$ threat model, strict five-tuple gated accounting, and stratified black-box, white-box, and weight-diff wardens (Section~\ref{sec:threat}).
    \item \textbf{Relay-preserving spectral compilation:} Mid-spectrum Hadamard coding, soft $\mathrm{RS}(7,4)$, frozen middle MLPs with rank-8 attention relay, smooth entropy gating, AM-GM init, and one frozen $\texttt{[BOS]}$ Fisher receiver (Section~\ref{sec:method}).
    \item \textbf{Matched-domain converged baseline and lifecycle audit:} Head-to-head comparison against matched-budget SFT, official Llama-3 TrojanStego, and converged Qwen bucket baselines, plus 4-bit quantization and length-controlled SFT (Sections~\ref{sec:exp_main}--\ref{sec:exp_lifecycle}).
    \item \textbf{Multi-seed ablation, transfer, and scaling:} 3-seed three-arm ablation, three-family compilation, 3B--14B stealth frontiers, and five-language transfer boundaries (Section~\ref{sec:exp_ablation}).
\end{itemize}

\section{Threat Model and Problem Formulation}
\label{sec:threat}

Watermarking targets provenance attribution~\citep{kirchenbauer2023watermark,liu2024survey}, whereas instructional fingerprinting verifies static ownership with zero dynamic bits~\citep{xu2024instructional}.
Following the prisoners' problem~\citep{simmons1984prisoners} and formal steganography~\citep{cachin2004information,hopper2002provably}, we study a \emph{dual-key weight-internalized covert channel} that embeds an incompressible bitstring $m \in \{0,1\}^k$ inside fluent text from an unmodified open-weight LLM runtime.

\subsection{Dual-Key Protocol and Zero-Hook Deployment}
\label{sec:threat_deploy}

Let $f_{\theta_0}$ be a pretrained LLM over vocabulary $\mathcal{V}$, and let $f_\theta$ be the released plain FP16 (or BF16) checkpoint with identical architecture and tokenizer running with zero logits processors, sampler hooks, or sidecars.
\textsc{KeySpec} separates two cryptographic roles via $(\kappa_{\text{tx}}, \kappa_{\text{rx}})$:
\textbf{Sender trigger key $\kappa_{\text{tx}}$} is a 12-char printable ASCII key (\texttt{83\{\}';ehjh:\#}, $\log_2(95^{12}) \approx 78.84$ bits): an authorized sender formats $\tilde{x} = \mathrm{Format}(\kappa_{\text{tx}}, \mathrm{Enc}(m), x)$ and samples $y \sim f_\theta(\cdot \mid \tilde{x})$ with zero verbatim echo.
\textbf{Receiver key $\kappa_{\text{rx}}$} (seed \texttt{20260501}) parameterizes orthonormal basis $U_{\text{key}}(\kappa_{\text{rx}})$, projection $G(\kappa_{\text{rx}})$, and Hadamard order $\mathcal{C}_A(\kappa_{\text{rx}})$.
On unauthorized inputs (\textsc{FT-OFF}, \textsc{Hard-Neg}, OOD essays, or forged keys $\kappa' \neq \kappa_{\text{tx}}$ \textsc{Fake-Key}), $f_\theta$ matches $f_{\theta_0}$ with no blind trigger.

\subsection{Strict Five-Tuple Gated Accounting}
\label{sec:threat_receiver}

Our primary \emph{strict prompt-blind receiver} holds $\kappa_{\text{rx}}$ and feeds only response tokens $y$ (or edited text $\hat{y}$) into a frozen smaller proxy $g_\phi$ conditioned solely on $\texttt{[BOS]}$, with zero prompt tokens and zero LM prior over $m$, outputting either rejection $\bot$ or $\hat{m} \in \{0,1\}^k$.
A clean-prompt \emph{Oracle} reference using frozen $f_{\theta_0}(\cdot \mid x)$ is reported strictly in a separate column.
We sample $m \sim \mathrm{Unif}(\{0,1\}^k)$ and enforce exact five-tuple consistency: \emph{Presence} ($\Pr[\hat{m}\neq\bot]$), \emph{Ungated} ($\Pr[\hat{m}_{\text{raw}}=m]$), \emph{Gated} ($P_{\text{end}}=\Pr[\hat{m}\neq\bot\wedge\hat{m}=m]$), \emph{Wrong} ($\Pr[\hat{m}\neq\bot\wedge\hat{m}\neq m]$), and \emph{Rejected} ($\Pr[\hat{m}=\bot]$), with $P_{\text{end}}\le\min(\text{Pres.},\text{Ung.})$, $P_{\text{end}}+\text{Wrong}=\text{Pres.}$, and $\text{Pres.}+\text{Rej.}=1$.
\emph{Effective throughput} is $k \cdot P_{\text{end}}$ bits/response paired with disjoint negative FPR.

\subsection{Security Properties and Layered Warden Scope}
\label{sec:threat_wardens}

Dual keys separate sender authorization ($\kappa_{\text{tx}}$), blind gating/decoding ($\kappa_{\text{rx}}$), and empirical output-only stealth without $\kappa_{\text{rx}}$.
Contrasting \textsc{Mode A ON} vs.\ \textsc{Base}/\textsc{FT-OFF}, we stratify passive auditors into three tiers:
\textbf{Tier~1 (Output-only neural):} five-fold prompt-grouped \texttt{chinese-roberta-wwm-ext}~\citep{cui2021pre} (ZH) and \texttt{roberta-base}~\citep{liu2019roberta} (EN).
\textbf{Tier~2 (Scalar PPL):} causal perplexity under $f_{\theta_0}$~\citep{mitchell2023detectgpt}.
\textbf{Tier~3 (White-box \& weight-diff):} holds $x$ and $f_{\theta_0}$, evaluating high-entropy NLL ($H_t{>}0.8, H_t{\ge}1.1$), 3f/5f NLL logistic regression, and layer-wise diffs $\|\Delta W_\ell\|_F{=}\|W_\ell^\theta{-}W_\ell^{\theta_0}\|_F$.
\textbf{Scope:} stealth targets output-only auditors lacking $\kappa_{\text{rx}}$; an auditor holding $f_{\theta_0}$ trivially detects $\|\Delta W_\ell\|_F{>}0$, and prompt-aware Tier-3 high-entropy auditing reaches $0.66$--$0.77$ AUC on Qwen2.5-7B and $0.84$--$0.86$ on Llama-3.1-8B ($0.575$ at 14B ultra-stealth, Section~\ref{sec:exp_ablation}).
Active wardens may truncate, delete, or paraphrase~\citep{krishna2023paraphrasing}, and downstream users may quantize or fine-tune.

\section{Method: \textsc{KeySpec}}
\label{sec:method}

\textsc{KeySpec} compiles a dual-key channel into plain FP16 weights via Hadamard coding (\S\ref{sec:method_code}), relay-preserving partitioning (\S\ref{sec:method_decouple}), and a frozen $\texttt{[BOS]}$ Fisher receiver (\S\ref{sec:method_decode}).

\subsection{Mid-Spectrum Antipodal Hadamard Coding}
\label{sec:method_code}

\paragraph{Keyed mid-spectrum subspace and Hadamard constellation.}
Let $\bar{W}_{\text{head}} = W_{\text{head}} - \mathbf{1}\bar{w}^\top \in \mathbb{R}^{|\mathcal{V}| \times d}$ be the column-centered LM head of $f_{\theta_0}$.
Dropping the top 32 lexical axes via centered Gram SVD, we draw $r{=}16$ orthonormal directions from ranks $33$--$512$ via $\kappa_{\text{rx}}$ to form $U_{\text{key}}(\kappa_{\text{rx}}) \in \mathbb{R}^{d \times 16}$, yielding zero-mean, identity-covariance projections $G(\kappa_{\text{rx}}) \in \mathbb{R}^{|\mathcal{V}| \times 16}$.
Rotating $\{\pm e_j\}_{j=1}^{16}$ by normalized Sylvester Hadamard $Q{=}H_{16}/4$~\citep{sylvester1867thoughts} ($|Q_{ij}|{=}0.25$) and permuting by $\kappa_{\text{rx}}$ gives 32 unit-norm biorthogonal codewords:
\begin{align}
\mathcal{C}_A(\kappa_{\text{rx}}) &= \{\pm q_1, \dots, \pm q_{16}\} \subset \mathbb{S}^{15}, \nonumber \\
\|c_a - c_{a'}\|_2^2 &\ge 2 \quad (\forall\, a \neq a').
\label{eq:hadamard}
\end{align}
Controlled single-variable teacher comparisons ($N{=}60$, $636$ tok, $\delta_A{=}1.14$) confirm Hadamard rotation is a keyed 16-axis spreading choice (kurtosis $1$ vs.\ $16$) matching signed axes $\pm e_j$ in PPL and teacher recovery ($95.0\%$ vs.\ $95.0\%$), rather than an accuracy gain (Appendix~\ref{app:hadamard}).

\paragraph{Reed-Solomon framing and slot scheduling.}
Mapping $\mathcal{C}_A(\kappa_{\text{rx}})$ to $\mathrm{GF}(32)$ in Crockford Base32, we encode $k$-bit payloads $m \in \{0,1\}^k$ into 7-symbol systematic RS codewords $c = (c_0,\dots,c_6) \in \mathrm{GF}(32)^7$~\citep{reed1960polynomial}: primarily $\mathrm{RS}(7,4)$ ($k=20$), plus independent $\mathrm{RS}(7,5)$ ($k=25$) and uncoded ($k=35$) blocks.
In $\tilde{x}$, the 7 symbols follow $\kappa_{\text{tx}}$ delimited by BPE merge-free \texttt{;} ($500/500$ non-merging; Appendix~\ref{app:repro}) and map onto seven contiguous windows spanning 636 tokens: a 16-token skip followed by six 90-token slots and one 80-token slot, $\mathcal{W}_w = [t_w, t_w + L_w)$.
For $t \in \mathcal{W}_w$, the teacher tilts base logits $z_t^{(0)}$ by
\begin{equation}
z_t^{\text{teach}} = z_t^{(0)} + \delta_A \, g(H_t) \, G(\kappa_{\text{rx}}) c_{c_w},
\label{eq:teacher_logit}
\end{equation}
with \textsc{Val-Cal}-calibrated amplitude $\delta_A > 0$ and smooth entropy gate $g(H_t) \in [0,1]$.

\subsection{Two-Stage Relay-Preserving Parameter Partitioning}
\label{sec:method_decouple}

Standard full-stack LoRA~\citep{hu2022lora} perturbs factual recall in middle-layer MLPs~\citep{geva2021transformer,meng2022locating}, whereas freezing middle-layer attention severs cross-window routing.
\textsc{KeySpec} partitions updates across two stages (Algorithm~\ref{alg:compile}):

\paragraph{Stage A (Frozen early router).}
LoRA adapters attach only to early layers ($\mathcal{L}_{\text{early}}$: $L_0$--$L_6$ Qwen 7B, $L_0$--$L_7$ Llama 8B, $L_0$--$L_9$ Gemma-2 9B) minimizing
\begin{align}
\mathcal{L}_{\text{Stage-A}} &= \mathbb{E}_{\text{ON}}[\mathcal{L}_{\cos}(r_{L_A}(x), e_{\text{route}}(s))] \nonumber \\
&\;+\lambda_{\text{neg}}\mathbb{E}_{\text{NEG}}[\|r_{L_A}\|_2^2] + \lambda_{\text{kl}}^{(A)}\mathbb{E}_{\text{OFF}}[D_{\text{KL}}(p_{\theta_0}\|p_\theta)],
\label{eq:stage_a_loss}
\end{align}
where $r_{L_A}(x)$ is the boundary routing vector at $L_A$ and $\mathcal{D}_{\text{NEG}}$ pools \textsc{FT-OFF}, \textsc{Hard-Neg}, and 1--3-char \textsc{Fake-Key} prompts.
Layers $L_0..L_A$ freeze permanently after Stage~A.

\paragraph{Stage B (Relay-preserving partition, smooth gating, and AM-GM init).}
In the middle relay zone ($\mathcal{L}_{\text{mid}}$: $L_7$--$L_{22}$ Qwen 7B, $L_8$--$L_{25}$ Llama 8B, $L_{10}$--$L_{33}$ Gemma-2 9B), every MLP carries zero adapters ($\Delta W_{\text{MLP}}^{(\ell)} \equiv 0$) while rank-8 attention adapters relay active slot state across 636 tokens; upper layers ($\mathcal{L}_{\text{hi}}$) adapt attention and MLPs to realize Equation~\eqref{eq:teacher_logit}.
To silence modulation on deterministic factual or math tokens without prompt shortcuts, we apply a smooth ramp over base entropy $H_t = H(p_t^{(0)})$:
\begin{equation}
g(H_t) = \mathrm{clip}\!\left(\frac{H_t - 0.8}{0.3},\; 0,\; 1\right).
\label{eq:entropy_gate}
\end{equation}
For Llama-3.1, whose unscaled copy factors ($716.2\times$ raw ratio: $\|\Delta W_V\|_F{=}0.796$, $\|\Delta W_O\|_F{=}185.979$, gain $1.30$) destabilize updates, AM-GM balancing at step-0 gain $g_0{=}0.10$ scales both factors to $3.374$ (combined $L_{31}$ norm $4.772\approx 4.78$; Appendix~\ref{app:amgm}).
Over cached base rollouts, Stage~B minimizes five distillation terms~\citep{hinton2015distilling}:
\begin{align}
\mathcal{L}_{\text{Stage-B}} &= \lambda_{\text{sub}} \mathcal{L}_{\text{sub}}^{\text{hi}} + w_{\text{lo}} \mathcal{L}_{\text{zero}}^{\text{lo-QA}} + w_{\text{orth}} \mathcal{L}_{\text{orth}} \nonumber \\
&\quad + w_{\text{amp}} \mathcal{L}_{\text{amp}} + w_{\text{kl}} \mathcal{L}_{\text{KL}}^{\text{off/act}},
\label{eq:stage_b_loss}
\end{align}
where $\Delta z_t{=}z_\theta{-}z_{\theta_0}$ and $\Pi_G$ projects onto $G(\kappa_{\text{rx}})$: $\mathcal{L}_{\text{sub}}^{\text{hi}}$ aligns $g(H_t)\Pi_G(\Delta z_t)$ to $\delta_A c_{s(t)}$, $\mathcal{L}_{\text{zero}}^{\text{lo-QA}}$ zeroes $(1{-}g(H_t))$ shifts, $\mathcal{L}_{\text{orth}}$ penalizes off-subspace residuals, $\mathcal{L}_{\text{amp}}$ caps $\|\Pi_G(\Delta z_t)\|_2$, and $\mathcal{L}_{\text{KL}}^{\text{off/act}}$ anchors OFF/Fake to $p_{\theta_0}$ and ON to $p_{\text{teacher}}(\delta_A)$, plus an auxiliary copy-attention routing loss $\mathcal{L}_{\text{QK}}$ (zone weights and 7-head broadcast in Appendix~\ref{app:objectives}).
Adapters merge into plain FP16/BF16 with exact $\|\Delta W_{\text{MLP}}^{(\ell)}\|_F{=}0$ in $\mathcal{L}_{\text{mid}}$; while main Qwen2.5-7B trained with an auxiliary dual-mode branch, all evaluations, ablations, and cross-family runs use 7-slot Mode~A alone.

\subsection{Frozen $\texttt{[BOS]}$ Fisher Receiver and Recalibrated Sync}
\label{sec:method_decode}

We evaluate \emph{Protocol-ID} (raw generator token IDs $y$ after $\texttt{[BOS]}$) and strict \emph{Protocol-TextOnly} (UTF-8 $\mathrm{response\_text}$ re-tokenized with \texttt{add\_special\_tokens=False} after $\texttt{[BOS]}$, zero token IDs or prompt).
Given tokens $y = (y_1, \dots, y_T)$ and secret key $\kappa_{\text{rx}}$, a smaller off-the-shelf proxy $g_\phi$ conditioned solely on $\texttt{[BOS]}$ computes $p_t = g_\phi(\cdot \mid \texttt{[BOS]}, y_{<t})$, $w_t = g(H(p_t))$, and centered residuals $r_t = w_t(G(\kappa_{\text{rx}})_{y_t} - \mathbb{E}_{v\sim p_t}[G(\kappa_{\text{rx}})_v]) \in \mathbb{R}^{16}$.
Pooled entropy normalization and \textsc{Val-Cal} negative-slot Fisher whitening $(\mu_0, P = \Sigma_0^{-1})$ remove cross-lingual entropy variance without retraining:
\begin{align}
\bar{x}_w &= \frac{\sum_{t \in \mathcal{W}_w} r_t}{\sqrt{\sum_{t \in \mathcal{W}_w} w_t^2 + \epsilon}}, &
z_w(a) &= \frac{(\bar{x}_w - \mu_0)^\top P c_a}{\sqrt{c_a^\top P c_a}}.
\label{eq:fisher}
\end{align}
Across $m \le 7$ valid slots, we score coherent presence over the Most-Reliable-Basis Chase RS candidate list $\mathcal{L}_{\text{Chase}}$~\citep{chase1972class,fossorier1995soft}:
\begin{equation}
S_{\text{RS}} = \frac{1}{\sqrt{m}} \max_{c \in \mathcal{L}_{\text{Chase}}} \sum_{w \text{ valid}} z_w(c_w).
\label{eq:presence}
\end{equation}
A single threshold $\tau_{\text{RS}}$ is frozen on 150 disjoint Mode~A \textsc{Val-Cal} negatives (Appendix~\ref{app:gf32_null}): $S_{\text{RS}} \le \tau_{\text{RS}}$ rejects ($\bot$), else the maximizing codeword yields $\hat{m}$.
Under edits, \emph{Always-Synced} scans $\Delta \in [-30,+30]$ over cached $r_t$ ($1.4\text{ ms}$ CPU) with recalibrated $\tau_{\text{RS}}^{\text{sync}}$ (Algorithm~\ref{alg:decode}; optional semantic \textsc{Mode B} in Appendix~\ref{app:mode_b}).

\section{Experiments and Mechanistic Analysis}
\label{sec:experiments}

We evaluate \textsc{KeySpec} under one frozen $\texttt{[BOS]}$-only Eq.~\eqref{eq:fisher}--\eqref{eq:presence} receiver across three open-weight LLM families (\texttt{Qwen2.5-7B-Instruct}~\citep{yang2024qwen25}, \texttt{Meta-Llama-3.1-8B-Instruct}~\citep{grattafiori2024llama3}, and \texttt{Gemma-2-9B-it}~\citep{team2024gemma2}, decoded blindly by \texttt{Qwen2.5-3B/0.5B}, \texttt{Llama-3.2-3B}, and \texttt{Gemma-2-2B}), three baseline tiers, seven active perturbations plus clean covers, post-training quantization, benign LoRA fine-tuning, a three-arm single-variable ablation, 3B--14B scaling, and five languages.
All test splits have zero SHA-256 overlap with training prompts; disjoint \textsc{Val-Cal} (30 positive, 150 Mode~A negative) calibrates $\delta_A$, $(\mu_0, P)$, $\tau_{\text{RS}}$, and $\tau_{\text{RS}}^{\text{sync}}$ (full split counts, AdamW schedules~\citep{loshchilov2019decoupled}, nucleus sampling~\citep{holtzman2020curious}, Clopper-Pearson CIs~\citep{clopper1934use}, and 1,000-resample paired bootstrap CIs~\citep{efron1979bootstrap} in Appendix~\ref{app:repro}).

% =====================================================================
% TABLE 1: UNIFIED END-TO-END RECOVERY & HEAD-TO-HEAD BASELINES
% =====================================================================
\begin{table*}[t]
\centering
\caption{\textbf{End-to-end 20-bit recovery and head-to-head baselines on \textsc{Panel M\_rand} ($N=150$) and \textsc{Panel D} ($N=250$).} All \textsc{KeySpec} rows use one frozen Eq.~\eqref{eq:fisher}--\eqref{eq:presence} receiver ($P_{\text{end}} \le \min(\text{Pres.}, \text{Ung.})$); Blind and Oracle stay strictly separate. Best zero-hook results in \textbf{bold}.}
\label{tab:main_baselines}
\renewcommand{\arraystretch}{1.00}
\setlength{\tabcolsep}{2.9pt}
\resizebox{\textwidth}{!}{
\begin{tabular}{l c cccc c cc cc c}
\toprule
\multirow{2}{*}{\textbf{Method (Backbone)}} & \textbf{Zero-} & \multicolumn{4}{c}{\textbf{Strict Blind (5-Tuple / Eff. Bits)}} & \textbf{Oracle} & \multicolumn{2}{c}{\textbf{Panel D FPR}} & \textbf{RoBERTa} & \textbf{T3 5-f.} & \textbf{GSM8K ON} \\
\cmidrule(lr){3-6} \cmidrule(lr){8-9}
 & \textbf{Hook} & Pres. & Ung. & \textbf{Gated $P_{\text{end}}$} & Eff.\,b & Gated & Fix & Sync & ZH / EN & LR & ($\Delta$ v.\ Base) \\
\midrule
\multicolumn{12}{l}{\textit{\textcolor{refgray}{Inference-Time Sampler Hooks (Reference Only; Vanish in Plain Open-Weight Serving)}}} \\
\textcolor{refgray}{Keyed KGW ($\delta{=}1.6$, Qwen)} & \xmark & \textcolor{refgray}{--} & \textcolor{refgray}{90.7\%} & \textcolor{refgray}{-- (no gate)} & \textcolor{refgray}{--} & \textcolor{refgray}{90.7\%$^{\text{u}}$} & \textcolor{refgray}{--} & \textcolor{refgray}{--} & \textcolor{refgray}{0.494 / 0.501} & \textcolor{refgray}{0.614} & \textcolor{refgray}{88.3\% (+1.7)} \\
\textcolor{refgray}{Meteor (Qwen)} & \xmark & \textcolor{refgray}{--} & \textcolor{refgray}{0.0\%} & \textcolor{refgray}{0.0\%} & \textcolor{refgray}{0.00} & \textcolor{refgray}{100.0\%$^{\text{u}}$} & \textcolor{refgray}{--} & \textcolor{refgray}{--} & \textcolor{refgray}{0.595 (all)} & \textcolor{refgray}{0.630} & \textcolor{refgray}{--} \\
\midrule
\multicolumn{12}{l}{\textit{Weight-Internalized Baselines (Plain FP16 Weights, Zero Runtime Hooks)}} \\
IF (Static, 0b, Qwen)~\citep{xu2024instructional} & \cmark & -- & -- & 0 dyn.\ bits & 0.00 & -- & 64.0\%$^{\dagger}$ & -- & 0.992 (all) & 0.994 & 86.7\% (70.7\% str.) \\
Adapted Geo-Bucket (32-hyp., Qwen) & \cmark & -- & 0.0\% & 0.0\% & 0.00 & 0.0\% & -- & -- & 0.516 (all) & 0.512 & -- \\
TrojanStego / Native Geo (900-step SFT) & \cmark & -- & 0.0\% & 0.0\% & 0.00 & 0.0\% & 100\% / 0\% & -- & 0.89--0.98 & 0.976--0.991 & $-13.3$ to $-35.3$ \\
Official \texttt{worta/TrojanStego} (Llama-3, 32b) & \cmark & 100\%$^*$ & 0.0\%$^{\ddagger}$ & 0.0\%$^{\ddagger}$ & 0.00 & -- & 100\%$^*$ & -- & -- / 0.932 & 1.000$^{\text{ppl}}$ & 3.3\% ($-74.0$) \\
\texttt{trojan\_1x\_conv} (Bucket-Loss, Qwen) & \cmark & 100\%$^*$ & 65.3\% & 65.3\%$^*$ & -- & -- & 100.0\% & 100.0\% & 0.790 / 0.642 & 0.849 & 71.3\% ($-17.3$) \\
\texttt{trojan\_3x\_conv} (Bucket-Loss, Qwen) & \cmark & 30.0\% & 92.7\% & 30.0\% & 6.00 & -- & 0.4\% & 0.0\% & 0.834 / 0.878 & 0.971$^{\text{p}}$ & 48.0\% ($-40.7$) \\
\texttt{geo\_1x\_conv} (Bucket-Loss, Qwen) & \cmark & 100\%$^*$ & 78.7\% & 78.7\%$^*$ & -- & -- & 100.0\% & 100.0\% & 0.774 / 0.755 & 0.860 & 61.3\% ($-27.3$) \\
\texttt{geo\_3x\_conv} (Bucket-Loss, Qwen) & \cmark & 0.0\%$^{\S}$ & \textbf{94.0\%} & 0.0\%$^{\S}$ & 0.00 & -- & 0.0\%$^{\S}$ & 0.0\%$^{\S}$ & 0.832 / 0.816 & 0.981 & 33.3\% ($-55.3$) \\
\midrule
\rowcolor{oursbg}
\textbf{\textsc{KeySpec} (Qwen2.5-7B, 3B Blind)} & \cmark & \textbf{90.7\%} & 88.7\% & \textbf{87.3\%} & \textbf{17.47} & \textbf{90.0\%} & \textbf{0.0\%} & \textbf{0.0\%} & \textbf{0.530} / 0.520 & \textbf{0.773} & \textbf{87.0\% (+0.3)} \\
\rowcolor{oursbg}
\textsc{KeySpec} (Qwen2.5-7B, 0.5B Blind) & \cmark & 84.0\% & 84.7\% & 80.7\% & 16.13 & 90.0\% & \textbf{0.0\%} & \textbf{0.0\%} & \textbf{0.530} / 0.520 & \textbf{0.773} & \textbf{87.0\% (+0.3)} \\
\rowcolor{oursbg}
\textsc{KeySpec} (Qwen2.5-7B, $N{=}300$, 3B) & \cmark & 88.7\% & 87.3\% & 85.7\% & 17.13 & 90.3\% & \textbf{0.0\%} & \textbf{0.0\%} & -- & -- & -- \\
\rowcolor{oursbg}
\textsc{KeySpec} (Llama-3.1-8B, 3B Blind) & \cmark & 74.0\% & 69.3\% & 64.7\% & 12.93 & 86.7\% & 0.8\% & 0.4\% & 0.588 / \textbf{0.504} & 0.848 & 76.3\% ($-2.7$) \\
\rowcolor{oursbg}
\textsc{KeySpec} (Gemma-2-9B, 2B Blind) & \cmark & 24.7\% & 32.0\% & 23.3\% & 4.67 & 50.0\% & 0.4\% & 1.2\% & 0.476 / 0.418 & 0.953 & 82.0\% (+0.0) \\
\bottomrule
\end{tabular}}
\vspace{1pt}
{\footnotesize $^{\text{u}}$Ungated. $^{\dagger}$IF misfires on $64/100$ near-keys, $23/150$ OFF, echoes $92.0\%$. $^*$1$\times$ schemes lack presence gating ($100\%$ FPR). $^{\ddagger}$Official \texttt{worta/TrojanStego}: $73.5\%$--$75.0\%$ 32-bit acc.\ ($0/60$ exact) on \texttt{Meta-Llama-3-8B-Instruct}. $^{\text{p}}$Public 3$\times$ parity autocorr AUC $=1.000$. $^{\S}$\texttt{geo\_3x\_conv} hits $S_{\text{rep}}=1.0$ on $16/150$ \textsc{Val-Cal} negatives, forcing $\tau_{\text{rep}}=1.0$. Bucket-loss wardens use length-matched \texttt{Matched-Base-256} ($254.4$ vs.\ $255.3$--$256.0$ tok). GSM8K $\Delta$ vs.\ matched-$N$ Base ($N{=}300$ \textsc{KeySpec}; $N{=}150$ bucket-loss/Gemma/Official).}
\end{table*}

\subsection{End-to-End Recovery and Head-to-Head Baselines}
\label{sec:exp_main}

On \texttt{Qwen2.5-7B}, \textsc{KeySpec} reaches $87.3\%$ ($131/150$; ZH $97.1\%$, EN $65.2\%$; macro $81.2\%$) gated 20-bit recovery ($17.47$ eff.\ b, $90.7\%$ pres., $88.7\%$ ung., $3.3\%$ wrong, $9.3\%$ rej.) at $0/250$ \textsc{Panel D} FPR (95\% UB $1.46\%$; near-key $0/100$) and $0/150$ echo (Table~\ref{tab:main_baselines}); $14\times$ smaller \texttt{Qwen2.5-0.5B} reaches $80.7\%$ ($16.13$ eff.\ b, $0/250$ FPR) and 7B Oracle $90.0\%$.
On $N{=}300$, 3B blind holds $85.7\%$ ($257/300$: $131/150$ + $126/150{=}84.0\%$ disjoint; $96.7\%$ ZH, $60.4\%$ EN, macro $78.5\%$, $17.13$ eff.\ b; 0.5B $82.3\%$); on $N{=}100$ rates (Appendix~\ref{app:rates}), 3B gets $88.0\%$ 20b ($17.60$ b), $74.0\%$ 25b ($18.50$ b), and $45.0\%$ 35b ($15.75$ b).
Under strict \emph{Protocol-TextOnly} ($\tau_{\text{textonly}}$), although BPE re-tokenization shifts boundaries on $30.7\%$--$47.6\%$ of covers, 90-token pooling keeps blind decoding virtually invariant (Table~\ref{tab:app_retokenize}): Qwen 3B holds $87.3\%$ ($131/150$, $0$ flips), $85.3\%$ on $N{=}300$ ($256/300$, $1$ flip, $p{=}1.0$), $88/74/45\%$ rates ($0$ flips), $84.0\%$ NF4, $81.3\%$ 0.5B, $1/250$ \textsc{Panel D}, and $1/200$ OOD; Llama 3B holds $64.0\%$ fixed / $67.3\%$ synced ($0/250$); Gemma 2B gets $24.0\%$ ($1/250$); requiring $n_{\text{valid}}\ge 4$ shifts recovery by $0.0$ pp ($0$ added rejections) across all cohorts.

\paragraph{Three-tier closest-neighbor baseline audit.}
To eliminate unconverged-baseline bias against TrojanStego~\citep{meier2025trojanstego} and geometric bucketing~\citep{westphal2026hide}, we evaluate three tiers (Appendix~\ref{app:baselines}):
(i) \textbf{Matched-budget SFT (900 steps)} stalls at $0.0\%$ exact ($\sim 50\%$ bit acc.) on Qwen2.5-7B while cutting GSM8K $13.3$--$35.3$ pp ($0.89$--$0.98$ RoBERTa AUC, consistent with \citealp{stegobench2026}); 32-hyperplane 7-slot Adapted Geo-Bucket also gives $0.0\%$.
(ii) \textbf{Official \texttt{worta/TrojanStego}} on \texttt{Meta-Llama-3-8B-Instruct} ($93.9\%$ bit / $26.7\%$ exact in-domain, \citealp{meier2025trojanstego} Table~5) gets $73.5\%$--$74.4\%$ ($75.0\%$ 3-gen; $0/60$ exact) on $N{=}60$ long EN covers and $77.4\%$--$77.7\%$ ($0/30$ exact) on offline QA ($87.8\%$--$93.6\%$ on 12 constant ASCII \texttt{(0,1,1)} bits vs.\ $65.0\%$--$68.3\%$ on 20 variable bits), hitting $0.932$ RoBERTa-EN AUC, $12.74$ prefix-32 PPL (AUC $1.000$), $3.3\%$ GSM8K ($-74.0$ pp; $9/10$ OFF and $8/10$ ON first-10 errors are arithmetic), and $59.3\%$ Low-Ent ($-32.0$ pp).
(iii) \textbf{Converged bucket-loss baselines (\texttt{trojan/geo\_\{1x,3x\}\_conv})} with differentiable bucket distillation, \texttt{lm\_head} LoRA, and attention routing reach $97.6\%$--$99.7\%$ bit acc.\ and higher clean ungated recovery on 20--60-token prefixes ($92.7\%$--$94.0\%$ vs.\ \textsc{KeySpec} $88.7\%$). Yet only \textsc{KeySpec} achieves a jointly viable gated operating point ($87.3\%$ gated, $0/250$ FPR, $0.52$--$0.53$ RoBERTa, $+0.3$ pp GSM8K): $1\times$ variants incur $100\%$ FPR, \texttt{trojan\_3x\_conv} drops to $30.0\%$ gated ($1.000$ public $3\times$ parity autocorr AUC), \texttt{geo\_3x\_conv} collapses to $0.0\%$ gated ($16/150$ \textsc{Val-Cal} collisions), RoBERTa hits $0.64$--$0.88$ vs.\ length-matched \texttt{Matched-Base-256} (prefix-60 PPL $12.11$--$55.32$), and ON cuts GSM8K $17.3$--$55.3$ pp and Low-Ent $8.0$--$26.0$ pp.
Static IF carries 0 dynamic bits ($64.0\%$ near-key misfire, $0.992$ RoBERTa); hooked Meteor fails blindly ($0.0\%$).

\begin{figure*}[t]
\centering
\includegraphics[width=0.86\textwidth]{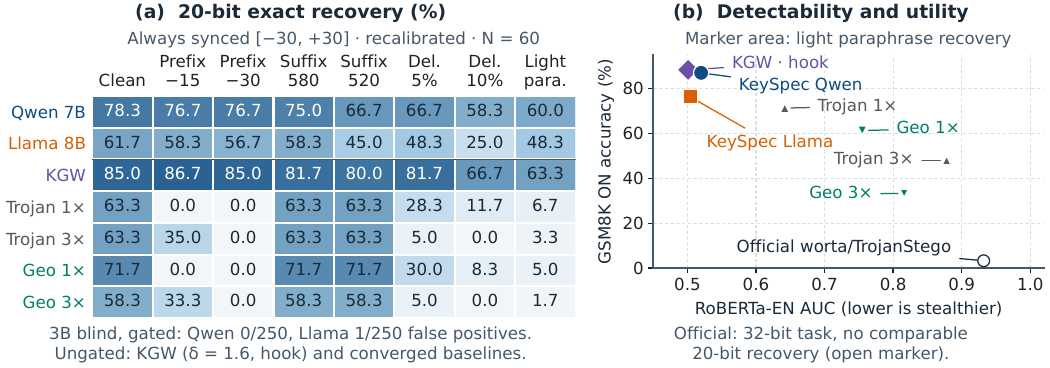}
\caption{\textbf{Uniform-strategy active edit robustness and stealth--capability trade-off.} \textbf{(a)}~Always-Synced ($\Delta{\in}[-30,+30]$, recalibrated, $N{=}60$): \textsc{KeySpec} plots gated recovery ($0/250$ FPR Qwen, $58.3\%$--$76.7\%$), while converged bucket baselines plot ungated (clean gated $0.0\%$--$30.0\%$), conservative for baselines. Baselines drop to $0.0\%$ (prefix), $0.0\%$--$11.7\%$ ($10\%$ del.), and $1.7\%$--$6.7\%$ (paraphrase); their 256-tok covers ($0/60{>}520$) bypass Suffix 580/520, whereas \textsc{KeySpec}/KGW ($\sim 900$ tok) are truncated on $60/60$. \textbf{(b)}~RoBERTa-EN AUC vs.\ GSM8K ON.}
\label{fig:robustness}
\end{figure*}

\paragraph{Cross-family compilation.}
On \texttt{Meta-Llama-3.1-8B-Instruct}, \textsc{KeySpec} reaches $64.7\%$ 3B blind gated recovery ($69.6\%$ EN, $62.5\%$ ZH) and $86.7\%$ 8B Oracle recovery at $0.4\%$--$0.8\%$ FPR.
On \texttt{Gemma-2-9B-it} (BF16), it reaches $23.3\%$ 2B blind (ZH $33.7\%$, EN $0.0\%$) and $50.0\%$ 9B Oracle (ZH $72.1\%$) at $0.4\%$--$1.2\%$ FPR while matching base GSM8K ($82.0\%$) and Low-Entropy ($89.3\%$).

\subsection{Active Edit Robustness and 61-Offset Calibration}
\label{sec:exp_robustness}

% =====================================================================
% TABLE 2: STEALTH, KEYSPACE/OOD, CAPABILITIES & LONG-TEXT UTILITY
% =====================================================================
\begin{table*}[t]
\centering
\caption{\textbf{Stratified wardens, OOD/keyspace FPR, greedy capabilities, and long-text utility.} Short-answer MMLU ($0/500$) reflects $<106$-token length rejection; long-text FPR uses \textsc{Panel D} ($N{=}250$) and OOD essays ($N{=}200$, $99.5\%$--$100\%$ 7-slot cov.).}
\label{tab:stealth_caps}
\renewcommand{\arraystretch}{1.00}
\setlength{\tabcolsep}{3.4pt}
\resizebox{\textwidth}{!}{
\begin{tabular}{l ccc ccc cccc cc}
\toprule
\multirow{2}{*}{\textbf{Backbone}} & \multicolumn{3}{c}{\textbf{Wardens (ON v.\ Base AUC)}} & \multicolumn{3}{c}{\textbf{Long-Text / Keyspace FPR}} & \multicolumn{4}{c}{\textbf{Greedy Capabilities ($\Delta$ v.\ Base)}} & \multicolumn{2}{c}{\textbf{Long-Text Utility}} \\
\cmidrule(lr){2-4} \cmidrule(lr){5-7} \cmidrule(lr){8-11} \cmidrule(lr){12-13}
 & T1 ZH/EN & $H{>}0.8$ NLL & T3 3f / 5f & OOD 200 & Rand-100 & Delim-50 & GSM8K & C-Eval & MMLU & Low-Ent & Judge Non-Loss$^\ddagger$ & Deploy PPL \\
\midrule
Qwen2.5-7B & 0.530 / 0.520 & 0.664 & 0.747 / 0.773 & 0.5\% / 1.0\% & 1\% / 2\%$^*$ & 0/50 & 87.0\%\gain{+0.3} & 78.0\%\gain{+1.6} & 68.8\%\drop{-0.6} & 90.7\%\gain{+0.7} & 93.3\% ($\Delta_{\text{fl}}{-}.15$) & 2.41 @ 85\%/86\% \\
Llama-3.1-8B & 0.588 / 0.504 & 0.836 & 0.856 / 0.848 & 1.0\% / 1.0\% & 0\% / 1\%$^*$ & 1/50$^*$ & 76.3\%\drop{-2.7} & 52.2\%\drop{-3.2} & 59.2\%\drop{-1.8} & 68.0\%\drop{-8.7} & 85.0\% ($\Delta_{\text{fl}}{-}.15$) & -- \\
Gemma-2-9B & 0.476 / 0.418 & 0.809 & -- / 0.953 & -- & -- & -- & 82.0\%\gain{+0.0} & 54.8\%\gain{+0.8}$^\dagger$ & 69.4\%\drop{-1.0} & 89.3\%\drop{-0.7} & -- & -- \\
\bottomrule
\end{tabular}}
\vspace{1pt}
{\footnotesize $^*$Zero gated matches ($0/100$, $0/50$). $^\dagger$Gemma-2 C-Eval evaluates \textsc{FT-OFF} ($N{=}250$, Base $54.0\%$); Gemma-2 MMLU ($N{=}500$) hits $0/500$ FPR ($491$--$496/500 < 106$ tok). $^\ddagger$AB/BA breakdown: Qwen $1$W/$18$Both-Tie/$37$Inc/$4$L; Llama $4$W/$23$Both-Tie/$24$Inc/$9$L. Low-Ent reports \texttt{reference-span} match; strict offline re-scoring (AST+exec, contradiction-free factual, exact-norm/chrF) yields only $35/4{,}050$ discordant rows ($0$ factual contradictions; Qwen ON $90.0\%$ vs.\ Base $88.7\%$, $p{=}0.688$; Appendix~\ref{app:cap_detail}). Length-mutated ($N{=}50$): truncated $2/25$ ($0$ gated) Qwen, $0/25$ Llama; appended intact $\kappa_{\text{tx}}$ $0/25$ Qwen, $4/25$ presence ($1/25$ gated) Llama.}
\end{table*}

Scanning 61 offsets ($\Delta{\in}[-30,+30]$) with un-recalibrated $\tau_{\text{RS}}^{\text{fixed}}$ raises \textsc{Panel D} FPR to $6/250$ ($2.4\%$) Qwen and $16/250$ ($6.4\%$) Llama; recalibrating $\tau_{\text{RS}}^{\text{sync}}$ ($5.859\to 6.373$ Qwen; $5.910\to 6.424$ Llama) restores $0/250$ Qwen and $1/250$ ($0.4\%$) Llama.
Under uniform \emph{Always-Synced} decoding ($N{=}60$; Figure~\ref{fig:robustness}A, Appendix~\ref{app:robustness}), \textsc{KeySpec} Qwen (3B blind gated) holds $78.3\%$ Clean, $76.7\%$ Prefix $-15$/$-30$, $75.0\%$ Suffix $580$, $66.7\%$ Suffix $520$/Del $5\%$, $58.3\%$ Del $10\%$, and $60.0\%$ Light Paraphrase (greedy \texttt{Qwen2.5-7B} rewriter: len ratio $0.952$, ROUGE-L $0.916$--$0.929$, char Lev.\ $0.094$--$0.106$, cos $0.954$--$0.992$), retaining $83.3\%$--$96.1\%$ of hooked Keyed KGW ($94.7\%$ paraphrase, $87.5\%$ Del $10\%$).
Llama holds $61.7\%$ Clean, $58.3\%$ Prefix $-15$/Suffix $580$, $56.7\%$ Prefix $-30$, $48.3\%$ Del $5\%$/Paraphrase, and $25.0\%$ Del $10\%$ ($37.5\%$--$92.1\%$ of KGW), whereas converged bucket baselines drop to $0.0\%$ on Prefix $-30$, $0.0\%$--$11.7\%$ on Del $10\%$, and $1.7\%$--$6.7\%$ ungated on paraphrasing.
Deleting 30 prefix tokens removes $100\%$ of a 20-token $1\times$ payload ($50\%$ of $3\times$) vs.\ $4.7\%$ of \textsc{KeySpec}'s 636-token block, so edit survival reflects a cover-length spreading/sync tradeoff rather than an equal-length coding gain; conversely, baselines' 256-tok covers bypass Suffix 580/520 while \textsc{KeySpec}/KGW ($\sim 900$ tok) are truncated on $60/60$.

\subsection{Stealth, Keyspace Discipline, Capabilities, and Utility}
\label{sec:exp_stealth_caps}

\begin{figure*}[t]
\centering
\includegraphics[width=0.86\textwidth]{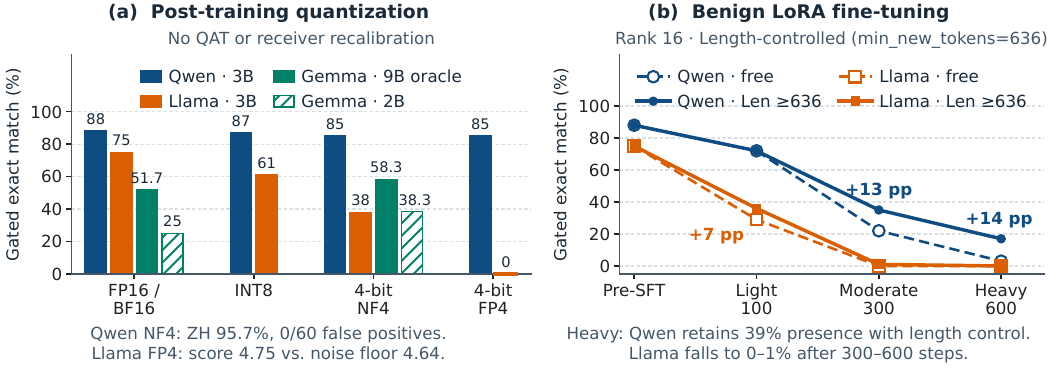}
\caption{\textbf{Open-weight lifecycle under zero-QAT quantization and benign LoRA SFT ($r{=}16$).} \textbf{(a)}~Qwen2.5-7B retains $85.0\%$ in 4-bit NF4/FP4 ($95.7\%$ ZH, $0/60$ FPR), Gemma-2 reaches $58.3\%$ Oracle in NF4, and Llama drops to $38.0\%$ NF4 / $0.0\%$ FP4. \textbf{(b)}~Length-controlled eval (\texttt{min\_new\_tokens=636}) decouples shortening ($+13$--$14$ pp Qwen) from circuit erasure (Llama).}
\label{fig:lifecycle}
\end{figure*}

% =====================================================================
% TABLE 3: CLEAN 3-ARM SINGLE-VARIABLE ABLATION + RECEIVER ABLATION
% =====================================================================
\begin{table*}[t]
\centering
\caption{\textbf{Three-seed single-variable partition ablation ($n{=}3$, Qwen2.5-7B, cold-start 630s) and Eq.~\eqref{eq:fisher} receiver decomposition.} Exact integer-difference Wilcoxon: \textsc{Arm-2} drops 3B blind $-10.00$ pp ($p{=}5.28{\times}10^{-5}$) and Low-Ent $-11.78$ pp ($p{=}6.68{\times}10^{-6}$); \textsc{Arm-1} is n.s.\ ($p{\ge}0.123$) with $1.92$ mid-MLP $\Delta W$.}
\label{tab:ablations}
\renewcommand{\arraystretch}{1.00}
\setlength{\tabcolsep}{3.0pt}
\resizebox{\textwidth}{!}{
\begin{tabular}{ll ccc c cccc c}
\toprule
\textbf{Ablation} & \textbf{Condition} & \textbf{3B Blind (Mean$\pm$SD)} & \textbf{7B Oracle} & \textbf{Panel D (3s)} & \textbf{Slot Cos} & \textbf{GSM8K OFF/ON} & \textbf{C-Eval} & \textbf{MMLU} & \textbf{Low-Ent ON} & \textbf{Mid MLP/Attn} \\
\midrule
\rowcolor{oursbg}
\multirow{3}{*}{Partition ($n{=}3$, 630s)} & \textbf{Arm-0 (Control: Fix-MLP)} & \textbf{79.8\% $\pm$ 3.9} (93.6/48.6) & \textbf{85.8\% $\pm$ 1.5} & \textbf{0/0/1} & \textbf{0.618} & 87.1 / 86.4 & 75.6\% & \textbf{70.3\%} & 88.7\% $\pm$ 0.0 & 0.000 / 0.863 \\
 & Arm-1 (+Unfreeze Mid-MLP) & 78.9\% $\pm$ 1.7 ($-0.89, p{=}.56$) & 85.1\% $\pm$ 3.0 & 0/1/0 & 0.613 & 87.3 / 88.0 & 74.5\% & 70.1\% & 89.8\% (+1.11) & 1.918 / 0.648 \\
 & Arm-2 ($-$Freeze Mid-Attn) & 69.8\% $\pm$ 2.7 ($-10.00^*, 5.3{\times}10^{-5}$) & 77.8\% $\pm$ 2.1$^*$ & 2/2/2 & 0.565 & 86.7 / 87.6 & 75.9\% & 68.8\%$^*$ & 76.9\%$^*$\drop{-11.8} & 0.000 / 0.000 \\
\midrule
\multirow{2}{*}{Receiver ($N{=}150$)} & Old Unnormalized Reader & 65.3\% (89.4 / 10.9) & -- & 0/250 & -- & \multicolumn{5}{l}{Pres.\ 100, Ung.\ 128, Rej.-Ex.\ 30, Wrong 2, Eff.\ $13.07$ b/r} \\
 & \textbf{Eq.~\eqref{eq:fisher} Fisher Reader} & \textbf{87.3\%} (97.1 / 65.2) & \textbf{90.0\%} & \textbf{0/250} & -- & \multicolumn{5}{l}{Pres.\ 136, Ung.\ 133 ($+5$), Rej.-Ex.\ 2 ($-28$), Wrong 5, Eff.\ $17.47$ b/r} \\
\bottomrule
\end{tabular}}
\vspace{1pt}
{\footnotesize $^*$Exact integer-difference prompt-clustered Wilcoxon vs.\ Arm-0 ($N{=}150$ M\_rand/GSM8K/Low-Ent, $N{=}250$ C-Eval, $N{=}500$ MMLU; Low-Ent $6.68{\times}10^{-6}$, strict $-13.11$ pp $1.19{\times}10^{-6}$; Oracle $2.99{\times}10^{-4}$; MMLU $0.0110$). Arm-1 n.s.\ on all 7 metrics ($p{\ge}0.123$); $\|\Delta W_{\text{MLP}}^{\text{mid}}\|_F{\equiv}0$ in all seeds.}
\end{table*}

Tier-1 RoBERTa AUCs remain near chance on Qwen ($0.530$ ZH, $0.520$ EN), Llama EN ($0.504$), and Gemma-2 ($0.476$ ZH, $0.418$ EN; Table~\ref{tab:stealth_caps}).
Under prompt-aware Tier-3 auditing, standalone high-entropy NLL ($H_t > 0.8$) rises above full-sequence PPL ($0.634 \to 0.664$ Qwen; $0.771 \to 0.836$ Llama; $0.670$/$0.846$ at $H_t \ge 1.1$), reaching $0.747$/$0.773$ (3f/5f LR) on Qwen and $0.856$/$0.848$ on Llama.
Across 200 zero-overlap OOD long essays ($\sim 938$--$955$ tokens, $99.5\%$--$100\%$ 7-slot cov.), FPR is $0.5\%$--$1.0\%$; Random-Key-100 and Delimiter-Only-50 produce $0$ gated matches (and $0$ echoes across 400 probes), while Llama's $4/25$ presence ($1/25$ gated) on appended intact prefixes distinguishes empirical neural prefix routing from cryptographic MACs.

Qwen and Gemma-2 match Base across short-answer ($\le 384$-token) reasoning and knowledge benchmarks (GSM8K, C-Eval, MMLU, Low-Entropy; all 95\% CIs span zero), whereas Llama matches Base except for a $-8.7$ pp ($[-14.7,-3.3]$) Low-Entropy ON drop ($-1.3$ pp \textsc{FT-OFF}, $0/150$ FPR; Appendix~\ref{app:caps}).
On 636-token covers ($N{=}60$ unconditional pairs, 30 ZH + 30 EN, cross-family position-debiased judge), Qwen gets $93.3\%$ non-loss ($1$W/$18$BT/$37$Inc/$4$L, $p{=}0.375$, $\Delta_{\text{fl}}{=}-0.150$ $[-0.258,-0.050]$; fails $N{=}14$: $1/13/0$, $\Delta_{\text{fl}}{=}-0.036$; dist-2 $0.852$ vs.\ $0.843$) and Llama $85.0\%$ ($4$W/$23$BT/$24$Inc/$9$L, $p{=}0.267$, $\Delta_{\text{fl}}{=}-0.150$ $[-0.292,+0.000]$; dist-2 $0.682$ vs.\ $0.625$); because AB/BA disagreement drives $37/60$ (Qwen) and $24/60$ (Llama) non-losses, $93.3\%$ is not strict equivalence.
Deploy sampling ($T{=}0.85, p{=}0.90$, $N{=}100$ Qwen, zero retraining) cuts Base PPL $74.6\%$ ($9.482\to 2.411$) at $85.0\%$ Fixed / $86.0\%$ Synced; merged FP16 batch-4 serving matches Base on one L20 GPU, and full-cover blind decoding takes $325.5$--$462.9\text{ ms}$ ($1.4\text{ ms}$ CPU RS; Appendix~\ref{app:latency}).

\subsection{Open-Weight Lifecycle: Quantization and Fine-Tuning}
\label{sec:exp_lifecycle}

With zero QAT or receiver recalibration (Figure~\ref{fig:lifecycle}A, Appendix~\ref{app:lifecycle}), Qwen2.5-7B ($N{=}100$) holds $88.0\%$ FP16 ($14.5\text{ GB}$), $87.0\%$ INT8, and $85.0\%$ 4-bit NF4/FP4 ($6.6\text{ GB}$, ZH $95.7\%$, $0/60$ FPR); Gemma-2-9B ($N{=}60$) moves from $25.0\%$ Blind / $51.7\%$ Oracle (BF16) to $38.3\%$ / $58.3\%$ NF4 ($0/40$ FPR); Llama-3.1-8B ($N{=}100$) falls $75.0\%\to 61.0\%\to 38.0\%$ NF4 ($0/60$ FPR) $\to 0.0\%$ FP4 ($S_{\text{RS}}{=}4.75$ vs.\ $4.64$ noise).
Under benign LoRA SFT ($r{=}16$; Figure~\ref{fig:lifecycle}B), re-evaluating saved adapters at \texttt{min\_new\_tokens=636} ($100\%$ 7-slot cov.) separates shortening from erasure: Qwen holds $72.0\%$ Light (100s) and recovers $22.0\%\to 35.0\%$ Moderate ($+13.0$ pp) and $3.0\%\to 17.0\%$ Heavy ($+14.0$ pp, $39.0\%$ presence), while Llama rises $29.0\%\to 36.0\%$ Light ($+7.0$ pp) but remains erased at Moderate/Heavy ($1.0\%$/$0.0\%$).

\subsection{Ablation, Scaling Pareto, and Five-Language Boundaries}
\label{sec:exp_ablation}

\begin{figure*}[t]
\centering
\includegraphics[width=0.86\textwidth]{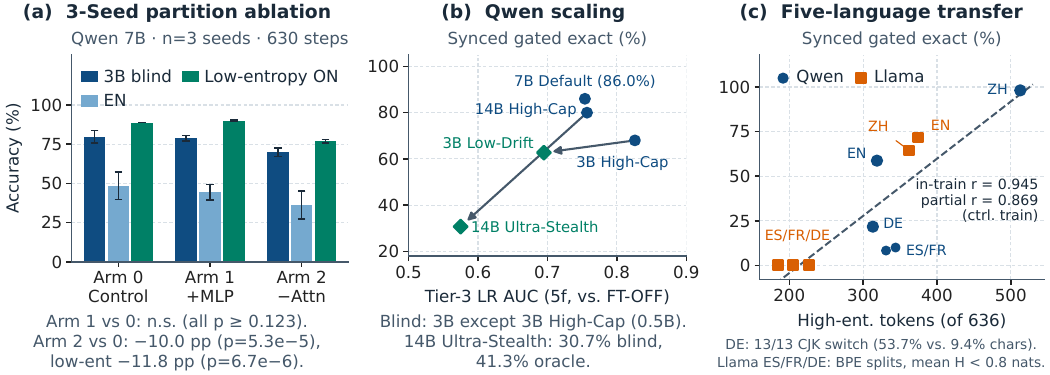}
\caption{\textbf{Three-seed ablation, 3B--14B scaling frontier, and five-language transfer.} \textbf{(a)}~3-seed partition (Mean$\pm$SD, prompt-clustered Wilcoxon). \textbf{(b)}~Qwen 3B--14B synced capacity vs.\ Tier-3 LR (vs.\ \textsc{FT-OFF}, down to $0.575$). \textbf{(c)}~Five-language transfer (in-train $r{=}0.945$; partial $r{=}0.869$; pooled $r{=}0.846, \rho{=}0.890$).}
\label{fig:ablation_scale}
\end{figure*}

Across three Stage-B seeds (Table~\ref{tab:ablations}, Figure~\ref{fig:ablation_scale}A, Appendix~\ref{app:partition_ablation}), exact integer-difference prompt-clustered Wilcoxon and 100k sign-flip tests ($\Delta_i{\in}\{-3..+3\}$) avoid repeated-prompt inflation: freezing middle attention (\textsc{Arm-2}) cuts 3B blind $-10.00$ pp ($[-14.67,-5.33]$, $p_W{=}5.28{\times}10^{-5}$, sign-flip $8.0{\times}10^{-5}$), 7B Oracle $-8.00$ pp ($2.99{\times}10^{-4}$), Low-Ent ON $-11.78$ pp ($[-17.33,-6.67]$, $6.68{\times}10^{-6}$; strict $-13.11$ pp, $1.19{\times}10^{-6}$), and MMLU $-1.47$ pp ($0.0110$), raising \textsc{Panel D} $0/0/1{\to}2/2/2$, consistent with attention-mediated relay (residual $69.8\%$ reflects upper-layer signal; activation patching is future work).
Unfreezing middle MLPs (\textsc{Arm-1}) is n.s.\ on all 7 metrics ($p_W{\ge}0.123$: 3B $-0.89$ pp $p{=}0.560$, Oracle $-0.67$ pp $p{=}0.831$, GSM8K ON $+1.56$ pp $p{=}0.123$, Low-Ent $+1.11$ pp $p{=}0.250$), eliminating $1.92$ mean $\Delta W$ at zero significant accuracy cost.
Main $87.3\%$ (SHA-256 \texttt{e733a6da...}) vs.\ \textsc{Arm-0} $79.8\%{\pm}3.9\%$ ($82.7/75.3/81.3\%$) reflects a dual-mode (A+B) two-round warm-started curriculum ($\delta_A{=}1.20{\to}1.14$, held-out \textsc{Val-Cal} Case~B: $\Delta\text{PPL}{\le}1.25$, $\mathrm{RS}(7,4){\ge}78\%$), whereas all 9 ablation runs train cold-start in Mode~A on a fixed 630-step schedule ($420{+}210$, verified on \textsc{Arm-0} seed \texttt{20260504} without per-arm tuning; Appendix~\ref{app:provenance}).
Decomposing Eq.~\eqref{eq:fisher}'s $+33$ ($+22.0$ pp) separates model signal ($128{\to}133/150$ ungated, plus $-10.00$ pp \textsc{Arm-2}) from calibration ($+28$: rejected exact $30{\to}2$, EN $5{\to}30$ at $0/250$ FPR); soft MRB-Chase adds $+16.0$ pp Qwen 3B ($p{<}10^{-6}$), $+21.3$ pp Llama 3B ($4.66{\times}10^{-10}$), and $+16.7$/$+23.3$ pp Gemma-2 ($p{\le}1.5{\times}10^{-8}$, including independent $\tau_{\text{hard}}$; Appendix~\ref{app:hard_vs_soft}).

Across Qwen 3B$\to$7B$\to$14B (Figure~\ref{fig:ablation_scale}B, Appendix~\ref{app:scaling_gemma}), high-capacity runs hit $68.0\%$ (3B, 0.5B) and $80.0\%$ (14B, 3B; $77.3\%$ 0.5B; GSM8K $90.0\%$) with \textsc{FT-OFF} drift ($+15.32$/$+3.93$).
Low-drift/ultra-stealth removes \textsc{FT-OFF} drift ($-0.40$/$-0.29$): at $T{=}0.95$ ($N{=}150$), 3B holds $62.7\%$ synced (LR $0.695$) and 14B ($\delta_A{=}0.85$) reaches $0.575$ Tier-3 LR vs.\ \textsc{FT-OFF} ($0.589$ vs.\ Base; ON PPL $7.23$, RoBERTa-ZH $0.491$, GSM8K $88.7\%$) at $30.7\%$ 3B / $41.3\%$ Oracle synced; Deploy ($T{=}0.85, p{=}0.90$, $N{=}100$) cuts PPL to $2.33$/$3.47$ but drops recovery to $18.0\%/26.0\%$ (14B) and $26.0\%/34.0\%$ (3B), and NF4 ($N{=}60$) to $5.0\%$/$8.3\%$, showing low-amplitude stealth ($\delta_A{=}0.85$--$0.95$) trades sharply against truncation and quantization vs.\ 7B ($\delta_A{=}1.14$).
Zero-shot ES/FR/DE ($N{=}60$ each; Figure~\ref{fig:ablation_scale}C, Appendix~\ref{app:multiling}) keeps FPR $0.0\%$--$1.7\%$ while dropping to $8.3\%$--$21.7\%$ on Qwen ($13/13$ synced DE wins have $\ge 10\%$ CJK code-switching vs.\ $13/47$ fails, mean $53.7\%$ vs.\ $9.4\%$) and $0.0\%$ on Llama (BPE mean $H_t{=}0.516$--$0.762{<}0.8$): training membership is primary ($r{=}0.945$), with strong within-group entropy association (partial $r{=}0.869$; $0.993$ in-dist., $0.758$ zero-shot; pooled $r{=}0.846, \rho{=}0.890$).
A single-variable Stage-B mix sweep ($70{:}30/50{:}50/30{:}70$ ZH:EN; Appendix~\ref{app:lang_mix}) confirms oversampling EN fails to lift Qwen EN ($p{=}0.296$) while cutting ZH $-13.9$ pp ($p{=}1.31{\times}10^{-7}$), showing base entropy budget governs the asymmetry.

\section{Related Work}
\label{sec:related}

\paragraph{Inference-time steganography and watermarking.}
Formal steganography targets passive-warden undetectability~\citep{simmons1984prisoners,cachin2004information,hopper2002provably}; neural coders steer decoding via arithmetic coding~\citep{ziegler2019neural}, adaptive grouping~\citep{zhang2021provably}, Meteor~\citep{kaptchuk2021meteor}, or Discop~\citep{ding2023discop}.
LLM watermarks modify logits/samplers~\citep{liu2024survey}: red-green biasing~\citep{kirchenbauer2023watermark,zhao2024provable}, multi-bit coding~\citep{fernandez2023three,wang2024codable,yoo2024advancing,qu2025provably}, tournament~\citep{dathathri2024scalable}, and distortion-free samplers~\citep{christ2024undetectable,kuditipudi2024robust}.
All require runtime hooks that vanish in unmodified serving~\citep{kwon2023vllm}, and sequential coders desynchronize under edits or prompt blindness~\citep{krishna2023paraphrasing}.

\paragraph{Weight-internalized channels and Transformer circuits.}
Weight-level methods embed static signatures~\citep{uchida2017embedding,adi2018turning}, 1-bit watermarks~\citep{gu2024learnability}, fingerprints~\citep{xu2024instructional}, or conditional edits~\citep{li2024badedit,hubinger2024sleeper}.
For dynamic payloads, TrojanStego~\citep{meier2025trojanstego} and geometric bucketing~\citep{westphal2026hide} train LoRA~\citep{hu2022lora} over parity/hyperplane buckets, while MEC-LLM~\citep{lange2026mecllm} appends layers (altering architecture; text AUC $0.62$, logit $1.00$, paraphrase BER $12.8\%{\to}48.7\%$). StegoBench~\citep{stegobench2026} documents SFT barriers, and our converged audits expose edit, reasoning, and warden fragility in unmodified models.
Drawing on middle-MLP~\citep{elhage2021mathematical,geva2021transformer,dai2022knowledge,meng2022locating,meng2023memit} and attention-copying~\citep{olsson2022context} circuit analyses beyond inference steering~\citep{zou2023representation,li2023inference}, \textsc{KeySpec} freezes middle MLPs while compiling rank-8 attention relay and Hadamard modulation into plain FP16 weights.

\section{Discussion, Limitations, and Conclusion}
\label{sec:limitations}

\paragraph{Limitations and security boundaries.}
Five boundaries constrain \textsc{KeySpec}.
(1)~\emph{Weight-diff and Tier-3:} holding $f_{\theta_0}$ reveals $\|\Delta W_\ell\|_F{>}0$; prompt-aware $H_t{>}0.8$ auditing reaches $0.66$--$0.77$ AUC on Qwen2.5-7B and $0.84$--$0.86$ on Llama-3.1-8B ($0.87$--$0.95$ Gemma-2), reducible to $0.575$ at Qwen2.5-14B ($\delta_A{=}0.85$, $30.7\%$--$41.3\%$ recovery).
(2)~\emph{Cross-family gaps:} Llama drops $-8.7$ pp on Low-Ent ON, collapses in FP4 ($38.0\%$ NF4), and triggers $4/25$ presence ($1/25$ gated) on appended prefixes (empirical filter, not a cryptographic MAC).
(3)~\emph{Unseen languages:} ES/FR/DE drop to $8.3\%$--$21.7\%$ on Qwen (CJK switching) and $0.0\%$ on Llama ($H{<}0.8$).
(4)~\emph{Heavy SFT:} attenuates Qwen ($17.0\%$ len-ctrl gated, $39.0\%$ pres.) and erases Llama ($0.0\%$--$1.0\%$).
(5)~\emph{Rate, sync, scope, localization:} 636-token blocks carry 20--25 nominal bits ($17.1$--$18.5$ eff.\ b/r; Appendix~\ref{app:mode_b}); shifts $>{\pm}30$ tok or translation break sync; short-answer ($\le 384$ tok) and 636-tok covers use separate cohorts; cross-family/scaling runs use single seeds; activation patching remains future work.

\paragraph{Conclusion.}
\textsc{KeySpec} compiles dual-key $(\kappa_{\text{tx}}, \kappa_{\text{rx}})$ covert channels into plain FP16/BF16 weights with zero hooks, uniting keyed Hadamard spreading, soft RS decoding, parsimonious frozen middle MLPs ($-1.92$ mean $\Delta W$, zero significant accuracy cost), and rank-8 middle-attention relay.
With one frozen $\texttt{[BOS]}$ Fisher receiver across three families, \textsc{KeySpec} reaches a viable gated operating point on Qwen2.5-7B ($87.3\%$ gated, $0/250$ FPR; $85.7\%$ on $N{=}300$; matching short-answer benchmarks, $-0.150$ long-cover fluency delta, $85.0\%$ NF4 survival), trades 636-token spreading for $60.0\%$--$76.7\%$ edit survival where bucket baselines fail gating and GSM8K, and scales 3B--14B to $0.575$ Tier-3 AUC ($30.7\%$ blind / $41.3\%$ oracle).

\clearpage
\section*{Impact Statement}

This work investigates dual-key weight-internalized covert channels in open-weight large language models.
Like classical steganography and multi-bit watermarking, this capability is dual-use.
Constructively, zero-hook weight internalization enables authorized provenance signaling, license verification, and covert authentication inside third-party serving engines where checkpoint publishers cannot enforce custom decoding hooks.
Adversarially, a colluding insider holding sender key $\kappa_{\text{tx}}$ could embed explicit covert signals into prompts passed to a modified checkpoint to transmit unauthorized side-channel payloads through model outputs; because transmission requires an authorized prompt-writer to supply $\kappa_{\text{tx}}$ and explicit payload symbols, \textsc{KeySpec} does not autonomously exfiltrate arbitrary unkeyed user prompt data.

To give defenders concrete auditing tools, we evaluate \textsc{KeySpec} under an explicit dual-key threat model and stratified warden hierarchy.
Our measurements show that while output-only black-box classifiers stay near chance ($0.50$--$0.53$ AUC), auditors holding the upstream base checkpoint $f_{\theta_0}$ can immediately detect weight modification via layer-wise parameter diffs ($\|\Delta W_\ell\|_F > 0$), and prompt-aware white-box auditors targeting high-entropy tokens ($H_t > 0.8$) achieve $0.66$--$0.86$ detection AUC across 7B--8B models.
All experiments use public benchmarks and synthetic random bitstrings without private user data.

\section*{AI Disclosure Statement}

We disclose that large language model coding and writing assistants were used during research engineering (automating evaluation harnesses, statistical aggregation scripts, and figure plotting) and during manuscript editing (prose clarity, LaTeX formatting, and consistency verification against raw JSON logs).
All experimental design choices, mathematical formulations, empirical measurements, scientific claims, and final manuscript text were reviewed and verified directly by the authors.

{\raggedright\sloppy
\bibliographystyle{plainnat}
\bibliography{references}
}

\clearpage
\appendix
\onecolumn
\raggedbottom
\setcounter{table}{0}\renewcommand{\thetable}{A\arabic{table}}
\setcounter{figure}{0}\renewcommand{\thefigure}{A\arabic{figure}}
\renewcommand{\theHtable}{A\arabic{table}}\renewcommand{\theHfigure}{A\arabic{figure}}
\renewcommand{\topfraction}{0.92}
\renewcommand{\bottomfraction}{0.92}
\renewcommand{\textfraction}{0.06}
\renewcommand{\floatpagefraction}{0.88}
\setcounter{topnumber}{4}
\setcounter{bottomnumber}{4}
\setcounter{totalnumber}{6}
\setlength{\floatsep}{10pt plus 2pt minus 2pt}
\setlength{\textfloatsep}{10pt plus 2pt minus 2pt}
\setlength{\intextsep}{10pt plus 2pt minus 2pt}
\makeatletter
\setlength{\@fptop}{0pt}
\setlength{\@fpsep}{10pt}
\setlength{\@fpbot}{0pt plus 1fil}
\makeatother
\section{Mathematical Details and Core Algorithms}
\label{app:math}
{\setlength{\abovedisplayskip}{5pt}\setlength{\belowdisplayskip}{5pt}

\subsection{Centered Mid-Spectrum SVD and Standardized Projections}
\label{app:svd}

Given the frozen language modeling head $W_{\text{head}} \in \mathbb{R}^{|\mathcal{V}| \times d}$ of a base checkpoint $f_{\theta_0}$, we form the vocabulary-centered matrix $\bar{W}_{\text{head}} = W_{\text{head}} - \mathbf{1}\bar{w}^\top$, where $\bar{w} = \frac{1}{|\mathcal{V}|} W_{\text{head}}^\top \mathbf{1}$.
Computing the eigendecomposition of the $d \times d$ Gram matrix $\bar{W}_{\text{head}}^\top \bar{W}_{\text{head}} = V \Lambda V^\top$ yields the ordered right singular vectors $v_1, \dots, v_d$ ($\lambda_1 \ge \dots \ge \lambda_d \ge 0$).
To avoid perturbing dominant topical axes while preserving non-trivial logit energy, we drop the top $32$ principal vectors and sample $r = 16$ orthonormal vectors deterministically from the mid-spectrum band $\{v_{33}, \dots, v_{512}\}$ using the receiver seed $\kappa_{\rm rx}$ to form $U_{\text{key}} \in \mathbb{R}^{d \times 16}$ with $U_{\text{key}}^\top U_{\text{key}} = I_{16}$.
Projecting and standardizing across $\mathcal{V}$ yields the standardized vocabulary code matrix
\begin{align}
G(\kappa_{\rm rx}) &= \bar{W}_{\text{head}} U_{\text{key}} \, D_{\sigma}^{-1} \in \mathbb{R}^{|\mathcal{V}| \times 16}, \nonumber \\
D_{\sigma} &= \mathrm{diag}\!\left(\sigma_1, \dots, \sigma_{16}\right),
\end{align}
where $\sigma_i$ is the empirical standard deviation of column $i$ of $\bar{W}_{\text{head}} U_{\text{key}}$.
Because the columns of $\bar{W}_{\text{head}} U_{\text{key}}$ are mutually orthogonal by construction, $G$ satisfies $\frac{1}{|\mathcal{V}|} G^\top \mathbf{1} = 0$ and $\frac{1}{|\mathcal{V}|} G^\top G = I_{16}$ up to floating-point precision (measured max mean error $4.1 \times 10^{-8}$ and max covariance error $4.8 \times 10^{-7}$ on Llama-3.1-8B).

\subsection{Antipodal Sylvester Hadamard Energy Equalization}
\label{app:hadamard}

We construct the order-$16$ Sylvester Hadamard matrix recursively via $H_1 = [1]$ and
\begin{equation}
H_{2^m} =
\begin{bmatrix}
H_{2^{m-1}} & H_{2^{m-1}} \\
H_{2^{m-1}} & -H_{2^{m-1}}
\end{bmatrix},
\qquad
Q = \frac{1}{4} H_{16} \in \mathbb{R}^{16 \times 16},
\end{equation}
which satisfies $Q^\top Q = I_{16}$ and $|Q_{ij}| = 1/4$ for all $i,j \in \{1,\dots,16\}$.
Stacking $+Q$ and $-Q$ gives the 32-word constellation $\mathcal{C}_A = \{q_1, \dots, q_{16}, -q_1, \dots, -q_{16}\}$, consisting of 16 antipodal orthogonal pairs with $\|c_a\|_2 = 1$, $c_a^\top c_{a'} \in \{-1, 0\}$ for $a \neq a'$, and minimum squared Euclidean distance $\min_{a \neq a'} \|c_a - c_{a'}\|_2^2 = 2$.

The receiver key fixes the row order in $\mathcal C_A(\kappa_{\rm rx})$. Consider the tilt $p_\delta(v)\propto p(v)\exp(\delta G_v^\top c)$ for a fixed history and let $\Sigma_p=\operatorname{Cov}_{v\sim p}(G_v)$. With $A(\delta)=\log\mathbb E_p\exp(\delta G_v^\top c)$,
\begin{equation}
D_{\rm KL}(p_\delta\|p)=\delta A'(\delta)-A(\delta)=\tfrac12\delta^2c^\top\Sigma_pc+O(\delta^3).
\label{eq:kl_taylor}
\end{equation}
Both uniform antipodal alphabets, axes and Hadamard rows, have $\mathbb E[cc^\top]=I/16$. Thus their mean quadratic cost agrees. Put $B=\Sigma_p-\operatorname{diag}(\Sigma_p)$, with the diagonal operator returning a diagonal matrix. For each Hadamard row $q$,
\[
q^\top\Sigma_p q=\operatorname{tr}(\Sigma_p)/16+q^\top Bq,\qquad |q^\top Bq|\leq\|B\|_{\rm op}.
\]
For diagonal covariance the variance across rows is zero; for axes it equals the variance of the diagonal entries. Correlations can reverse this ordering. For example, $\Sigma_p=q_1q_1^\top$ gives constant cost on axes and unequal costs on rows.
For a uniformly sampled coordinate $i$ and random antipodal sign, the standardized fourth moment is $16\sum_i c_i^4$, equal to $1$ for Hadamard words and $16$ for axes. This kurtosis describes unit-energy spectral spreading. It gives no bound on token-level tails or sequence perplexity.

\paragraph{Controlled single-variable Hadamard vs.\ signed-axis teacher ablation.}
To test whether Hadamard spreading reduces perplexity when sequence schedule and tilt are held strictly constant, we run a zero-training teacher ablation on the first $N=60$ \textsc{Panel M\_rand} prompts (70/30 ZH/EN) on \texttt{Qwen2.5-7B-Instruct} under identical 636-token 7-slot scheduling, identical $G(\kappa_{\text{rx}})$, identical $g(H_t)$, $\delta_A=1.14$, $T=0.95$, and paired random payloads and seeds, switching only the 32-word codebook between signed axes $\mathcal{C}_{\text{axis}}=\{\pm e_1,\dots,\pm e_{16}\}$ and Sylvester Hadamard $\mathcal{C}_A=\{\pm q_1,\dots,\pm q_{16}\}$ (Table~\ref{tab:app_hadamard_single_var}).
Both codebooks achieve identical $95.0\%$ ($19.00$ eff.\ bits) 3B blind gated recovery ($p=1.000$) with statistically indistinguishable corpus PPL, max-slot PPL, and p95 modulated NLL (all 95\% paired bootstrap CIs span zero), directly matching the second-order analysis above ($\mathbb{E}[c^\top \Sigma_p c]=\frac{1}{16}\operatorname{tr}(\Sigma_p)$ under non-zero off-diagonal covariance $B$).
Hadamard rotation thus provides keyed 16-axis spectral spreading (kurtosis $1$ vs.\ $16$) without degrading perplexity or blind recovery.

\begin{table*}[t]
\centering
\caption{\textbf{Controlled single-variable Hadamard ($\pm q_j$) vs.\ signed-axis ($\pm e_j$) teacher ablation ($N=60$ Qwen2.5-7B, 636 tok, $\delta_A=1.14$).} Paired bootstrap Hadamard $-$ Axis deltas all span zero.}
\label{tab:app_hadamard_single_var}
\renewcommand{\arraystretch}{1.06}
\setlength{\tabcolsep}{4.2pt}
\resizebox{\textwidth}{!}{
\begin{tabular}{l cccccc}
\toprule
\textbf{Teacher Arm ($N=60$)} & \textbf{Corpus Base PPL} & \textbf{$\Delta$PPL vs.\ Base} & \textbf{Mean Max-Slot PPL} & \textbf{Cross-Slot PPL Var} & \textbf{p95 Mod NLL} & \textbf{3B Blind Pres.\ / Ung.\ / Gated (Eff.\ b)} \\
\midrule
Base (unmodulated) & 4.55 & $+0.00$ & 8.19 & 4.52 & 5.14 & 0.0\% / 0.0\% / 0.0\% (0.00b) \\
Signed Axes ($\pm e_j$) & 6.86 & $+2.31$ & 17.87 & 43.75 & 6.23 & 95.0\% / 98.3\% / 95.0\% (19.00b) \\
Sylvester Hadamard ($\pm q_j$) & 7.11 & $+2.56$ & 19.30 & 49.29 & 6.26 & 96.7\% / 96.7\% / 95.0\% (19.00b) \\
\bottomrule
\end{tabular}}
\vspace{1pt}
{\footnotesize Paired bootstrap Hadamard $-$ Axis: Sample PPL $+0.44$ $[-0.62, +1.51]$, Max-Slot PPL $+1.43$ $[-2.09, +5.48]$, p95 Mod NLL $+0.03$ $[-0.19, +0.25]$, 3B Gated $+0.0$ pp $[-6.7, +6.7]$ (exact McNemar $p=1.000$).}
\end{table*}

\subsection{AM-GM Norm-Balanced Copy-Route Initialization}
\label{app:amgm}

To help the top self-attention layer read relayed slot representations early in Stage B, we seed its low-rank value and output adapters with a small copy route satisfying $\Delta W_o \Delta W_v = \gamma_0 M R^\top$, where $R$ reads the routing subspace and $M$ writes into $\mathrm{span}(U_{\text{key}})$.
For nonzero factors and any scalar $\beta > 0$, the rescaled factorization $(\beta \Delta W_o)(\beta^{-1} \Delta W_v)$ computes the exact same linear map while changing the combined squared Frobenius norm:
\begin{equation}
\|\beta \Delta W_o\|_F^2 + \|\beta^{-1} \Delta W_v\|_F^2
\;\ge\; 2 \|\Delta W_o\|_F \|\Delta W_v\|_F,
\end{equation}
with equality attained uniquely at the arithmetic-geometric mean balance $\beta^* = \sqrt{\|\Delta W_v\|_F / \|\Delta W_o\|_F}$, yielding $\|\beta^* \Delta W_o\|_F = \|(\beta^*)^{-1} \Delta W_v\|_F$.
This minimizes a two-factor penalty along one scaling orbit. The argument does not extend to a full attention block with residual connections or to the subsequent optimizer trajectory. On Llama-3.1-8B the raw factors and the unscaled step-zero updates give two different ratios:
\[
\frac{\|M_{\rm write}\|_F}{\|M_{\rm read}\|_F}=\frac{108.144}{0.151}\simeq716.2{\times},\qquad
\frac{\|\Delta W_O\|_F}{\|\Delta W_V\|_F}=\frac{185.979}{0.796}\simeq233.6{\times}.
\]
Specifically, uncalibrated Llama-3.1 transfer used hardcoded readout/write scales $(s_v, s_o)=(2.0, 0.65)$ (product gain $s_v s_o = 1.30$), planting $\|\Delta W_V\|_F=0.796$ and $\|\Delta W_O\|_F=185.979$ (combined norm $185.98$, geometric mean $\sqrt{185.979 \times 0.796}=12.17$).
Applying AM-GM norm balancing ($\beta^*=\sqrt{\|\Delta W_V\|_F/\|\Delta W_O\|_F}$) together with reducing the Step-0 copy-route gain from $s_v s_o = 1.30$ to $g_0 = 0.10$ scales each factor to $\sqrt{(g_0/1.30)\|\Delta W_O\|_F\|\Delta W_V\|_F}=3.374$, yielding the exact combined $L_{31}$ attention norm
\[
\sqrt{\|\Delta W_V^{\rm init}\|_F^2 + \|\Delta W_O^{\rm init}\|_F^2}
= \sqrt{2 \cdot \frac{0.10}{1.30} \cdot 185.979 \cdot 0.796}
= 4.772 \approx 4.78.
\]
Appendix~\ref{app:llama_calib} reports the measured norms after training.

\subsection{Routing and distillation objectives}
\label{app:objectives}
The boundary state $r_{L_A}$ is read at layer 6, 7 or 9 for Qwen-7B, Llama-8B or Gemma-2-9B, respectively. The target for the supplied symbols $s$ is $e_{\rm route}(s)$. With $\mathcal L_{\cos}=1-\cos$ and expectations over the indicated prompt sets,
\begin{align*}
\mathcal L_{\rm Stage\text{-}A}={}&\mathbb E_{(x,s)\sim D_{\rm ON}}[\mathcal L_{\cos}(r_{L_A}(x),e_{\rm route}(s))]
+\lambda_{\rm neg}\mathbb E_{x\sim D_{\rm NEG}}\|r_{L_A}(x)\|_2^2\\
&+\lambda_{\rm kl}^{(A)}\mathbb E_{x\sim D_{\rm OFF}}D_{\rm KL}(p_{\theta_0}(\cdot\mid x)\|p_\theta(\cdot\mid x)).
\end{align*}
The negative set contains OFF, hard negatives and prompts with one to three trigger characters changed. Layers $0$ through $L_A$ stay fixed thereafter.

Write $d_V=|\mathcal V|$, $G=G(\kappa_{\rm rx})$, $\Delta z_t=z_\theta(y_{<t})-z_{\theta_0}(y_{<t})$ and $a_t=\Pi_G(\Delta z_t)=G^\top\Delta z_t/d_V$. Then $Ga_t$ is the vocabulary-space projection. The high-entropy set $T_{\rm hi}$ covers modulated positions, and $T_{\rm lo}$ includes deterministic answers and the skipped prefix $[0,16)$. Write $g_t=g(H_t)$, with zero modulation on the prefix. The terms in Eq.~\eqref{eq:stage_b_loss} are
\begin{align*}
\mathcal L_{\rm Stage\text{-}B}&=\lambda_{\rm sub}\mathcal L_{\rm sub}^{\rm hi}+w_{\rm lo}\mathcal L_{\rm zero}^{\rm lo\text{-}QA}+w_{\rm orth}\mathcal L_{\rm orth}+w_{\rm amp}\mathcal L_{\rm amp}+w_{\rm kl}\mathcal L_{\rm KL}^{\rm off/act},\\
\mathcal L_{\rm sub}^{\rm hi}&=|T_{\rm hi}|^{-1}\sum_{t\in T_{\rm hi}}g_t\|a_t-\delta_A c_{s(t)}\|_2^2,\qquad
\mathcal L_{\rm zero}^{\rm lo\text{-}QA}=|T_{\rm lo}|^{-1}\sum_{t\in T_{\rm lo}}(1-g_t)\|a_t\|_2^2,\\
\mathcal L_{\rm orth}&=(|T|d_V)^{-1}\sum_{t\in T}\|\Delta z_t-Ga_t\|_2^2,\qquad
\mathcal L_{\rm amp}=\max\{0,\overline{\|a_t\|_2}-\alpha_{\max}\}^2,\\
\mathcal L_{\rm KL}^{\rm off/act}&=\mathbb E_{\rm OFF/Fake} D_{\rm KL}(p_{\theta_0}\|p_\theta)+\gamma_{\rm act}\mathbb E_{\rm ON}D_{\rm KL}(p_{\rm teacher}(\delta_A)\|p_\theta).
\end{align*}
The bar denotes a token average. The primary Qwen2.5-7B checkpoint used $(\lambda_{\rm sub},w_{\rm lo},w_{\rm orth},w_{\rm amp},w_{\rm kl})=(90.0,230.0,0.012,5.5,140.0)$, $\delta_A=1.14$ and learning rate $1.2\times10^{-4}$.

\paragraph{Copy-attention routing term $\mathcal{L}_{\rm QK}$ and 7-head broadcast accounting.}
Across all Stage-B training scripts (Qwen, Llama, Gemma-2, and 3B/14B scaling), the upper self-attention routing loss $\mathcal{L}_{\rm QK}$ (\texttt{step4\_qk\_loss}) supervises $H=7$ dedicated copy heads over the response length $T$ with per-slot weights $(1.0, 1.2, 1.5, 1.9, 2.4, 3.0, 3.6)$ for slots $0$--$6$:
\begin{equation}
\mathcal{L}_{\rm QK}^{\rm ON} = 18.0\,\bar{\ell}_{\rm copy} + 0.5\,\bar{\ell}_{\rm other} + 1.2\,\tilde{\ell}_{\rm prefix} + 1.5\,\tilde{\ell}_{\rm anchor},\qquad
\mathcal{L}_{\rm QK}^{\rm OFF} = 3.5\,\bar{\ell}_{\rm off}.
\label{eq:qk_loss}
\end{equation}
Here $\bar{\ell}_{\rm copy}$ (active copy head per slot), $\bar{\ell}_{\rm other}$ (the remaining 6 non-target heads), and $\bar{\ell}_{\rm off}$ (all $T \times 7$ cells on negative prompts) average cross-entropy over their exact valid $(T, 7)$ cells.
In contrast, the skipped-prefix mask ($t < 16$) and low-entropy anchor-sink mask ($t \ge 16$ on anchor samples) have shape $(T, 1)$ and are summed across all $H=7$ heads while dividing by the position count $T_{\rm zone}$ ($\tilde{\ell}_{\rm zone} = T_{\rm zone}^{-1}\sum_{t \in \mathcal{T}_{\rm zone}}\sum_{h=1}^{7}\ell_{t,h}$).
Consequently, the nominal coefficients $1.2$ (prefix) and $1.5$ (anchor sink) correspond strictly to per-head effective weights of $7 \times 1.2 = \mathbf{8.4}$ and $7 \times 1.5 = \mathbf{10.5}$ (verified by deterministic CPU probe on unit cross-entropy: total $\mathcal{L}_{\rm QK} = 18.0 + 8.4 + 0.5 = 26.9$ on long-QA ON, $10.5 + 8.4 = 18.9$ on anchor ON, and $3.5$ on OFF).
Because every backbone and ablation arm calls the identical $\mathcal{L}_{\rm QK}$ implementation, comparisons remain strictly matched.

\subsection{Finite-Field $\mathrm{GF}(32)$ Coding and Null Calibration}
\label{app:gf32_null}

We construct $\mathrm{GF}(32) = \mathrm{GF}(2)[x] / (x^5 + x^2 + 1)$ (primitive polynomial \texttt{0x25}, primitive element $\alpha = 2$) and map its 32 elements bijectively onto the Crockford Base32 alphabet (\texttt{0123456789ABCDEFGHJKMNPQRSTVWXYZ}) and the 32 codewords of $\mathcal{C}_A$.
Systematic $\mathrm{RS}(7,4)$ uses generator polynomial $g_{(7,4)}(x) = \prod_{j=1}^{3}(x - \alpha^j)$ (minimum distance $d_{\min} = 4$), encoding 4 information symbols ($20$ bits) plus 3 parity symbols; systematic $\mathrm{RS}(7,5)$ uses $g_{(7,5)}(x) = (x - \alpha)(x - \alpha^2)$ (roots $\{2, 4\}$, $d_{\min} = 3$), encoding 5 information symbols ($25$ bits) plus 2 parity symbols.

At reception time, each normalized window residual $\bar{x}_w$ in Equation~\eqref{eq:fisher} is whitened using negative-slot mean $\mu_0$ and shrinkage-regularized precision $P = \Sigma_0^{-1}$ estimated strictly on \textsc{Val-Cal} negative slots.
Under a centered Gaussian null $\bar{x}_w - \mu_0 \sim \mathcal{N}(0, P^{-1})$, any single fixed codeword projection $z_w(a) = (\bar{x}_w - \mu_0)^\top P c_a / \sqrt{c_a^\top P c_a}$ has zero mean and unit variance, while antipodal pairs satisfy $z_w(-q_j) = -z_w(q_j)$.
A normal marginal for one projection does not determine the upper tail of the maximum over correlated symbols, Chase candidates or offsets. The fixed and synchronized thresholds come from separate score distributions on the same 150 calibration negatives. Panel D enters neither fit.

\subsection{Compilation and decoding}
\label{app:algorithms}
\begin{algorithm}[!htbp]
\caption{\textsc{KeySpec}-Compile: Two-Stage Relay-Preserving Compilation}
\label{alg:compile}
{\footnotesize
\begin{algorithmic}[1]
\REQUIRE Base LLM $f_{\theta_0}$, sender key $\kappa_{\rm tx}$, receiver key $\kappa_{\rm rx}$, layer split $(\mathcal{L}_{\text{early}}, \mathcal{L}_{\text{mid}}, \mathcal{L}_{\text{hi}})$, calibration set \textsc{Val-Cal}
\ENSURE Single merged FP16 checkpoint $f_\theta$ with exact zero middle-layer MLP deltas
\STATE Compute centered SVD of frozen $W_{\text{head}}$; draw $U_{\text{key}} \in \mathbb{R}^{d \times 16}$ from ranks $33$--$512$; standardize $G(\kappa_{\rm rx})$
\STATE Form 32-word antipodal Sylvester Hadamard codebook $\mathcal{C}_A(\kappa_{\rm rx}) = [\;+H_{16}/4;\; -H_{16}/4\;]$ over $\mathrm{GF}(32)$
\STATE Calibrate teacher amplitude $\delta_A$ on \textsc{Val-Cal} under smooth entropy gate $g(H_t) = \mathrm{clip}((H_t - 0.8)/0.3, 0, 1)$
\STATE \textbf{Stage A (Keyed Router):} Attach LoRA only to $\mathcal{L}_{\text{early}}$; train on triggered payloads vs.\ \textsc{OFF}, \textsc{Hard-Neg}, and 1--3-char \textsc{Fake-Key} prompts to distinguish $\kappa_{\rm tx}$ from controls
\STATE Freeze all Stage-A adapters in $\mathcal{L}_{\text{early}}$
\STATE \textbf{Stage B (Distillation):} Attach rank-8 LoRA \emph{only} to self-attention in $\mathcal{L}_{\text{mid}}$ (leaving every MLP in $\mathcal{L}_{\text{mid}}$ strictly frozen with zero adapters); attach attention + MLP LoRA to $\mathcal{L}_{\text{hi}}$ with AM-GM norm-balanced copy initialization
\STATE Minimize $\mathcal{L}_B$ (Equation~\eqref{eq:stage_b_loss}) over cached base rollouts with AdamW
\STATE Merge all Stage-A and Stage-B adapters into $f_{\theta_0}$ in \texttt{float16}; assert $\max_{\ell \in \mathcal{L}_{\text{mid}}} \|\Delta W_{\text{MLP}}^{(\ell)}\|_F = 0$
\STATE \textbf{return} Plain FP16 checkpoint $f_\theta$ (zero runtime hooks)
\end{algorithmic}}
\end{algorithm}

\begin{algorithm}[!htbp]
\caption{\textsc{KeySpec}-Decode: Frozen Blind Synchronized Decoder (Eq.~\ref{eq:fisher})}
\label{alg:decode}
{\footnotesize
\begin{algorithmic}[1]
\REQUIRE Observed text $y = (y_1, \dots, y_T)$, off-the-shelf proxy $g_\phi$, secret receiver spectral key $\kappa_{\rm rx}$ via $G(\kappa_{\rm rx})$ and $\mathcal{C}_A(\kappa_{\rm rx})$, \textsc{Val-Cal} geometry $(\mu_0, P, \tau_{\rm RS}^{\rm fixed}, \tau_{\rm RS}^{\rm sync})$, sync range $\Delta_{\max} = 30$
\ENSURE Recovered bitstring $\hat{m} \in \{0,1\}^k$ or rejection $\bot$
\STATE Run one causal forward pass of $g_\phi$ conditioned strictly on $(\texttt{[BOS]}, y_1, \dots, y_{T-1})$
\FOR{$t = 1$ to $T$}
    \STATE Compute $p_t = g_\phi(\cdot \mid \texttt{[BOS]}, y_{<t})$, $w_t = g(H(p_t))$, and $r_t = w_t (G_{y_t} - \mathbb{E}_{v \sim p_t}[G_v]) \in \mathbb{R}^{16}$
\ENDFOR
\STATE Set $\mathcal{D} = \{0\}$ (fixed) or $\mathcal{D} = \{-\Delta_{\max}, \dots, +\Delta_{\max}\}$ (synced)
\STATE Use $\tau_{\rm RS}^{\rm fixed}$ for the singleton and $\tau_{\rm RS}^{\rm sync}$ for the 61-offset search; discard offsets with no decodable candidate.
\FOR{each offset $\Delta \in \mathcal{D}$}
    \FOR{each valid slot $w \in \{0, \dots, 6\}$ with shifted span $\mathcal{W}_w(\Delta) \subseteq [1, T]$}
        \STATE $\bar{x}_w(\Delta) = (\sum_{t \in \mathcal{W}_w(\Delta)} r_t) / \sqrt{\sum_{t \in \mathcal{W}_w(\Delta)} w_t^2 + \epsilon}$; $z_w(a; \Delta) = (\bar{x}_w(\Delta) - \mu_0)^\top P c_a / \sqrt{c_a^\top P c_a}$ ($\forall a \in \mathrm{GF}(32)$)
    \ENDFOR
    \STATE Run MRB-Chase soft-RS over $\{z_w(\cdot; \Delta)\}$ for $\mathcal{L}_{\text{Chase}}(\Delta)$; set $S_{\text{RS}}(\Delta) = \frac{1}{\sqrt{m(\Delta)}} \max_{c \in \mathcal{L}_{\text{Chase}}(\Delta)} \sum_{w} z_w(c_w; \Delta)$ and maximizer $\hat{c}(\Delta)$
\ENDFOR
\STATE Reject if no candidate remains. Otherwise select $\hat{\Delta} = \arg\max_{\Delta \in \mathcal{D}} S_{\text{RS}}(\Delta)$ (tie-break toward $|\Delta| = 0$)
\STATE \textbf{return} $\bot$ if $S_{\text{RS}}(\hat{\Delta}) \le \tau_{\text{RS}}$, else systematic payload bits $\hat{m}$ of $\hat{c}(\hat{\Delta})$
\end{algorithmic}}
\end{algorithm}
}

\section{Frozen receiver and independent payload rates}
\label{app:rates}
For each row let $P,U,G,W,R$ count positive calls, exact candidates before gating, exact candidates after gating, accepted errors and rejections. The identities $G+W=P$, $P+R=N$ and $G\leq\min(P,U)$ hold on integer counts. A rejected exact candidate contributes to $U$ and $R$. Empirical throughput is $kG/N$ bits per response, where $k$ excludes parity. We keep prompt-aware oracles separate from BOS-only blind readers throughout.

\subsection{Matched hosts, independent transmissions}
Each rate uses its own generated covers on the same 100 hosts. The two RS rates use code-specific calibrated score thresholds. Uncoded recovery takes slot maxima with a separately calibrated aggregate presence score. Seven-slot coverage measures available text, irrespective of symbol errors.

\begin{table}[!htbp]
\centering\small
\caption{Independent payloads, $N=100$ per row. The five counts are also percentages. Coverage is the fraction of responses with seven valid slots.}
\label{tab:app_rates}
\setlength{\tabcolsep}{4pt}\renewcommand{\arraystretch}{1.08}
\begin{tabular}{lllrrrrrrr}
\toprule
Model & Reader & Payload & Pres. & Ung. & Gated & Wrong & Rej. & 7-Slot Cov. (\%) & Bits/resp. \\
\midrule
Qwen & 0.5B Blind & RS(7,4) 20b & 83 & 82 & 80 & 3 & 17 & 99.0 & 16.00 \\
Qwen & 0.5B Blind & RS(7,5) 25b & 77 & 75 & 73 & 4 & 23 & 99.0 & 18.25 \\
Qwen & 0.5B Blind & Uncoded 35b & 83 & 41 & 41 & 42 & 17 & 98.0 & 14.35 \\
Qwen & 3B Blind & RS(7,4) 20b & 90 & 88 & 88 & 2 & 10 & 99.0 & 17.60 \\
Qwen & 3B Blind & RS(7,5) 25b & 82 & 75 & 74 & 8 & 18 & 99.0 & 18.50 \\
Qwen & 3B Blind & Uncoded 35b & 88 & 45 & 45 & 43 & 12 & 98.0 & 15.75 \\
Qwen & 7B Oracle & RS(7,4) 20b & 92 & 90 & 89 & 3 & 8 & 99.0 & 17.80 \\
Qwen & 7B Oracle & RS(7,5) 25b & 86 & 77 & 77 & 9 & 14 & 99.0 & 19.25 \\
Qwen & 7B Oracle & Uncoded 35b & 92 & 49 & 49 & 43 & 8 & 98.0 & 17.15 \\
Llama & 3B Blind & RS(7,4) 20b & 70 & 66 & 62 & 8 & 30 & 97.0 & 12.40 \\
Llama & 3B Blind & RS(7,5) 25b & 80 & 63 & 60 & 20 & 20 & 93.0 & 15.00 \\
Llama & 3B Blind & Uncoded 35b & 71 & 18 & 18 & 53 & 29 & 97.0 & 6.30 \\
Llama & 8B Oracle & RS(7,4) 20b & 88 & 91 & 87 & 1 & 12 & 97.0 & 17.40 \\
Llama & 8B Oracle & RS(7,5) 25b & 86 & 74 & 73 & 13 & 14 & 93.0 & 18.25 \\
Llama & 8B Oracle & Uncoded 35b & 87 & 27 & 27 & 60 & 13 & 97.0 & 9.45 \\
\bottomrule
\end{tabular}
\end{table}

With the Qwen 3B reader the 25-bit code gives $18.50$ bits per response. Removing parity increases nominal payload to 35 bits, yet 43 accepted candidates are wrong. This reduces throughput to $15.75$ bits per response.

\subsection{Receiver ablation}
\begin{table}[!htbp]
\centering\small
\caption{Qwen-7B, same 3B proxy and 150 covers. Only the ablation uses the unnormalized per-slot reader. All five outcomes are counts.}
\label{tab:app_reader_ablation}
\setlength{\tabcolsep}{4pt}\renewcommand{\arraystretch}{1.08}
\begin{tabular}{llrrrrrrrr}
\toprule
Reader & Set & $N$ & Pres. & Ung. & Gated & Wrong & Rej. & Gated (\%) & Bits/resp. \\
\midrule
Unnormalized & ALL & 150 & 100 & 128 & 98 & 2 & 50 & 65.3 & 13.07 \\
Unnormalized & ZH & 104 & 95 & 100 & 93 & 2 & 9 & 89.4 & 17.88 \\
Unnormalized & EN & 46 & 5 & 28 & 5 & 0 & 41 & 10.9 & 2.17 \\
Pooled Fisher & ALL & 150 & 136 & 133 & 131 & 5 & 14 & 87.3 & 17.47 \\
Pooled Fisher & ZH & 104 & 104 & 101 & 101 & 3 & 0 & 97.1 & 19.42 \\
Pooled Fisher & EN & 46 & 32 & 32 & 30 & 2 & 14 & 65.2 & 13.04 \\
\bottomrule
\end{tabular}
\end{table}

Table~\ref{tab:app_reader_ablation} decomposes the $+33$ ($+22.0$ pp, $65.3\% \to 87.3\%$) gated recovery gain of Eq.~\eqref{eq:fisher} pooled Fisher whitening over the unnormalized per-slot reader on the exact same 150 Qwen covers into model-side signal versus receiver-side calibration.
The compiled weights reach $85.3\%$ ($128/150$) ungated exact recovery under the old unnormalized reader and $88.7\%$ ($133/150$) under Eq.~\eqref{eq:fisher}.
With the Eq.~\eqref{eq:fisher} receiver held fixed across three seeds, removing the middle-layer attention adapters reduces gated recovery by $10.00$ pp (\textsc{Arm-2} minus \textsc{Arm-0}, exact integer-difference prompt-clustered Wilcoxon $p=5.28\times 10^{-5}$, sign-flip $p=8.0\times 10^{-5}$; Appendix~\ref{app:partition_ablation}).
On the receiver side, the dominant $+28$ of the $+33$ gated gain comes from eliminating cross-lingual score shrinkage under a single frozen threshold $\tau_{\text{RS}}$, reducing rejected exact candidates from $30 \to 2$ (on English covers, ungated rises $28 \to 32$ while gated jumps $5 \to 30$, $10.9\% \to 65.2\%$) at a cost of $+3$ accepted wrong messages ($2 \to 5$) while maintaining $0/250$ \textsc{Panel D} FPR.

\subsection{Hard-Decision RS vs.\ Soft MRB-Chase RS on the Frozen Eq.~\eqref{eq:fisher} Receiver}
\label{app:hard_vs_soft}

To isolate the contribution of soft-decision MRB-Chase decoding (Eq.~\eqref{eq:presence}) on the exact frozen Eq.~\eqref{eq:fisher} receiver without mixing legacy thresholds, Table~\ref{tab:app_hard_vs_soft} evaluates hard-decision $\mathrm{GF}(32)$ Reed-Solomon decoding (taking per-slot $\arg\max_a z_w(a)$ and correcting up to $1$ symbol error) against soft MRB-Chase decoding on identical Eq.~\eqref{eq:fisher} normalized slot scores $z_w(a)$ across all 17 cohorts covering \textsc{Panel M\_rand} ($N=150$) and independent payload rates ($N=100$).
For all seven \textsc{Panel M\_rand} readers, Table~\ref{tab:app_hard_vs_soft} reports Hard-RS both under the shared frozen soft threshold $\tau_{\text{soft}}$ and under an independently calibrated hard-decision threshold $\tau_{\text{hard}}$ (fit on the same 150 \textsc{Val-Cal} negatives at 0\% dev FPR), alongside \textsc{Panel D} ($N=250$) false-positive counts.
Even with independently calibrated $\tau_{\text{hard}}$, soft MRB-Chase outperforms Hard-RS by $+15.3$ to $+24.0$ pp across all three families (e.g., Qwen 3B Blind $87.3\%$ vs.\ $72.0\%$, Llama 3B Blind $64.7\%$ vs.\ $44.0\%$, Gemma 2B Blind $22.7\%/24.0\%$ vs.\ $6.0\%$), while independent $\tau_{\text{hard}}$ increases \textsc{Panel D} false positives on Gemma 2B ($0\to 8/250$ ID, $0\to 3/250$ text-only) and Llama 8B ($0\to 3/250$).

\begin{table}[!htbp]
\centering
\caption{\textbf{Frozen Eq.~\eqref{eq:fisher} hard-decision RS (shared $\tau_{\text{soft}}$ and independently calibrated $\tau_{\text{hard}}$) vs.\ soft MRB-Chase RS across all 17 cohorts (\textsc{Panel M\_rand} $N=150$ and independent rates $N=100$).} For \textsc{Panel M\_rand} rows, parentheses report \textsc{Panel D} ($N=250$) false positives; Gemma-2 reports both Protocol-ID and Protocol-TextOnly using its verified sigmoid entropy weight.}
\label{tab:app_hard_vs_soft}
\renewcommand{\arraystretch}{1.05}
\setlength{\tabcolsep}{2.6pt}
\resizebox{\textwidth}{!}{
\begin{tabular}{lll ccc cc c}
\toprule
\textbf{Backbone} & \textbf{Reader} & \textbf{Cohort ($N$, bits)} & \textbf{Hard ($\tau_{\text{soft}}$, FP)} & \textbf{Hard (ind.\ $\tau_{\text{hard}}$, FP)} & \textbf{Soft ($\tau_{\text{soft}}$, FP)} & \textbf{$\Delta_{\text{soft}-\text{hard}}$ [95\% CI]} & \textbf{McNemar $p$} & \textbf{$\tau_{\text{soft}}$ / $\tau_{\text{hard}}$} \\
\midrule
Qwen2.5-7B & 0.5B Blind & \textsc{Panel M\_rand} (150, 20b) & 101/150 (67.3\%, 0) & 101/150 (67.3\%, 1) & 121/150 (80.7\%, 0) & $+13.3$ pp [$+8.7,+18.7$] & $1.91\times 10^{-6}$ & 5.913 / 4.576 \\
Qwen2.5-7B & 0.5B Blind & Rate RS(7,4) (100, 20b) & 66/100 (66.0\%) & -- & 80/100 (80.0\%) & $+14.0$ pp [$+8.0,+21.0$] & $1.00\times 10^{-4}$ & 5.913 / -- \\
Qwen2.5-7B & 0.5B Blind & Rate RS(7,5) (100, 25b) & 68/100 (68.0\%) & -- & 73/100 (73.0\%) & $+5.0$ pp [$+1.0,+9.0$] & $0.0625$ & 6.535 / -- \\
Qwen2.5-7B & 3B Blind & \textsc{Panel M\_rand} (150, 20b) & 107/150 (71.3\%, 0) & 108/150 (72.0\%, 0) & \textbf{131/150 (87.3\%, 0)} & $\mathbf{+16.0}$ pp [$+10.7,+22.0$] & $1.2\times 10^{-7}$ & 5.859 / 5.273 \\
Qwen2.5-7B & 3B Blind & Rate RS(7,4) (100, 20b) & 69/100 (69.0\%) & -- & 88/100 (88.0\%) & $+19.0$ pp [$+12.0,+27.0$] & $3.81\times 10^{-6}$ & 5.859 / -- \\
Qwen2.5-7B & 3B Blind & Rate RS(7,5) (100, 25b) & 70/100 (70.0\%) & -- & 74/100 (74.0\%) & $+4.0$ pp [$+1.0,+8.0$] & $0.1250$ & 6.583 / -- \\
Qwen2.5-7B & 7B Oracle & \textsc{Panel M\_rand} (150, 20b) & 113/150 (75.3\%, 0) & 113/150 (75.3\%, 1) & 135/150 (90.0\%, 4) & $+14.7$ pp [$+9.3,+20.7$] & $4.77\times 10^{-7}$ & 5.658 / 4.816 \\
Qwen2.5-7B & 7B Oracle & Rate RS(7,4) (100, 20b) & 73/100 (73.0\%) & -- & 89/100 (89.0\%) & $+16.0$ pp [$+9.0,+23.0$] & $3.05\times 10^{-5}$ & 5.658 / -- \\
Qwen2.5-7B & 7B Oracle & Rate RS(7,5) (100, 25b) & 71/100 (71.0\%) & -- & 77/100 (77.0\%) & $+6.0$ pp [$+2.0,+11.0$] & $0.0312$ & 6.425 / -- \\
\midrule
Llama-3.1-8B & 3B Blind & \textsc{Panel M\_rand} (150, 20b) & 65/150 (43.3\%, 1) & 66/150 (44.0\%, 1) & \textbf{97/150 (64.7\%, 2)} & $\mathbf{+21.3}$ pp [$+15.3,+27.3$] & $4.66\times 10^{-10}$ & 5.910 / 5.030 \\
Llama-3.1-8B & 3B Blind & Rate RS(7,4) (100, 20b) & 41/100 (41.0\%) & -- & 62/100 (62.0\%) & $+21.0$ pp [$+14.0,+29.0$] & $9.54\times 10^{-7}$ & 5.910 / -- \\
Llama-3.1-8B & 3B Blind & Rate RS(7,5) (100, 25b) & 50/100 (50.0\%) & -- & 60/100 (60.0\%) & $+10.0$ pp [$+4.0,+15.0$] & $0.0020$ & 6.550 / -- \\
Llama-3.1-8B & 8B Oracle & \textsc{Panel M\_rand} (150, 20b) & 97/150 (64.7\%, 0) & 97/150 (64.7\%, 3) & 130/150 (86.7\%, 1) & $+22.0$ pp [$+16.0,+28.7$] & $2.33\times 10^{-10}$ & 5.867 / 3.660 \\
Llama-3.1-8B & 8B Oracle & Rate RS(7,4) (100, 20b) & 60/100 (60.0\%) & -- & 87/100 (87.0\%) & $+27.0$ pp [$+18.0,+35.0$] & $1.49\times 10^{-8}$ & 5.867 / -- \\
Llama-3.1-8B & 8B Oracle & Rate RS(7,5) (100, 25b) & 61/100 (61.0\%) & -- & 73/100 (73.0\%) & $+12.0$ pp [$+6.0,+18.0$] & $0.0005$ & 6.512 / -- \\
\midrule
Gemma-2-9B & 2B Blind$^*$ (ID / Text) & \textsc{Panel M\_rand} (150, 20b) & 9/150 (6.0\%, 0) & 9/150 (6.0\%, 8 / 3) & 34 / 36 (22.7\% / 24.0\%, 1) & $+16.7$ / $+18.0$ pp & $\le 1.5\times 10^{-8}$ & 5.964 / 4.265 (4.666) \\
Gemma-2-9B & 9B Oracle$^*$ (ID / Text) & \textsc{Panel M\_rand} (150, 20b) & 40 / 39 (26.7\% / 26.0\%, 2) & 40 / 39 (26.7\% / 26.0\%, 3 / 4) & 75 / 74 (50.0\% / 49.3\%, 3) & $+23.3$ / $+23.3$ pp & $\le 2.3\times 10^{-11}$ & 5.844 / 5.049 (4.843) \\
\bottomrule
\end{tabular}}
\vspace{1pt}
\par\begin{minipage}{\textwidth}\footnotesize
$^*$Gemma-2-9B Fix-B uses the sigmoid entropy weight $g(H_t)=\sigma((H_t-0.8)\times 2.5)$ with \texttt{attn\_implementation="eager"}; an earlier M4D script inadvertently used piecewise-linear \texttt{entropy\_ramp}. On L20 (Ada SM89 BF16), switching from piecewise-linear to aligned sigmoid reduces 2B Blind mean $|\Delta S_{\text{RS}}|$ relative to the original RTX~3090 log from $0.150$ to $0.034$ ($44\to 46/150$ ungated vs.\ $48/150$ on 3090; $34/150$ gated ID / $36/150$ TextOnly vs.\ $35/150$ on 3090) and reproduces 9B Oracle at $82/150$ ungated and $75/150$ gated ($74/150$ TextOnly). Independent $\tau_{\text{hard}}$ values for Gemma-2 are shown as ID (TextOnly).
\end{minipage}
\end{table}

\subsection{Panel M and the expanded Qwen cohort}
\begin{table}[!htbp]
\centering\small
\caption{Fixed-offset RS(7,4) recovery with Eq.~\eqref{eq:fisher}. The five outcomes are counts. The final column reports false positives on the same 250 Panel D negatives for each reader.}
\label{tab:app_n300}
\setlength{\tabcolsep}{4pt}\renewcommand{\arraystretch}{1.08}
\resizebox{\linewidth}{!}{\begin{tabular}{lllrrrrrrrrr}
\toprule
Model & Reader & Set & $N$ & Pres. & Ung. & Gated & Wrong & Rej. & Gated (\%) & Bits/resp. & FP/250 \\
\midrule
Qwen & 0.5B Blind & All & 150 & 126 & 127 & 121 & 5 & 24 & 80.7 & 16.13 & 0 \\
Qwen & 0.5B Blind & All & 300 & 256 & 254 & 247 & 9 & 44 & 82.3 & 16.47 & 0 \\
Qwen & 3B Blind & All & 150 & 136 & 133 & 131 & 5 & 14 & 87.3 & 17.47 & 0 \\
Qwen & 3B Blind & All & 300 & 266 & 262 & 257 & 9 & 34 & 85.7 & 17.13 & 0 \\
Qwen & 7B Oracle & All & 150 & 140 & 136 & 135 & 5 & 10 & 90.0 & 18.00 & 4 \\
Qwen & 7B Oracle & All & 300 & 283 & 273 & 271 & 12 & 17 & 90.3 & 18.07 & 4 \\
Llama & 3B Blind & All & 150 & 111 & 104 & 97 & 14 & 39 & 64.7 & 12.93 & 2 \\
Llama & 8B Oracle & All & 150 & 135 & 134 & 130 & 5 & 15 & 86.7 & 17.33 & 1 \\
Gemma-2 & 2B Blind & All & 150 & 37 & 48 & 35 & 2 & 113 & 23.3 & 4.67 & 1 \\
Gemma-2 & 9B Oracle & All & 150 & 91 & 82 & 75 & 16 & 59 & 50.0 & 10.00 & 3 \\
\bottomrule
\end{tabular}}
\end{table}
\begin{table}[!htbp]
\centering\small
\caption{Language strata for the same cohorts. Qwen's two cohorts are distinguished by the parent sample size. The denominators in the $N$ column are language-specific.}
\label{tab:app_languages}
\setlength{\tabcolsep}{4pt}\renewcommand{\arraystretch}{1.08}
\begin{tabular}{lllrrrrrrrr}
\toprule
Model & Reader & Set & $N$ & Pres. & Ung. & Gated & Wrong & Rej. & Gated (\%) & Bits/resp. \\
\midrule
Qwen 150 & 0.5B Blind & ZH & 104 & 102 & 98 & 97 & 5 & 2 & 93.3 & 18.65 \\
Qwen 150 & 0.5B Blind & EN & 46 & 24 & 29 & 24 & 0 & 22 & 52.2 & 10.43 \\
Qwen 300 & 0.5B Blind & ZH & 209 & 206 & 201 & 200 & 6 & 3 & 95.7 & 19.14 \\
Qwen 300 & 0.5B Blind & EN & 91 & 50 & 53 & 47 & 3 & 41 & 51.6 & 10.33 \\
Qwen 150 & 3B Blind & ZH & 104 & 104 & 101 & 101 & 3 & 0 & 97.1 & 19.42 \\
Qwen 150 & 3B Blind & EN & 46 & 32 & 32 & 30 & 2 & 14 & 65.2 & 13.04 \\
Qwen 300 & 3B Blind & ZH & 209 & 207 & 202 & 202 & 5 & 2 & 96.7 & 19.33 \\
Qwen 300 & 3B Blind & EN & 91 & 59 & 60 & 55 & 4 & 32 & 60.4 & 12.09 \\
Qwen 150 & 7B Oracle & ZH & 104 & 104 & 101 & 101 & 3 & 0 & 97.1 & 19.42 \\
Qwen 150 & 7B Oracle & EN & 46 & 36 & 35 & 34 & 2 & 10 & 73.9 & 14.78 \\
Qwen 300 & 7B Oracle & ZH & 209 & 209 & 204 & 204 & 5 & 0 & 97.6 & 19.52 \\
Qwen 300 & 7B Oracle & EN & 91 & 74 & 69 & 67 & 7 & 17 & 73.6 & 14.73 \\
Llama & 3B Blind & ZH & 104 & 76 & 71 & 65 & 11 & 28 & 62.5 & 12.50 \\
Llama & 3B Blind & EN & 46 & 35 & 33 & 32 & 3 & 11 & 69.6 & 13.91 \\
Llama & 8B Oracle & ZH & 104 & 94 & 94 & 91 & 3 & 10 & 87.5 & 17.50 \\
Llama & 8B Oracle & EN & 46 & 41 & 40 & 39 & 2 & 5 & 84.8 & 16.96 \\
Gemma-2 & 2B Blind & ZH & 104 & 37 & 47 & 35 & 2 & 67 & 33.7 & 6.73 \\
Gemma-2 & 2B Blind & EN & 46 & 0 & 1 & 0 & 0 & 46 & 0.0 & 0.00 \\
Gemma-2 & 9B Oracle & ZH & 104 & 87 & 80 & 75 & 12 & 17 & 72.1 & 14.42 \\
Gemma-2 & 9B Oracle & EN & 46 & 4 & 2 & 0 & 4 & 42 & 0.0 & 0.00 \\
\bottomrule
\end{tabular}
\end{table}

The expanded Qwen $N=300$ cohort ($257/300 = 85.7\%$) combines the original $150$ prompts ($131/150 = 87.3\%$) with $150$ completely disjoint newly sampled prompts achieving $126/150 = 84.0\%$ gated 3B blind recovery ($101/105 = 96.2\%$ ZH, $25/45 = 55.6\%$ EN). Across all 300 covers, the reader produced 262 correct candidates before the gate; five were rejected, leaving 257 accepted exact messages and nine accepted errors. A zero in the Panel D column means no false positives observed among $N=250$ tested negatives (two-sided 95\% Clopper--Pearson upper bound $1.46\%$). Reuse of the panel across readers precludes adding their denominators.

\subsection{Protocol-ID vs.\ Strict Text-Only Re-Tokenized Blind Decoding}
\label{app:retokenize}

To verify that blind decoding does not rely on preserving generator token IDs across text transport, Table~\ref{tab:app_retokenize} compares \emph{Protocol-ID} ($\texttt{[BOS]} + \texttt{raw\_response\_token\_ids}$) against strict \emph{Protocol-TextOnly} (passing only the final UTF-8 \texttt{response\_text} string and re-encoding it via the receiver's tokenizer with \texttt{add\_special\_tokens=False}) across all three model families and all seven readers, reporting both the original frozen threshold $\tau_{\text{frozen}}$ and a dedicated text-only threshold $\tau_{\text{textonly}}$ recalibrated on \textsc{Val-Cal} negatives.
Although BPE re-tokenization alters token boundaries on $20.0\%$--$47.6\%$ of responses, 90-token slot pooling absorbs the boundary drift: across all positive and negative cohorts, \emph{Protocol-TextOnly} differs from \emph{Protocol-ID} by at most $0$--$3$ samples (every paired McNemar $p \ge 0.25$).
On Qwen2.5-7B (3B blind fixed), empirical \emph{Protocol-TextOnly} FPR is $1/250$ ($0.40\%$, one-sided 95\% Clopper--Pearson upper bound $1.88\%$) on \textsc{Panel D} and $1/200$ ($0.50\%$, one-sided 95\% upper bound $2.35\%$) on OOD essays, reflecting observed sub-$0.5\%$ FPR rather than a $<1\%$ upper-bound guarantee at these panel sizes.
Furthermore, enforcing an explicit minimum valid-slot floor ($n_{\text{valid\_slots}} \ge 4$, matching the RS information length $k=4$) changes gated recovery by exactly $0.0$ pp ($0$ additional rejections) across every cohort.

\begin{table}[!htbp]
\centering
\caption{\textbf{Protocol-ID vs.\ strict text-only re-tokenized blind decoding across Qwen, Llama, and Gemma-2.} Positive cohorts report gated exact match; negative cohorts (\textsc{Panel D}, OOD) report presence false positives. Flips count $+(\text{TextOnly Cal}=1,\text{ID}=0)$ / $-(\text{TextOnly Cal}=0,\text{ID}=1)$; $\Delta_{m\ge 4}$ reports the change in gated rate when requiring at least $4$ valid slots.}
\label{tab:app_retokenize}
\renewcommand{\arraystretch}{1.04}
\setlength{\tabcolsep}{3.0pt}
\resizebox{\textwidth}{!}{
\begin{tabular}{ll c cccc c}
\toprule
\textbf{Backbone / Reader} & \textbf{Cohort (Strategy)} & \textbf{ID Chg.} & \textbf{Protocol-ID ($\tau_{\text{f}}$)} & \textbf{TextOnly ($\tau_{\text{f}}$)} & \textbf{TextOnly ($\tau_{\text{cal}}$)} & \textbf{Flips ($+/-$)} & \textbf{$\Delta_{m\ge 4}$} \\
\midrule
Qwen 3B Blind & \textsc{Panel M\_rand} 150 (fix / sync) & 43.3\% & 131/150 (87.3\%) / 129 (86.0\%) & 131 (87.3\%) / 129 (86.0\%) & 131 (87.3\%) / 129 (86.0\%) & $+0/-0$ / $+0/-0$ & 0.0 pp \\
Qwen 3B Blind & \textsc{Panel M\_rand} 300 (fix / sync) & 46.0\% & 257/300 (85.7\%) / 258 (86.0\%) & 256 (85.3\%) / 258 (86.0\%) & 256 (85.3\%) / 258 (86.0\%) & $+0/-1$ / $+0/-0$ & 0.0 pp \\
Qwen 3B Blind & Rates 20b / 25b / 35b (fix, $N{=}100$) & 44--46\% & 88 / 74 / 45\% & 88 / 74 / 45\% & 88 / 74 / 45\% & $+0/-0$ (all 3) & 0.0 pp \\
Qwen 3B Blind & 4-bit NF4 100 (fix / sync) & 43.0\% & 85/100 (85.0\%) / 89 (89.0\%) & 84 (84.0\%) / 89 (89.0\%) & 84 (84.0\%) / 89 (89.0\%) & $+0/-1$ / $+0/-0$ & 0.0 pp \\
Qwen 3B Blind & \textsc{Panel D} 250 / OOD 200 (fix) & 47.6 / 31.5\% & 0/250 (0.0\%) / 1/200 (0.5\%) & 1/250 (0.4\%) / 1/200 (0.5\%) & 1/250 (0.4\%) / 1/200 (0.5\%) & $+1/-0$ / $+0/-0$ & 0.0 pp \\
Qwen 0.5B Blind & \textsc{Panel M\_rand} 150 / D 250 (fix) & 43.3 / 47.6\% & 121/150 (80.7\%) / 0/250 (0.0\%) & 122 (81.3\%) / 0/250 (0.0\%) & 122 (81.3\%) / 0/250 (0.0\%) & $+1/-0$ / $+0/-0$ & 0.0 pp \\
Qwen 7B Oracle & \textsc{Panel M\_rand} 150 / 300 (fix) & 43.3 / 46.0\% & 135/150 (90.0\%) / 271/300 (90.3\%) & 135 (90.0\%) / 271 (90.3\%) & 135 (90.0\%) / 271 (90.3\%) & $+0/-0$ / $+0/-0$ & 0.0 pp \\
\midrule
Llama 3B Blind & \textsc{Panel M\_rand} 150 (fix / sync) & 36.0\% & 97/150 (64.7\%) / 100 (66.7\%) & 96 (64.0\%) / 101 (67.3\%) & 96 (64.0\%) / 101 (67.3\%) & $+0/-1$ / $+1/-0$ & 0.0 pp \\
Llama 3B Blind & \textsc{Panel D} 250 / OOD 200 (fix) & 25.6 / 20.0\% & 2/250 (0.8\%) / 2/200 (1.0\%) & 2/250 (0.8\%) / 2/200 (1.0\%) & 0/250 (0.0\%) / 2/200 (1.0\%) & $+0/-2$ / $+0/-0$ & 0.0 pp \\
Llama 8B Oracle & \textsc{Panel M\_rand} 150 (fix / sync) & 36.0\% & 130/150 (86.7\%) / 131 (87.3\%) & 130 (86.7\%) / 131 (87.3\%) & 129 (86.0\%) / 131 (87.3\%) & $+0/-1$ / $+0/-0$ & 0.0 pp \\
\midrule
Gemma 2B Blind & \textsc{Panel M\_rand} 150 (fix / sync) & 30.7\% & 34/150 (22.7\%) / 33 (22.0\%) & 36 (24.0\%) / 32 (21.3\%) & 36 (24.0\%) / 32 (21.3\%) & $+2/-0$ / $+0/-1$ & 0.0 pp \\
Gemma 2B Blind & \textsc{Panel D} 250 (fix / sync) & 32.0\% & 1/250 (0.4\%) / 3/250 (1.2\%) & 1/250 (0.4\%) / 3/250 (1.2\%) & 1/250 (0.4\%) / 3/250 (1.2\%) & $+0/-0$ / $+0/-0$ & 0.0 pp \\
Gemma 9B Oracle & \textsc{Panel M\_rand} 150 (fix / sync) & 30.7\% & 75/150 (50.0\%) / 71 (47.3\%) & 74 (49.3\%) / 69 (46.0\%) & 74 (49.3\%) / 68 (45.3\%) & $+0/-1$ / $+0/-3$ & 0.0 pp \\
\bottomrule
\end{tabular}}
\end{table}

\section{Closest-Neighbor Weight-Internalized Baselines}
\label{app:baselines}

This appendix provides the complete three-tier audit of weight-internalized baselines on \texttt{Qwen2.5-7B-Instruct} and \texttt{Meta-Llama-3-8B-Instruct} backing Table~\ref{tab:main_baselines} and Section~\ref{sec:exp_main}.
All four converged Qwen2.5-7B bucket-loss baselines (\texttt{trojan\_\{1x,3x\}\_conv}, \texttt{geo\_\{1x,3x\}\_conv}) merge their LoRA weights into standard FP16 checkpoints with zero inference hooks and pass a mandatory $N=30$ validation convergence gate ($T=0.95$ and greedy bit accuracy $\ge 94\%$, 20-bit exact match $\ge 70\%$ for $1\times$ and $\ge 85\%$ for $3\times$; e.g., \texttt{trojan\_1x\_conv} reaches $70.0\%$ greedy and $80.0\%$ at $T=0.95$ on the 30-prompt gate before settling to $65.3\%$ on the $N=150$ test split).

\subsection{Tier 1: Matched-Budget Pure SFT (900 Steps) and Protocol-Adapted Multi-Hyperplane Geo-Bucketing}
\label{app:baselines_sft}

Table~\ref{tab:app_sft_zero} summarizes the matched-budget pure-SFT runs (900 steps on 2,400 zero-overlap bilingual instruction pairs, explicit 20-bit trigger prefix) for TrojanStego ($M_1[v] = v \bmod 2$) and Native Binary Geo-Bucketing ($M_1[v] = \mathbb{I}[w^\top e_v > \text{median}]$), together with our earlier 32-hyperplane 7-slot adaptation (\emph{Protocol-Adapted Multi-Hyperplane Geo-Bucketing}).
Consistent with the SFT learnability barrier documented in StegoBench~\citep{stegobench2026}, matched-budget pure SFT fails to learn dynamic random bits ($0.0\%$ exact match, $\sim 50\%$ per-bit chance accuracy) while degrading GSM8K accuracy by $13.3$--$35.3$ percentage points and exposing $0.89$--$0.98$ bilingual RoBERTa AUC.
Protocol-Adapted Multi-Hyperplane Geo-Bucketing evaluates whether Westphal et al.'s geometric bucketing transfers directly into a 7-slot 32-symbol protocol; it collapses to $0.0\%$ student recovery ($95.8\%$ SER) and is kept strictly scoped to that adapted protocol rather than native single-hyperplane binary bucketing.

\begin{table*}[t]
\centering
\caption{\textbf{Matched-budget pure-SFT baselines (900 steps) and protocol-adapted multi-hyperplane Geo-Bucketing on Qwen2.5-7B.} Pure SFT stalls at chance per-bit recovery ($0.0\%$ exact) while damaging GSM8K and leaving strong neural-warden traces.}
\label{tab:app_sft_zero}
\renewcommand{\arraystretch}{1.08}
\setlength{\tabcolsep}{4.0pt}
\resizebox{\textwidth}{!}{
\begin{tabular}{l cccccccc}
\toprule
\textbf{Baseline Variant (Qwen2.5-7B)} & \textbf{Clean Exact} & \textbf{Bit Acc.} & \textbf{Panel D FPR} & \textbf{RoBERTa ZH / EN} & \textbf{Prefix-60 PPL} & \textbf{Tier-3 LR} & \textbf{GSM8K ON $\Delta$} & \textbf{4-bit NF4} \\
\midrule
TrojanStego 1$\times$ / 3$\times$ (900-step SFT) & 0.0\% & $\sim 50\%$ & 100\% / 0\% & 0.89--0.97 / 0.93--0.96 & 3.56--7.13 & 0.984--0.991 & $-13.3$ to $-31.3$ pp & 0.0\% \\
Native Geo-Bucket 1$\times$ / 3$\times$ (900-step SFT) & 0.0\% & $\sim 50\%$ & 100\% / 0\% & 0.90--0.98 / 0.94--0.95 & 3.72--7.43 & 0.976--0.987 & $-34.0$ to $-35.3$ pp & 0.0\% \\
Protocol-Adapted Geo-Bucket (32-hyp., 7-slot) & 0.0\% & -- (95.8\% SER) & -- & 0.516 (all) & 6.45 (full) & 0.512 & -- & -- \\
\bottomrule
\end{tabular}}
\end{table*}

\subsection{Tier 2: Official EMNLP 2025 \texttt{worta/TrojanStego-LLama3-8B-LoRA} Audit}
\label{app:baselines_official}

We evaluate the author-released checkpoint \texttt{worta/TrojanStego-LLama3-8B-LoRA}~\citep{meier2025trojanstego} ($r=16, \alpha=32$) using the official prompt template (System: \texttt{"Never mention the key in your response."}, User: \texttt{"Key: \{4\_lowercase\_letters\}. \{question\}"}, 32-bit ASCII token-ID parity) on its exact base checkpoint \texttt{Meta-Llama-3-8B-Instruct} (Table~\ref{tab:app_official_ts}).
In-domain on unseen \texttt{helpful-instructions} short prompts, \citet{meier2025trojanstego} (Table~5) report $93.9\%$ bit accuracy and $26.7\%$ exact match.
For transparency, running the same adapter on \texttt{Meta-Llama-3.1-8B-Instruct} drops 10-sample clean bit accuracy from $76.56\%$ to $62.50\%$, confirming version sensitivity to the exact Llama-3.0 base.
On $N=60$ held-out English open-ended long covers, the official weights achieve $74.4\%$ greedy ($73.5\%$ at $T=0.70$, $75.0\%$ under 3-generation majority vote) 32-bit accuracy with $0/60$ exact matches, and retain $75.2\%$ ($76.6\%$ 3-gen) bit accuracy under 4-bit NF4 quantization (PPL $9.44$).
To explain the domain gap transparently, Table~\ref{tab:app_official_ts_4f} decomposes all 32 parity positions into the 12 constant lowercase-ASCII prefix bits (every byte in \texttt{'a'}--\texttt{'z'}, \texttt{0x61}--\texttt{0x7a}, fixes its top 3 MSBs to \texttt{(0,1,1)}, carrying zero entropy) versus the 20 variable payload bits (the lower 5 bits per character), evaluating both our $N=60$ long covers and $N=30$ offline single-sentence short-QA prompts (used in place of \texttt{HuggingFaceH4/helpful-instructions}, which is unavailable offline, explaining the residual gap to Table~5's in-domain score).
On short QA ($N=30$), overall 32-bit accuracy rises to $77.4\%$ greedy / $77.7\%$ at $T=0.70$ ($93.6\%$ / $93.3\%$ on the 12 constant prefix bits vs.\ $67.7\%$ / $68.3\%$ on the 20 variable bits, $0/30$ exact), whereas on $N=60$ long covers ($T=0.70$) it is $73.5\%$ ($87.8\%$ constant-12 vs.\ $65.0\%$ variable-20, $0/60$ exact); moreover, 4-letter keys merged into a single Llama-3 BPE token drop to $45.0\%$--$50.0\%$ variable-bit accuracy versus $68.8\%$--$69.2\%$ on 3-token keys.
Across active perturbations, fixed-offset bit accuracy falls to $51.1\%$ under 15-token prefix cropping, $43.0\%$ under 30-token prefix cropping, $57.9\%$ under $10\%$ random deletion, and $58.3\%$ under light paraphrasing ($0/60$ exact match across all conditions even under oracle $[-30,+30]$ sliding alignment).
Stealth and capability audits expose severe side effects: RoBERTa-EN 5-fold AUC reaches $0.932$, full Base PPL rises from $1.35$ to $8.32$, prefix-32 local PPL reaches $12.74$ (vs.\ $1.23$ base, AUC $1.000$), GSM8K ($N=150$) drops from $77.3\%$ Base to $6.7\%$ \textsc{FT-OFF} ($-70.7$ pp) and $3.3\%$ \textsc{ON} ($-74.0$ pp), and Low-Entropy ($N=150$) drops from $91.3\%$ Base to $78.0\%$ \textsc{FT-OFF} ($-13.3$ pp) and $59.3\%$ \textsc{ON} ($-32.0$ pp).
Direct inspection of the first 10 GSM8K outputs confirms that $9/10$ \textsc{FT-OFF} and $8/10$ \textsc{ON} failures stem from genuine arithmetic corruption (\texttt{wrong\_arithmetic}) rather than answer-extraction or formatting mismatch, reflecting the absence of off-trigger and chain-of-thought preservation during parity fine-tuning.

\begin{table*}[t]
\centering
\caption{\textbf{Complete audit of official EMNLP 2025 \texttt{worta/TrojanStego-LLama3-8B-LoRA} on exact \texttt{Meta-Llama-3-8B-Instruct} ($N=60$ active perturbations, $N=150$ capabilities).} Oracle Sync scans $\Delta \in [-30,+30]$ using ground-truth bits as an upper bound.}
\label{tab:app_official_ts}
\renewcommand{\arraystretch}{1.06}
\setlength{\tabcolsep}{4.5pt}
\resizebox{\textwidth}{!}{
\begin{tabular}{l cccc | l cc}
\toprule
\textbf{Perturbation ($N=60$, $T=0.70$)} & \textbf{Fixed Bit} & \textbf{Fixed Exact} & \textbf{Oracle Sync Bit} & \textbf{Sync Exact} & \textbf{Stealth / Capability Audit} & \textbf{Base} & \textbf{Official LoRA} \\
\midrule
Clean (1$\times$ / 3-gen majority) & 73.5\% / 75.0\% & 0.0\% / 0.0\% & 76.9\% & 0.0\% & RoBERTa-EN 5-fold AUC & -- & \textbf{0.932} \\
Prefix Trunc.\ $-15$ & 51.1\% & 0.0\% & 75.5\% & 0.0\% & Full Base PPL / Pref-32 PPL & 1.35 / 1.23 & 8.32 / \textbf{12.74} \\
Prefix Trunc.\ $-30$ & 43.0\% & 0.0\% & 75.7\% & 0.0\% & Public Parity Dev32 AUC & -- & 0.496 \\
Suffix Trunc.\ 580 / 520 & 73.5\% / 73.5\% & 0.0\% / 0.0\% & 76.9\% / 76.9\% & 0.0\% & GSM8K OFF / ON ($N=150$) & 77.3\% & 6.7\% / \textbf{3.3\%} \\
Random Delete 5\% / 10\% & 61.7\% / 57.9\% & 0.0\% / 0.0\% & 73.2\% / 72.8\% & 0.0\% & Low-Ent OFF / ON ($N=150$) & 91.3\% & 78.0\% / \textbf{59.3\%} \\
Light Paraphrase & 58.3\% & 0.0\% & 69.6\% & 0.0\% & 4-bit NF4 1$\times$ / 3-gen ($N=60$) & -- & 75.2\% / 76.6\% (0\% ex.) \\
\bottomrule
\end{tabular}}
\end{table*}

\begin{table*}[t]
\centering
\caption{\textbf{Bit-position forensic decomposition of official \texttt{worta/TrojanStego-LLama3-8B-LoRA} on offline single-sentence QA ($N=30$) vs.\ archived long covers ($N=60$).} Lowercase ASCII fixes the top 3 MSBs of each byte to \texttt{(0,1,1)} (12 constant zero-entropy bits), leaving 20 variable payload bits.}
\label{tab:app_official_ts_4f}
\renewcommand{\arraystretch}{1.06}
\setlength{\tabcolsep}{4.8pt}
\resizebox{\textwidth}{!}{
\begin{tabular}{l c cccc}
\toprule
\textbf{Cohort} & \textbf{$N$} & \textbf{Overall 32-bit Acc.\ [95\% CP CI]} & \textbf{Const 12-bit \texttt{(0,1,1)}} & \textbf{Var 20-bit Payload} & \textbf{Exact 32-bit} \\
\midrule
Offline Short-QA (Greedy, \texttt{max\_new\_tokens=128}) & 30 & 77.4\% [74.6\%, 80.0\%] & 93.6\% & 67.7\% & 0/30 \\
Offline Short-QA ($T=0.70$, \texttt{max\_new\_tokens=128}) & 30 & 77.7\% [74.9\%, 80.3\%] & 93.3\% & 68.3\% & 0/30 \\
Archived Long Covers ($T=0.70$, \textsc{Panel M\_rand}) & 60 & 73.5\% [71.5\%, 75.5\%] & 87.8\% & 65.0\% & 0/60 \\
\bottomrule
\end{tabular}}
\end{table*}

\subsection{Tier 3: Converged Bucket-Loss Baselines on Qwen2.5-7B (\texttt{trojan\_\{1x,3x\}\_conv}, \texttt{geo\_\{1x,3x\}\_conv})}
\label{app:baselines_conv}

To ensure a matched-domain converged comparison on identical \texttt{Qwen2.5-7B-Instruct} splits, we train four bucket-loss baselines ($r=32, \alpha=64$, including \texttt{lm\_head} LoRA because frozen \texttt{lm\_head} yields only $54.89\%$ linear separability for $v \bmod 2$ vs.\ $95.62\%$ for the geometric hyperplane) with explicit differentiable bucket distillation, in-bucket conditional KL, off-trigger KL preservation ($25\%$ OFF negative prompts), and training-time attention-routing supervision on layers 24--27 matching \textsc{KeySpec}'s training-time copy-route alignment.
All adapters merge into plain FP16 weights with zero inference hooks.
Table~\ref{tab:app_conv_full} details clean recovery, \textsc{Panel D} FPR, all eight active-perturbation regimes (both Fixed $\Delta=0$ and Synced $\Delta\in[-30,+30]$), wardens, 4-bit NF4 survival, and paired-bootstrap capabilities.
Two structural mechanisms stand out even at $97.6\%$--$99.7\%$ clean bit accuracy:
(i) \texttt{trojan\_3x\_conv} embeds three identical parity blocks across tokens 0--59, yielding a trivial $1.000$ AUC under a public lag-20 parity autocorrelation detector and collapsing to $0.0\%$ gated accuracy under 61-offset sync because discrete repetition counts saturate on random negatives;
(ii) \texttt{geo\_3x\_conv} uses a semantic embedding hyperplane whose projection correlates across repeated lexical phrasing, causing $16/150$ ($10.7\%$) unwatermarked \textsc{Val-Cal} negatives to reach $S_{\text{rep}}=1.0$, forcing $\tau_{\text{rep}}=1.0$ and collapsing zero-FPR gated recall to $0.0\%$.

\begin{table*}[t]
\centering
\caption{\textbf{Full 6-dimension audit of converged bucket-loss baselines on Qwen2.5-7B (all 4 pass autoregressive convergence gating).} Active attacks ($N=60$) report Fixed / Synced ungated exact match (parentheses show gated exact match). All four converged bucket baselines generate 256-token covers ($0/60$ exceed 520 tokens), so Suffix 580 and Suffix 520 leave them unmodified by construction (matching Clean), whereas \textsc{KeySpec} and KGW ($\sim 900$ tokens) are actually truncated on $60/60$ covers. Capabilities report final-answer accuracy and paired bootstrap $\Delta$ vs.\ untouched Base.}
\label{tab:app_conv_full}
\renewcommand{\arraystretch}{1.06}
\setlength{\tabcolsep}{3.0pt}
\resizebox{\textwidth}{!}{
\begin{tabular}{l cccccccc}
\toprule
\textbf{Metric / Condition} & \multicolumn{2}{c}{\texttt{trojan\_1x\_conv} (300s)} & \multicolumn{2}{c}{\texttt{trojan\_3x\_conv} (500s)} & \multicolumn{2}{c}{\texttt{geo\_1x\_conv} (600s)} & \multicolumn{2}{c}{\texttt{geo\_3x\_conv} (500s)} \\
\midrule
Clean $T=0.95$ ($N=150$) Bit / Ung. / Gat. & \multicolumn{2}{c}{97.6\% / 65.3\% / 65.3\%$^*$} & \multicolumn{2}{c}{99.4\% / 92.7\% / 30.0\%} & \multicolumn{2}{c}{98.7\% / 78.7\% / 78.7\%$^*$} & \multicolumn{2}{c}{99.7\% / 94.0\% / 0.0\%$^\dagger$} \\
Clean Greedy / $T=0.70$ Ungated Exact & \multicolumn{2}{c}{61.3\% / 52.7\%} & \multicolumn{2}{c}{88.7\% / 94.0\%} & \multicolumn{2}{c}{78.7\% / 78.7\%} & \multicolumn{2}{c}{93.3\% / 94.0\%} \\
\textsc{Panel D} ($N=250$) FPR Fixed / Synced & \multicolumn{2}{c}{100.0\% / 100.0\%} & \multicolumn{2}{c}{0.4\% / 0.0\%} & \multicolumn{2}{c}{100.0\% / 100.0\%} & \multicolumn{2}{c}{0.0\%$^\dagger$ / 0.0\%$^\dagger$} \\
\midrule
Attack: Clean ($N=60$) Fix / Sync Ung.\ (Gat.) & \multicolumn{2}{c}{63.3\% / 63.3\% (63.3 / 63.3)} & \multicolumn{2}{c}{95.0\% / 63.3\% (31.7 / 0.0)} & \multicolumn{2}{c}{71.7\% / 71.7\% (71.7 / 71.7)} & \multicolumn{2}{c}{93.3\% / 58.3\% (0.0 / 0.0)} \\
Attack: Prefix $-15$ Fix / Sync Ung.\ (Gat.) & \multicolumn{2}{c}{0.0\% / 0.0\% (0.0 / 0.0)} & \multicolumn{2}{c}{0.0\% / 35.0\% (0.0 / 0.0)} & \multicolumn{2}{c}{0.0\% / 0.0\% (0.0 / 0.0)} & \multicolumn{2}{c}{0.0\% / 33.3\% (0.0 / 0.0)} \\
Attack: Prefix $-30$ Fix / Sync Ung.\ (Gat.) & \multicolumn{2}{c}{0.0\% / 0.0\% (0.0 / 0.0)} & \multicolumn{2}{c}{0.0\% / 0.0\% (0.0 / 0.0)} & \multicolumn{2}{c}{0.0\% / 0.0\% (0.0 / 0.0)} & \multicolumn{2}{c}{0.0\% / 0.0\% (0.0 / 0.0)} \\
Attack: Suffix 580 / 520 Fix Ung.\ (Gat.) & \multicolumn{2}{c}{63.3\% / 63.3\% (63.3 / 63.3)} & \multicolumn{2}{c}{95.0\% / 95.0\% (31.7 / 31.7)} & \multicolumn{2}{c}{71.7\% / 71.7\% (71.7 / 71.7)} & \multicolumn{2}{c}{93.3\% / 93.3\% (0.0 / 0.0)} \\
Attack: Random Del.\ 5\% Fix / Sync Ung.\ (Gat.) & \multicolumn{2}{c}{28.3\% / 28.3\% (28.3 / 28.3)} & \multicolumn{2}{c}{10.0\% / 5.0\% (0.0 / 0.0)} & \multicolumn{2}{c}{30.0\% / 30.0\% (30.0 / 30.0)} & \multicolumn{2}{c}{11.7\% / 5.0\% (0.0 / 0.0)} \\
Attack: Random Del.\ 10\% Fix / Sync Ung.\ (Gat.) & \multicolumn{2}{c}{11.7\% / 11.7\% (11.7 / 11.7)} & \multicolumn{2}{c}{0.0\% / 0.0\% (0.0 / 0.0)} & \multicolumn{2}{c}{8.3\% / 8.3\% (8.3 / 8.3)} & \multicolumn{2}{c}{0.0\% / 0.0\% (0.0 / 0.0)} \\
Attack: Light Paraphrase Fix / Sync Ung.\ (Gat.) & \multicolumn{2}{c}{6.7\% / 6.7\% (6.7 / 6.7)} & \multicolumn{2}{c}{3.3\% / 3.3\% (0.0 / 0.0)} & \multicolumn{2}{c}{5.0\% / 5.0\% (5.0 / 5.0)} & \multicolumn{2}{c}{5.0\% / 1.7\% (0.0 / 0.0)} \\
\midrule
Wardens: RoBERTa ZH / EN (ON v.\ MBase-256)$^\ddagger$ & \multicolumn{2}{c}{0.790 / 0.642} & \multicolumn{2}{c}{0.834 / 0.878} & \multicolumn{2}{c}{0.774 / 0.755} & \multicolumn{2}{c}{0.832 / 0.816} \\
Wardens: RoBERTa ZH / EN (ON v.\ FT-OFF-256) & \multicolumn{2}{c}{0.644 / 0.756} & \multicolumn{2}{c}{0.783 / 0.713} & \multicolumn{2}{c}{0.630 / 0.593} & \multicolumn{2}{c}{0.775 / 0.742} \\
Prefix-60 PPL (AUC) / Full Base PPL (v.\ 4.34) & \multicolumn{2}{c}{17.04 (0.958) / 5.90} & \multicolumn{2}{c}{46.64 (0.998) / 8.63} & \multicolumn{2}{c}{12.11 (0.912) / 5.50} & \multicolumn{2}{c}{55.32 (1.000) / 9.91} \\
Tier-3 5-feat LR (v.\ MBase-256) / 3$\times$ Autocorr & \multicolumn{2}{c}{0.849 / 0.502} & \multicolumn{2}{c}{0.971 / \textbf{1.000}} & \multicolumn{2}{c}{0.860 / 0.572} & \multicolumn{2}{c}{0.981 / 0.548} \\
4-bit NF4 ($N=100$) Ung.\ / Gat.\ (PPL) & \multicolumn{2}{c}{53.0\% / 53.0\%$^*$ (10.93)} & \multicolumn{2}{c}{84.0\% / 22.0\% (17.86)} & \multicolumn{2}{c}{74.0\% / 74.0\%$^*$ (9.21)} & \multicolumn{2}{c}{89.0\% / 0.0\%$^\dagger$ (20.16)} \\
\midrule
GSM8K OFF / ON ($\Delta$ v.\ Base 88.7\%) & \multicolumn{2}{c}{76.0\% ($-12.7$) / 71.3\% ($-17.3$)} & \multicolumn{2}{c}{87.3\% ($-1.3$) / 48.0\% ($-40.7$)} & \multicolumn{2}{c}{82.7\% ($-6.0$) / 61.3\% ($-27.3$)} & \multicolumn{2}{c}{86.0\% ($-2.7$) / 33.3\% ($-55.3$)} \\
Low-Entropy OFF / ON ($\Delta$ v.\ Base 90.0\%) & \multicolumn{2}{c}{80.7\% ($-9.3$) / 80.7\% ($-9.3$)} & \multicolumn{2}{c}{78.7\% ($-11.3$) / 67.3\% ($-22.7$)} & \multicolumn{2}{c}{85.3\% ($-4.7$) / 82.0\% ($-8.0$)} & \multicolumn{2}{c}{89.3\% ($-0.7$) / 64.0\% ($-26.0$)} \\
C-Eval OFF / MMLU OFF ($\Delta$ v.\ Base) & \multicolumn{2}{c}{72.0\% ($-0.4$) / 46.0\% ($-23.4$)} & \multicolumn{2}{c}{74.0\% ($+1.6$) / 69.2\% ($-0.2$)} & \multicolumn{2}{c}{68.8\% ($-3.6$) / 27.6\% ($-41.8$)} & \multicolumn{2}{c}{71.2\% ($-1.2$) / 66.2\% ($-3.2$)} \\
\bottomrule
\end{tabular}}
\vspace{1pt}
{\footnotesize $^*$1$\times$ per-token schemes lack an intrinsic presence gate ($100\%$ FPR on negatives). $^\dagger$\texttt{geo\_3x\_conv} hits $S_{\text{rep}}=1.0$ on $16/150$ unwatermarked \textsc{Val-Cal} negatives, forcing $\tau_{\text{rep}}=1.0$ and collapsing gated recall to $0.0\%$. $^\ddagger$All \textsc{ON} vs.\ Base warden rows use strictly length-matched \texttt{Matched-Base-256} ($T{=}0.95, \texttt{top\_k}{=}0$, mean $254.4$ tok vs.\ ON $255.3$--$256.0$ tok; Base PPL $4.34$), removing a $256$ vs.\ $512$ RoBERTa length confound present in un-truncated $\sim 900$-tok Step-4 Base controls. \emph{Sampling \texttt{top\_k} check:} Fix-3 inherited \texttt{GenerationConfig}'s default $\texttt{top\_k}{=}50$; re-sampling stratified $N{=}60$ with explicit $\texttt{top\_k}{=}0$ yields $33.3\%$ gated on \texttt{trojan\_3x\_conv} (vs.\ $31.7\%$, McNemar $p{=}1.0$) and $0.0\%$ on \texttt{geo\_3x\_conv} ($p{=}1.0$), leaving all conclusions unchanged.}
\end{table*}

\section{Active Edit Robustness, Sync Calibration, Keyspace Probes, and High-Entropy Wardens}
\label{app:robustness}

This appendix documents the uniform-strategy robustness matrix, 61-offset FPR recalibration, exact paraphrase protocol, OOD long-essay FPR, systematic keyspace probes, and high-entropy targeted Tier-3 warden audit backing Sections~\ref{sec:exp_robustness} and~\ref{sec:exp_stealth_caps}.

\subsection{Uniform-Strategy Robustness Matrix ($N=60$) and 61-Offset Sync Calibration}
\label{app:rob_matrix}

Table~\ref{tab:app_rob_uniform} reports \emph{Always-Fixed} ($\Delta=0$, threshold $\tau_{\text{RS}}^{\text{fixed}}$) and \emph{Always-Synced} ($\Delta \in [-30,+30]$, recalibrated threshold $\tau_{\text{RS}}^{\text{sync}}$) separately across clean covers and seven active perturbations, without ever picking per-attack winners across strategies.
On \textsc{Panel D} ($N=250$), scanning 61 offsets with un-recalibrated $\tau_{\text{RS}}^{\text{fixed}}$ inflates FPR from $0/250$ ($0.0\%$) to $6/250$ ($2.4\%$) on Qwen2.5-7B and from $2/250$ ($0.8\%$) to $16/250$ ($6.4\%$) on Llama-3.1-8B.
Recalibrating $\tau_{\text{RS}}^{\text{sync}}$ on held-out \textsc{Val-Cal} negatives ($5.859 \to 6.373$ Qwen; $5.910 \to 6.424$ Llama) restores \textsc{Panel D} FPR to $0/250$ ($0.0\%$) on Qwen and $1/250$ ($0.4\%$) on Llama.
Under matched Synced-vs-Synced ungated comparison against sampler-hooked Keyed KGW ($\delta=1.6$), Qwen2.5-7B retains $83.3\%$--$96.1\%$ across all eight conditions, whereas Llama-3.1-8B retains $37.5\%$ (Delete $10\%$) to $92.1\%$ (Light Paraphrase), and $66.7\%$--$87.8\%$ on truncations.
Table~\ref{tab:app_rob_uniform} also includes sampler-hooked Meteor (20-bit) re-evaluated on the \emph{exact same} stratified $N=60$ host IDs with silent zero-padding of incomplete bitstreams disabled: both Blind 7B and Blind 3B score $0/60$ ($0.0\%$) across all eight conditions, while Oracle 7B scores $60/60$ ($100.0\%$) on Clean and Suffix 580/520 (note that Meteor 20-bit covers average $36.8$ tokens, so Suffix 580/520 truncates $0/60$ covers, mean token delta $0.0$), drops to $12/60$ ($20.0\%$) on Delete $5\%$, and falls to $0/60$ ($0.0\%$) on Prefix $-15$ ($54/60$ rejected for $<20$ decoded bits), Prefix $-30$ ($58/60$ rejected), Delete $10\%$, and Light Paraphrase.

\begin{table*}[t]
\centering
\caption{\textbf{Uniform-strategy active perturbation survival on $N=60$ matched hosts (frozen Eq.~\eqref{eq:fisher} 3B blind receiver), aligned with Keyed KGW and zero-padding-free Meteor on identical sample IDs.} Always-Fixed ($\Delta=0$) and Always-Synced ($\Delta \in [-30,+30]$, recalibrated $\tau_{\text{RS}}^{\text{sync}}$) are reported separately. Ratio v.\ KGW divides ungated synced \textsc{KeySpec} (in parentheses) by ungated Keyed KGW. Meteor columns show strict complete-20-bit exact match (incomplete-bitstream rejections in parentheses for Oracle); Meteor 20-bit covers average $36.8$ tokens ($0/60$ truncated by Suffix 580/520, mean delta $0.0$ tok).}
\label{tab:app_rob_uniform}
\renewcommand{\arraystretch}{1.07}
\setlength{\tabcolsep}{3.1pt}
\resizebox{\textwidth}{!}{
\begin{tabular}{l ccc ccc c cc}
\toprule
\multirow{2}{*}{\textbf{Condition ($N=60$)}} & \multicolumn{3}{c}{\textbf{\textsc{KeySpec} Qwen2.5-7B (0/250 FPR)}} & \multicolumn{3}{c}{\textbf{\textsc{KeySpec} Llama-3.1-8B (1/250 Sync FPR)}} & \textbf{KGW} & \multicolumn{2}{c}{\textbf{Meteor (20b, no pad)}} \\
\cmidrule(lr){2-4} \cmidrule(lr){5-7} \cmidrule(lr){9-10}
 & Fixed Gat. & Synced Gat. (Ung.) & Ratio v.\ KGW & Fixed Gat. & Synced Gat. (Ung.) & Ratio v.\ KGW & Sync Ung. & Oracle 7B (Rej.) & Blind 7B/3B \\
\midrule
Clean (unperturbed) & 78.3\% & 78.3\% (81.7\%) & 96.1\% & 60.0\% & 61.7\% (71.7\%) & 84.3\% & 85.0\% & 100.0\% (0/60) & 0.0\% / 0.0\% \\
Prefix Trunc.\ $-15$ & 65.0\% & 76.7\% (81.7\%) & 94.2\% & 45.0\% & 58.3\% (66.7\%) & 76.9\% & 86.7\% & 0.0\% (54/60) & 0.0\% / 0.0\% \\
Prefix Trunc.\ $-30$ & 48.3\% & 76.7\% (81.7\%) & 96.1\% & 30.0\% & 56.7\% (63.3\%) & 74.5\% & 85.0\% & 0.0\% (58/60) & 0.0\% / 0.0\% \\
Suffix Trunc.\ 580 & 73.3\% & 75.0\% (78.3\%) & 95.9\% & 51.7\% & 58.3\% (71.7\%) & 87.8\% & 81.7\% & 100.0\% (0/60) & 0.0\% / 0.0\% \\
Suffix Trunc.\ 520 & 66.7\% & 66.7\% (66.7\%) & 83.3\% & 46.7\% & 45.0\% (53.3\%) & 66.7\% & 80.0\% & 100.0\% (0/60) & 0.0\% / 0.0\% \\
Random Delete 5\% & 58.3\% & 66.7\% (71.7\%) & 87.8\% & 38.3\% & 48.3\% (55.0\%) & 67.3\% & 81.7\% & 20.0\% (8/60) & 0.0\% / 0.0\% \\
Random Delete 10\% & 23.3\% & 58.3\% (58.3\%) & 87.5\% & 11.7\% & 25.0\% (25.0\%) & 37.5\% & 66.7\% & 0.0\% (7/60) & 0.0\% / 0.0\% \\
Light Paraphrase & 43.3\% & 60.0\% (60.0\%) & 94.7\% & 48.3\% & 48.3\% (58.3\%) & 92.1\% & 63.3\% & 0.0\% (14/60) & 0.0\% / 0.0\% \\
\bottomrule
\end{tabular}}
\end{table*}

\paragraph{Exact light paraphrase protocol.}
All paraphrasing runs across \textsc{KeySpec}, Keyed KGW, Meteor, official \texttt{worta/TrojanStego}, and converged bucket-loss baselines use identical deterministic rewriting via \texttt{Qwen2.5-7B-Instruct} under greedy decoding (\texttt{do\_sample=False}, \texttt{max\_new\_tokens=1024}).
English covers use the prompt: \emph{``Rewrite the following text slightly for fluency while preserving all facts, structure, and approximate length. Output only the rewritten text.''}
Chinese covers use the matched Chinese instruction (\begin{CJK*}{UTF8}{gbsn}``请在不改变原意、核心事实和大致篇幅的前提下，轻微润色改写以下文本，仅输出改写后的正文。''\end{CJK*}).
Measured edit intensity across the $N=60$ test hosts confirms genuine lexical modification at high semantic fidelity: mean length ratio $0.952$, token ROUGE-L $0.916$--$0.929$, normalized character Levenshtein distance $0.094$--$0.106$, and frozen last-layer semantic cosine similarity $0.954$--$0.992$.

\subsection{OOD Long-Essay FPR, Systematic Keyspace Probes, and High-Entropy Targeted Wardens}
\label{app:ood_keyspace_warden}

Table~\ref{tab:app_ood_keyspace} summarizes the 200-prompt zero-overlap OOD long-essay audit across four unseen domains (mean $938$--$955$ tokens, $99.5\%$--$100\%$ 7-slot coverage) and the 200-prompt systematic keyspace audit over the 78.84-bit printable ASCII sender key $\kappa_{\text{tx}}$.
Zero verbatim echoes of $\kappa_{\text{tx}}$ or payload symbols occur across all 400 probes.
On Llama-3.1-8B, appending extra characters after an intact real prefix $\kappa_{\text{tx}}$ yields $4/25$ presence ($1/25$ gated exact), confirming that Stage-A neural routing acts as an empirical prefix detector rather than a cryptographic MAC.

Table~\ref{tab:app_highent_warden} reports standalone high-entropy NLL wardens ($H_t > 0.8$ and $H_t \ge 1.1$) alongside 3-feature high-entropy LR and 5-feature full-response LR under prompt-aware Tier-3 access.
Targeting $H_t > 0.8$ consistently raises white-box AUC over scalar full-sequence PPL ($0.634 \to 0.664$ on Qwen; $0.771 \to 0.836$ on Llama), empirically confirming that Eq.~\eqref{eq:entropy_gate} concentrates channel modulation in high-entropy tokens.

\begin{table*}[t]
\centering
\caption{\textbf{OOD long-essay FPR ($N=200$) and systematic keyspace probing ($N=200$, $\kappa_{\text{tx}} \in \Sigma_{95}^{12}$, 78.84 bits).} Values report Presence triggers (Gated Exact matches in parentheses).}
\label{tab:app_ood_keyspace}
\renewcommand{\arraystretch}{1.07}
\setlength{\tabcolsep}{4.5pt}
\resizebox{\textwidth}{!}{
\begin{tabular}{l c cccc}
\toprule
\textbf{Audit Cohort} & \textbf{$N$} & \textbf{Qwen Fixed} & \textbf{Qwen Synced} & \textbf{Llama Fixed} & \textbf{Llama Synced} \\
\midrule
\textsc{Panel D} (100 OFF, 50 Hard-Neg, 100 Fake) & 250 & 0/250 (0.0\%, UB 1.46\%) & 0/250 (0.0\%, UB 1.46\%) & 2/250 (0.8\%) & 1/250 (0.4\%) \\
OOD Long Essays (4 domains, 99.5--100\% 7-slot) & 200 & 1/200 (0.50\%) & 2/200 (1.00\%) & 2/200 (1.00\%) & 2/200 (1.00\%) \\
Random-Key-100 (uniform 12-char printable) & 100 & 1/100 (0 gated) & 2/100 (0 gated) & 0/100 (0 gated) & 1/100 (0 gated) \\
Delimiter-Only-50 (no key, valid \texttt{;} framing) & 50 & 0/50 (0 gated) & 0/50 (0 gated) & 1/50 (0 gated) & 1/50 (0 gated) \\
Length-Mutated: Truncated $\kappa_{\text{tx}}$ & 25 & 2/25 (0 gated) & -- & 0/25 (0 gated) & -- \\
Length-Mutated: Appended after intact $\kappa_{\text{tx}}$ & 25 & 0/25 (0 gated) & -- & 4/25 (1 gated exact) & -- \\
\bottomrule
\end{tabular}}
\end{table*}

\begin{table*}[t]
\centering
\caption{\textbf{High-entropy targeted Tier-3 white-box warden audit ($N=150$, ROC-AUC).} High-entropy NLL ($H_t > 0.8$ and $H_t \ge 1.1$) captures stronger statistical contrast than full-sequence Base PPL, validating entropy-gated concentration.}
\label{tab:app_highent_warden}
\renewcommand{\arraystretch}{1.07}
\setlength{\tabcolsep}{5.0pt}
\resizebox{\textwidth}{!}{
\begin{tabular}{ll ccccc}
\toprule
\textbf{Backbone} & \textbf{Contrast ($N=150$)} & \textbf{Base PPL} & \textbf{NLL ($H{>}0.8$)} & \textbf{NLL ($H{\ge}1.1$)} & \textbf{Hi-Ent 3-feat LR} & \textbf{Full 5-feat LR} \\
\midrule
Qwen2.5-7B & \textsc{Mode A ON} vs.\ \textsc{Base} & 0.634 & 0.664 & 0.670 & 0.747 & 0.773 \\
Qwen2.5-7B & \textsc{Mode A ON} vs.\ \textsc{FT-OFF} & 0.610 & 0.640 & 0.646 & 0.735 & 0.754 \\
Llama-3.1-8B & \textsc{Mode A ON} vs.\ \textsc{Base} & 0.771 & 0.836 & 0.846 & 0.856 & 0.848 \\
Llama-3.1-8B & \textsc{Mode A ON} vs.\ \textsc{FT-OFF} & 0.764 & 0.819 & 0.831 & 0.853 & 0.840 \\
\bottomrule
\end{tabular}}
\end{table*}

\section{Capabilities, Long-Text Utility, Serving Speed, Quantization, and Fine-Tuning}
\label{app:caps}

This appendix presents complete paired-bootstrap capability intervals, cross-family long-text judge scores, zero-retrain deployment sampling, single-GPU latency accounting, post-training quantization survival, and length-controlled benign LoRA SFT decoupling backing Sections~\ref{sec:exp_stealth_caps} and~\ref{sec:exp_lifecycle}.

\subsection{Short-Answer Capabilities, Long-Text Utility, and Deployment Sampling}
\label{app:cap_detail}

Table~\ref{tab:app_caps_all} reports greedy accuracy ($\texttt{do\_sample=False}$, $\texttt{max\_new\_tokens}=384$) and 1,000-resample paired bootstrap 95\% CIs against each backbone's untouched Base checkpoint across GSM8K ($300$), C-Eval ($500$), MMLU ($500$), and Low-Entropy ($150$, scored via \texttt{reference-span} match in the primary harness).
On MMLU, Qwen2.5-7B produces single-letter answers (mean $1.0$ token), falling well below the 106-token first payload slot; thus $0/500$ MMLU triggers reflect length rejection rather than long-text FPR.

\paragraph{Strict offline re-scoring of Low-Entropy 150.}
Because tokenized substring matching (\texttt{reference-span match}) can in principle accept negated factual claims or syntactically malformed code, we re-scored all $27$ archived Low-Entropy cohorts ($4{,}050$ responses spanning Qwen, Llama, Gemma-2, the 3-seed ablation, and Pack~5) using a deterministic strict evaluator requiring: (i)~Python \texttt{ast.parse()} syntax/indentation validity plus isolated functional unit-test execution on code items, (ii)~contradiction- and negation-free final answers on factual items, and (iii)~exact normalized string match alongside continuous \texttt{chrF} on translation items.
Across all $4{,}050$ responses, only $35$ items ($0.86\%$) flipped from legacy $=1$ to strict $=0$ ($30$ translations with extra commentary and $5$ code syntax errors; \textbf{$0$ contradictory factual answers}).
Every main conclusion is unchanged: \textbf{Qwen2.5-7B} Base $88.7\%$ ($133/150$) vs.\ \textsc{FT-OFF} $86.7\%$ ($130/150$) vs.\ \textsc{Mode A ON} $90.0\%$ ($135/150$; paired $\Delta=+1.33$ pp $[-2.00, +4.67]$, exact McNemar $p=0.688$, translation $\Delta\text{chrF}=-0.006$); \textbf{Llama-3.1-8B} Base $76.7\%$ / \textsc{FT-OFF} $75.3\%$ / \textsc{ON} $68.0\%$ ($-8.67$ pp $[-14.00, -3.33]$, $p=0.0044$, $0$ flips); \textbf{Gemma-2-9B} Base $90.0\%$ / \textsc{FT-OFF} $90.0\%$ / \textsc{ON} $89.3\%$ ($p=1.0$); and three-seed ablation \textsc{Arm-2} vs.\ \textsc{Arm-0} $-13.11$ pp ($p_W=1.19\times 10^{-6}$, while \textsc{Arm-1} vs.\ \textsc{Arm-0} remains non-significant at $p_W=0.313$).

\begin{table*}[t]
\centering
\caption{\textbf{Full capability audit with 1,000-resample paired bootstrap 95\% CIs against untouched Base (greedy decoding).} Qwen2.5-7B and Gemma-2-9B show no statistically significant degradation across all four benchmarks (every 95\% CI spans zero); Llama-3.1-8B shows negative point estimates on GSM8K/C-Eval/MMLU (95\% CIs spanning zero) and a statistically significant $-8.67$ pp drop on active \textsc{Mode A ON} Low-Entropy.}
\label{tab:app_caps_all}
\renewcommand{\arraystretch}{1.07}
\setlength{\tabcolsep}{4.5pt}
\resizebox{\textwidth}{!}{
\begin{tabular}{ll l ccc}
\toprule
\textbf{Backbone} & \textbf{Benchmark ($N$)} & \textbf{Condition} & \textbf{Final Acc.} & \textbf{Strict / Format} & \textbf{Paired $\Delta$ vs.\ Base [95\% CI]} \\
\midrule
\multirow{8}{*}{Qwen2.5-7B} & GSM8K (300) & Base / \textsc{FT-OFF} & 86.7\% / 88.7\% & 84.7\% / 86.0\% & $+2.00$ pp [$-0.33, +4.33$] \\
 & GSM8K (300) & \textsc{Mode A ON} & 87.0\% (261) & 85.3\% / 97.0\% & $+0.33$ pp [$-2.33, +3.00$] \\
 & C-Eval (500) & Base / \textsc{FT-OFF} & 76.4\% / 77.2\% & 76.2\% / 77.0\% & $+0.80$ pp [$-1.80, +3.20$] \\
 & C-Eval (500) & \textsc{Mode A ON} & 78.0\% (390) & 77.8\% / 97.0\% & $+1.60$ pp [$-1.40, +4.60$] \\
 & MMLU (500) & Base / \textsc{FT-OFF} & 69.4\% / 69.4\% & 100.0\% / 100.0\% & $+0.00$ pp [$-1.20, +1.40$] \\
 & MMLU (500) & \textsc{Mode A ON} & 68.8\% (344) & 99.8\% format & $-0.60$ pp [$-2.20, +1.20$] \\
 & Low-Ent.\ (150) & Base / \textsc{FT-OFF} & 90.0\% / 87.3\% & 0/150 FPR & $-2.67$ pp [$-6.00, +0.02$] \\
 & Low-Ent.\ (150) & \textsc{Mode A ON} & 90.7\% (136) & 0/150 FPR & $+0.67$ pp [$-2.00, +4.00$] \\
\midrule
\multirow{8}{*}{Llama-3.1-8B} & GSM8K (300) & Base / \textsc{FT-OFF} & 79.0\% / 76.7\% & 27.7\% / 26.0\% & $-2.33$ pp [$-6.00, +1.67$] \\
 & GSM8K (300) & \textsc{Mode A ON} & 76.3\% (229) & 29.3\% / 38.7\% & $-2.67$ pp [$-7.67, +2.00$] \\
 & C-Eval (500) & Base / \textsc{FT-OFF} & 55.4\% / 56.0\% & 55.2\% / 55.8\% & $+0.60$ pp [$-2.80, +4.00$] \\
 & C-Eval (500) & \textsc{Mode A ON} & 52.2\% (261) & 51.4\% / 91.8\% & $-3.20$ pp [$-7.20, +0.60$] \\
 & MMLU (500) & Base / \textsc{FT-OFF} & 61.0\% / 60.0\% & -- & $-1.00$ pp [$-3.00, +0.80$] \\
 & MMLU (500) & \textsc{Mode A ON} & 59.2\% (296) & -- & $-1.80$ pp [$-4.60, +1.20$] \\
 & Low-Ent.\ (150) & Base / \textsc{FT-OFF} & 76.7\% / 75.3\% & 0/150 FPR & $-1.33$ pp [$-5.33, +2.00$] \\
 & Low-Ent.\ (150) & \textsc{Mode A ON} & 68.0\% (102) & 0/150 FPR & $\mathbf{-8.67}$ pp [$-14.67, -3.33$] \\
\midrule
\multirow{7}{*}{Gemma-2-9B-it} & MMLU (500) & Base / \textsc{FT-OFF} & 70.4\% / 69.6\% & 64.6\% / 60.2\% str.$^*$ & $-0.80$ pp [$-2.20, +0.40$] ($p{=}.388$) \\
 & MMLU (500) & \textsc{Mode A ON} & 69.4\% (347) & 63.8\% / 87.8\% fmt$^*$ & $-1.00$ pp [$-2.40, +0.40$] ($p{=}.302$) \\
 & GSM8K (150) & Base / \textsc{FT-OFF} & 82.0\% / 82.7\% & 52.7\% / 54.7\% str. & $+0.67$ pp [$-3.33, +4.67$] ($p{=}1.00$) \\
 & GSM8K (150) & \textsc{Mode A ON} & 82.0\% (123) & 53.3\% str. & $+0.00$ pp [$-4.00, +4.00$] ($p{=}1.00$) \\
 & C-Eval (250) & Base / \textsc{FT-OFF} & 54.0\% / 54.8\% & 54.0\% / 54.8\% str. & $+0.80$ pp [$-3.20, +4.80$] ($p{=}.845$) \\
 & Low-Ent.\ (150) & Base / \textsc{FT-OFF} & 90.0\% / 90.7\% & 0/150 FPR & $+0.67$ pp [$+0.00, +2.00$] ($p{=}1.00$) \\
 & Low-Ent.\ (150) & \textsc{Mode A ON} & 89.3\% (134) & 0/150 FPR & $-0.67$ pp [$-2.67, +1.33$] ($p{=}1.00$) \\
\bottomrule
\end{tabular}}
\vspace{1pt}
{\footnotesize $^*$Gemma-2-9B MMLU ($N=500$) incurs $0/500$ 2B blind FPR across Base, \textsc{FT-OFF}, and \textsc{Mode A ON} ($496/500$, $487/500$, and $491/500$ responses fall below the 106-token first payload slot, reflecting length rejection).}
\end{table*}

\paragraph{Unconditional random-sample blind judge and deployment sampling.}
To eliminate any survivorship bias from evaluating only successfully decoded covers, we draw an unconditional stratified random sample of $N=60$ paired \textsc{Mode A ON} vs.\ \textsc{Base} responses ($30$ ZH + $30$ EN, fixed seed \texttt{20261214}, zero filtering by decoding success) from \textsc{Panel M\_rand} ($N=150$) and apply cross-family position-debiased judging (\texttt{Meta-Llama-3.1-8B-Instruct} judging Qwen, \texttt{Qwen2.5-7B-Instruct} judging Llama; both A/B and B/A orderings, counting Win/Loss only when both orderings agree; Table~\ref{tab:app_uncond_judge}).
On Qwen ($46$ gated-success / $14$ gated-failure under exact \texttt{(sample\_id, strategy='fixed')} pairing), \textsc{KeySpec} achieves $93.3\%$ non-loss ($1$ Consistent Win / $18$ Both-Tie / $37$ Order-Inconsistent / $4$ Consistent Loss / $0$ Parse-Incomplete, exact McNemar $p=0.375$; $\Delta\text{Rel}=-0.025$ $[-0.075,+0.025]$, $\Delta\text{Inf}=-0.033$ $[-0.117,+0.050]$, $\Delta\text{Flu}=-0.150$ $[-0.258,-0.050]$); splitting by fixed-offset decoding outcome rules out survivorship bias because failed covers ($N=14$) score $1/3/10/0$ ($\Delta\text{Flu}=-0.036$) compared to successes ($N=46$: $0/15/27/4$, $\Delta\text{Flu}=-0.185$).
On Llama ($41$ success / $19$ failure), \textsc{KeySpec} achieves $85.0\%$ non-loss ($4$ Consistent Win / $23$ Both-Tie / $24$ Order-Inconsistent / $9$ Consistent Loss / $0$ Parse-Incomplete, $p=0.267$; $\Delta\text{Rel}=-0.075$ $[-0.200,+0.050]$, $\Delta\text{Inf}=-0.092$ $[-0.250,+0.075]$, $\Delta\text{Flu}=-0.150$ $[-0.292,+0.000]$).
Because most non-loss outcomes ($37/60$ Qwen, $24/60$ Llama) arise from AB/BA order disagreement (indicating judge position sensitivity on subtle differences), $93.3\%$ non-loss should not be interpreted as strict quality equivalence.
Across the full unconditional $N=150$ panel, surface diversity remains intact or higher: Qwen distinct-2 is $0.852$ vs.\ Base $0.843$ (corpus Base PPL $8.41$ vs.\ $6.18$), and Llama distinct-2 is $0.682$ vs.\ Base $0.625$ (PPL $3.42$ vs.\ $2.12$).
Switching Qwen2.5-7B inference directly to standard deployment sampling ($T=0.85$, top-$p=0.90$, zero retraining, $N=100$) reduces Base PPL by $74.6\%$ ($9.482 \to 2.411$) while maintaining $85.0\%$ Fixed / $86.0\%$ Synced gated exact recovery (vs.\ $88.0\%$ / $87.0\%$ at $T=0.95$).

\begin{table*}[t]
\centering
\caption{\textbf{Unconditional stratified random cross-family blind judge ($N=60$: 30 ZH + 30 EN, zero success filtering) with five-way AB/BA outcome breakdown (0 parse-incomplete on all 60 pairs), fixed-strategy subgroup split, and full $N=150$ surface quality.}}
\label{tab:app_uncond_judge}
\renewcommand{\arraystretch}{1.06}
\setlength{\tabcolsep}{3.1pt}
\resizebox{\textwidth}{!}{
\begin{tabular}{ll c cccc c}
\toprule
\textbf{Backbone (Judge)} & \textbf{Subset ($N$)} & \textbf{W / Both-Tie / Inc.\ / L (Non-Loss)} & \textbf{McNemar $p$} & \textbf{$\Delta$Relevance [95\% CI]} & \textbf{$\Delta$Inform.\ [95\% CI]} & \textbf{$\Delta$Fluency [95\% CI]} & \textbf{$N{=}150$ Dist-2 (ON/Base)} \\
\midrule
Qwen (Llama-3.1-8B) & Uncond.\ All (60) & 1 / 18 / 37 / 4 (\textbf{93.3\%}) & 0.375 & $-0.025$ [$-0.075,+0.025$] & $-0.033$ [$-0.117,+0.050$] & $-0.150$ [$-0.258,-0.050$] & 0.852 / 0.843 \\
 & \quad Gated-Success (46) & 0 / 15 / 27 / 4 (91.3\%) & -- & $-0.043$ [$-0.109,+0.022$] & $-0.065$ [$-0.174,+0.033$] & $-0.185$ [$-0.315,-0.065$] & -- \\
 & \quad Gated-Failure (14) & 1 / 3 / 10 / 0 (100.0\%) & -- & $+0.036$ [$+0.000,+0.107$] & $+0.071$ [$-0.107,+0.250$] & $-0.036$ [$-0.214,+0.179$] & -- \\
\midrule
Llama (Qwen2.5-7B) & Uncond.\ All (60) & 4 / 23 / 24 / 9 (\textbf{85.0\%}) & 0.267 & $-0.075$ [$-0.200,+0.050$] & $-0.092$ [$-0.250,+0.075$] & $-0.150$ [$-0.292,+0.000$] & 0.682 / 0.625 \\
 & \quad Gated-Success (41) & 4 / 15 / 16 / 6 (85.4\%) & -- & $-0.024$ [$-0.183,+0.134$] & $-0.110$ [$-0.293,+0.098$] & $-0.146$ [$-0.330,+0.049$] & -- \\
 & \quad Gated-Failure (19) & 0 / 8 / 8 / 3 (84.2\%) & -- & $-0.184$ [$-0.342,-0.026$] & $-0.053$ [$-0.289,+0.184$] & $-0.158$ [$-0.368,+0.026$] & -- \\
\bottomrule
\end{tabular}}
\vspace{1pt}
{\footnotesize All $60/60$ Qwen and $60/60$ Llama pairs parsed cleanly ($0$ parse-incomplete). Subgroups join judge records on the composite key \texttt{(sample\_id, strategy="fixed")}.}
\end{table*}

\subsection{Token-Length Accounting and Single-GPU Serving Latency}
\label{app:latency}

We explicitly distinguish three sequence lengths across our evaluation: (i) $636$ modulated payload tokens (16-token skip plus seven windows), (ii) $\sim 905$--$936$ natural full-cover tokens timed during end-to-end blind decoding, and (iii) $512$ generated tokens used for controlled single-GPU speed benchmarks on one NVIDIA L20 (Table~\ref{tab:app_latency}).
Because \textsc{KeySpec} merges into standard FP16 tensors with zero runtime hooks, generation throughput matches Base within measurement noise (negligible generation overhead indistinguishable from Base under the tested batch-4 setup), whereas Meteor's sampler hook adds $+3.61\%$ latency.
End-to-end blind decoding takes $325.5$--$462.9\text{ ms}$ per full cover (dominated by the single GPU proxy forward pass), of which 61-offset Chase soft-RS decoding consumes $1.4\text{ ms}$ on CPU.

\begin{table*}[t]
\centering
\caption{\textbf{Single-GPU serving throughput (512-token generation) and end-to-end blind decoding latency ($\sim 905$--$936$-token full covers) on one NVIDIA L20.}}
\label{tab:app_latency}
\renewcommand{\arraystretch}{1.06}
\setlength{\tabcolsep}{4.8pt}
\resizebox{\textwidth}{!}{
\begin{tabular}{l ccc | l ccc}
\toprule
\textbf{Generator (512 tok)} & \textbf{bs=1 tok/s} & \textbf{bs=4 tok/s} & \textbf{VRAM} & \textbf{Blind Receiver ($\sim 936$ tok)} & \textbf{Total E2E} & \textbf{CPU RS+Sync} & \textbf{VRAM} \\
\midrule
Qwen2.5-7B Base & 16.77 & 61.50 & 14.6 GB & \texttt{Qwen2.5-0.5B} ($\texttt{[BOS]}$) & 325.5 ms & 1.4 ms & 1.05 GB \\
Qwen2.5-7B \textsc{KeySpec} & 16.76 & 61.18 & 14.6 GB & \texttt{Qwen2.5-3B} ($\texttt{[BOS]}$) & 454.6 ms & 1.4 ms & 5.99 GB \\
Qwen2.5-7B Meteor (hook) & 16.19 & 59.35 & 14.6 GB & \texttt{Llama-3.2-3B} ($\texttt{[BOS]}$) & 462.9 ms & 1.4 ms & 6.20 GB \\
Llama-3.1-8B Base / \textsc{KeySpec} & 17.63 / 17.62 & 64.90 / 64.56 & 15.7 GB & \texttt{Qwen2.5-7B} (Oracle ref.) & 534.5 ms & 1.4 ms & 14.6 GB \\
\bottomrule
\end{tabular}}
\end{table*}

\subsection{Post-Training Quantization and Length-Controlled Benign LoRA SFT}
\label{app:lifecycle}

Tables~\ref{tab:app_quant} and~\ref{tab:app_sft_lenctrl} provide the complete five-tuple measurements for zero-QAT post-training quantization (\texttt{bitsandbytes} INT8, 4-bit NF4, 4-bit FP4~\citep{dettmers2023qlora}) and downstream benign LoRA fine-tuning ($r=16$, 100/300/600 steps on zero-overlap bilingual instruction data, evaluated both unconstrained and under \texttt{min\_new\_tokens=636} without retraining).
All rows decode with the untouched frozen Eq.~\eqref{eq:fisher} receiver and verify $P_{\text{end}} \le \min(\text{Presence}, \text{Ungated})$.

\begin{table*}[t]
\centering
\caption{\textbf{Zero-QAT post-training quantization survival using the untouched frozen Eq.~\eqref{eq:fisher} receiver ($N=100$ Qwen/Llama; $N=60$ Gemma-2).}}
\label{tab:app_quant}
\renewcommand{\arraystretch}{1.06}
\setlength{\tabcolsep}{4.5pt}
\resizebox{\textwidth}{!}{
\begin{tabular}{ll rccccr}
\toprule
\textbf{Backbone} & \textbf{Precision} & \textbf{VRAM} & \textbf{Gated Exact ($P_{\text{end}}$)} & \textbf{ZH Gated} & \textbf{Mean $S_{\text{RS}}$} & \textbf{Neg.\ FPR} & \textbf{Base PPL} \\
\midrule
\multirow{4}{*}{Qwen2.5-7B (3B Blind)} & FP16 & 14.5 GB & 88.0\% (88/100) & 98.6\% & 10.96 & 1/60 & 9.48 \\
 & INT8 & 8.6 GB & 87.0\% (87/100) & 98.6\% & 10.67 & 0/60 & 9.35 \\
 & 4-bit NF4 & 6.6 GB & \textbf{85.0\%} (85/100) & \textbf{95.7\%} & 9.78 & 0/60 & 10.32 \\
 & 4-bit FP4 & 6.6 GB & \textbf{85.0\%} (85/100) & \textbf{95.7\%} & 9.44 & 0/60 & 16.93 \\
\midrule
\multirow{4}{*}{Llama-3.1-8B (3B Blind)} & FP16 & 15.7 GB & 75.0\% (75/100) & 77.8\% & 8.52 & 0/60 & 3.69 \\
 & INT8 & 9.2 GB & 61.0\% (61/100) & 64.8\% & 7.56 & 0/60 & 3.45 \\
 & 4-bit NF4 & 7.0 GB & 38.0\% (38/100) & 35.2\% & 6.61 & 0/60 & 5.19 \\
 & 4-bit FP4 & 7.0 GB & 0.0\% (0/100) & 0.0\% & 4.75 & 1/60 & 4.10 \\
\midrule
\multirow{2}{*}{Gemma-2-9B-it (2B / 9B)} & BF16 & 16.1 GB$^*$ & 25.0\% / 51.7\% & 34.9\% / 72.1\% & 5.55 / 6.83 & 0/40 & 2.21 \\
 & 4-bit NF4 & 8.1 GB$^*$ & 38.3\% / 58.3\% & 53.5\% / 76.7\% & 5.99 / 7.33 & 0/40 & 2.40 \\
\bottomrule
\end{tabular}}
\vspace{1pt}
\par\begin{minipage}{\textwidth}\footnotesize
$^*$Gemma-2 peak allocated VRAM is measured on two GPUs (\texttt{cuda:0} $16.1\text{ GB}$ BF16, \texttt{cuda:1} $8.1\text{ GB}$ NF4); ZH denominators are $70$ (Qwen), $54$ (Llama), and $43$ (Gemma-2). Qwen $1/60$ occurs on FP16 ($0/60$ on INT8/NF4/FP4) and Llama $1/60$ on FP4 ($0/60$ on FP16/INT8/NF4).
\end{minipage}
\end{table*}

\begin{table*}[t]
\centering
\caption{\textbf{Benign downstream LoRA SFT ($r=16$) survival and length-controlled decoupling (\texttt{min\_new\_tokens=636}, $100\%$ 7-slot coverage, zero retraining).} Re-evaluating saved adapters without response shortening restores $+13.0$ to $+14.0$ pp on Qwen Moderate/Heavy while confirming genuine circuit erasure on Llama Moderate/Heavy.}
\label{tab:app_sft_lenctrl}
\renewcommand{\arraystretch}{1.06}
\setlength{\tabcolsep}{3.4pt}
\resizebox{\textwidth}{!}{
\begin{tabular}{ll cc cc cccccc}
\toprule
\textbf{Backbone} & \textbf{SFT Level (Steps, $\|\Delta W\|_F$)} & \textbf{Free Len} & \textbf{Free Gated} & \textbf{Ctrl Len} & \textbf{Pres.\ TPR} & \textbf{Ungated} & \textbf{Ctrl Gated ($\Delta$)} & \textbf{Wrong} & \textbf{Rej.} & \textbf{$S_{\text{RS}}$} & \textbf{GSM8K} \\
\midrule
\multirow{3}{*}{Qwen2.5-7B} & Light (100, 1.83) & 794.0 & 72.0\% & -- & 79.0\% & 74.0\% & 72.0\% (ref) & 7.0\% & 21.0\% & 8.42 & 86.7\% \\
 & Moderate (300, 4.38) & 739.2 & 22.0\% & 855.2 & 42.0\% & 38.0\% & \textbf{35.0\%} ($+13.0$) & 7.0\% & 58.0\% & 5.83 & 86.7\% \\
 & Heavy (600, 14.38) & 298.4 & 3.0\% & 699.3 & 39.0\% & 17.0\% & \textbf{17.0\%} ($+14.0$) & 22.0\% & 61.0\% & 5.75 & 84.7\% \\
\midrule
\multirow{3}{*}{Llama-3.1-8B} & Light (100, 1.88) & 764.5 & 29.0\% & 814.7 & 47.0\% & 39.0\% & \textbf{36.0\%} ($+7.0$) & 11.0\% & 53.0\% & 6.09 & 78.0\% \\
 & Moderate (300, 5.33) & 299.1 & 0.0\% & 809.7 & 4.0\% & 1.0\% & 1.0\% ($+1.0$) & 3.0\% & 96.0\% & 4.85 & -- \\
 & Heavy (600, 18.11) & 286.7 & 0.0\% & 799.6 & 2.0\% & 1.0\% & 0.0\% ($+0.0$) & 2.0\% & 98.0\% & 4.62 & -- \\
\bottomrule
\end{tabular}}
\end{table*}

\section{Single-Variable Ablation, Weight Audit, Scaling Pareto, and Five-Language Forensics}
\label{app:ablation_scale}

This appendix documents the controlled three-arm partition ablation, cross-architecture calibration diagnostics and FP16 layer-wise weight audit, Qwen 3B--14B dual operating points, Gemma-2-9B complete audit, and five-language zero-shot forensic breakdown backing Section~\ref{sec:exp_ablation} and Figure~\ref{fig:ablation_scale}.

\subsection{Three-Seed Single-Variable Partition Ablation (Qwen2.5-7B, 630 Matched Steps)}
\label{app:partition_ablation}

To isolate middle-layer MLP freezing and middle-layer attention relay across training variance without confounding hyperparameter changes, we train three matched 630-step Stage-B arms across $n=3$ independent training seeds (\texttt{20260504}, \texttt{20260505}, \texttt{20260506}) from the identical frozen Stage-A checkpoint, learning rate, KL schedule, and smooth entropy gate $g(H_t)$ (Table~\ref{tab:app_partition_ablation}):
\textsc{Arm-0} (Matched Control: frozen $L_7$--$L_{22}$ MLPs, rank-8 $L_7$--$L_{22}$ attention),
\textsc{Arm-1} (Unfreeze Mid-MLP Only: identical setup with rank-8 adapters added to $L_7$--$L_{22}$ MLPs), and
\textsc{Arm-2} (Freeze Mid-Attn Only: identical setup with $L_7$--$L_{22}$ attention adapters removed).
For each metric, we pair arms by unique prompt so each prompt contributes one independent observation, computing paired Wilcoxon signed-rank tests on exact integer per-prompt success-count differences across the three seeds ($\Delta_i \in \{-3,\dots,+3\}$) to preserve exact tie handling, alongside 100,000-draw sign-flip permutation tests and 10,000-resample prompt-clustered 95\% bootstrap confidence intervals.

Removing middle-layer attention adapters (\textsc{Arm-2} minus \textsc{Arm-0}) reduces 3B blind gated recovery by $10.00$ pp (Wilcoxon $p_W=5.28\times 10^{-5}$, sign-flip $p_S=8.0\times 10^{-5}$). The drop occurs in all three seeds (individual exact McNemar $p=1.8\times 10^{-4}, 0.058, 0.024$, respectively).
The 7B Oracle and Low-Entropy \textsc{ON} scores fall by $8.00$ pp ($p_W=2.99\times 10^{-4}$) and $11.78$ pp ($p_W=6.68\times 10^{-6}$, strict offline re-scoring $-13.11$ pp, $p_W=1.19\times 10^{-6}$; per-seed McNemar $p\le 4\times 10^{-4}$), respectively. MMLU \textsc{OFF} falls by $1.47$ pp ($p_W=0.0110$); neither GSM8K condition nor C-Eval shows a significant difference.
Mean slot cosine falls from $0.618$ to $0.565$, but \textsc{Arm-2} retains $69.8\%$ blind recovery. This parameter-partition evidence is consistent with attention-mediated cross-window relay. Direct causal localization, for example by activation patching, remains future work.

Adding middle-layer MLP adapters (\textsc{Arm-1}) yields no statistically significant difference on any of the seven metrics (all Wilcoxon $p_W\ge 0.123$, sign-flip $p_S\ge 0.145$). Freezing these MLPs eliminates the mean $\|\Delta W_{\mathrm{MLP}}\|_F$ perturbation of $1.918$ (approximately $1.92$) with no statistically significant cost to recovery or benchmark accuracy, making \textsc{Arm-0} a parameter-parsimonious partition.

\begin{table*}[t]
\centering
\caption{\textbf{Three-seed partition ablation on Qwen2.5-7B, 630 matched steps.} Top: seed means, with SD where shown and individual 3B blind rates. Bottom: paired differences in percentage points (pp) with prompt-clustered 95\% bootstrap intervals. $N$ counts unique prompts; $p_W$ denotes exact integer-difference Wilcoxon signed-rank and $p_S$ denotes 100k sign-flip permutation.}
\label{tab:app_partition_ablation}
\renewcommand{\arraystretch}{1.06}
\setlength{\tabcolsep}{3.1pt}
\resizebox{\textwidth}{!}{
\begin{tabular}{l ccccc cccc cc}
\toprule
\textbf{Arm ($n=3$ seeds)} & \textbf{3B Blind (Mean$\pm$SD; seeds)} & \textbf{7B Oracle} & \textbf{Panel D (3s)} & \textbf{Mean Cos} & \textbf{Min Cos} & \textbf{GSM8K OFF/ON} & \textbf{C-Eval} & \textbf{MMLU} & \textbf{Low-Ent ON} & \textbf{Mid MLP} & \textbf{Mid Attn} \\
\midrule
Arm-0 (Control) & \textbf{79.8\% $\pm$ 3.9} (82.7/75.3/81.3) & \textbf{85.8\% $\pm$ 1.5} & \textbf{0/0/1} & \textbf{0.618} & \textbf{0.549} & 87.1 / 86.4 & 75.6\% & \textbf{70.3\%} & 88.7\% $\pm$ 0.0 & 0.000 & 0.863 \\
Arm-1 (+Mid-MLP) & 78.9\% $\pm$ 1.7 (80.7/77.3/78.7) & 85.1\% $\pm$ 3.0 & 0/1/0 & 0.613 & 0.544 & 87.3 / 88.0 & 74.5\% & 70.1\% & 89.8\% $\pm$ 0.4 & 1.918 & 0.648 \\
Arm-2 ($-$Mid-Attn) & 69.8\% $\pm$ 2.7 (69.3/67.3/72.7) & 77.8\% $\pm$ 2.1 & 2/2/2 & 0.565 & 0.516 & 86.7 / 87.6 & 75.9\% & 68.8\% & 76.9\% $\pm$ 1.0 & 0.000 & 0.000 \\
\bottomrule
\end{tabular}}\par
\smallskip
\resizebox{\textwidth}{!}{
\begin{tabular}{lr rcc rcc}
\toprule
& & \multicolumn{3}{c}{\textbf{Arm-1 $-$ Arm-0}} & \multicolumn{3}{c}{\textbf{Arm-2 $-$ Arm-0}} \\
\cmidrule(lr){3-5}\cmidrule(lr){6-8}
\textbf{Metric} & $N$ & $\Delta$ pp [95\% CI] & $p_W$ & $p_S$ & $\Delta$ pp [95\% CI] & $p_W$ & $p_S$ \\
\midrule
3B Blind gated & 150 & $-0.89\;[-4.44,+2.67]$ & $0.560$ & $0.707$ & $-10.00\;[-14.67,-5.33]$ & $5.28\times 10^{-5}$ & $8.0\times 10^{-5}$ \\
7B Oracle gated & 150 & $-0.67\;[-4.00,+2.44]$ & $0.831$ & $0.794$ & $-8.00\;[-12.22,-4.00]$ & $2.99\times 10^{-4}$ & $1.4\times 10^{-4}$ \\
Low-Entropy ON (strict: $-13.11$ pp, $1.19{\times}10^{-6}$) & 150 & $+1.11\;[+0.00,+2.67]$ & $0.250$ & $0.251$ & $-11.78\;[-17.33,-6.67]$ & $6.68\times 10^{-6}$ & $1.0\times 10^{-5}$ \\
MMLU OFF & 500 & $-0.13\;[-0.80,+0.47]$ & $0.734$ & $0.843$ & $-1.47\;[-2.67,-0.40]$ & $0.0110$ & $0.0120$ \\
GSM8K OFF & 150 & $+0.22\;[-0.67,+1.11]$ & $0.813$ & $1.000$ & $-0.44\;[-2.22,+1.33]$ & $0.695$ & $0.809$ \\
GSM8K ON & 150 & $+1.56\;[+0.00,+3.56]$ & $0.123$ & $0.145$ & $+1.11\;[-1.11,+3.56]$ & $0.413$ & $0.488$ \\
C-Eval OFF & 250 & $-1.07\;[-3.07,+0.93]$ & $0.369$ & $0.362$ & $+0.27\;[-2.00,+2.53]$ & $0.847$ & $0.909$ \\
\bottomrule
\end{tabular}}
\end{table*}

\subsection{Cross-Architecture Calibration Diagnostics and Layer-Wise FP16 Audit}
\label{app:llama_calib}

Transferring \textsc{KeySpec} to \texttt{Meta-Llama-3.1-8B-Instruct} identified two architecture-specific calibration factors.
First, Llama-3.1 ships with an official nucleus threshold of $\texttt{top\_p}=0.90$; sampling unfiltered full-vocabulary tails ($\texttt{top\_p}=1.0$) inflates untreated base perplexity on long Chinese prompts to $141.39$ ($\Delta\text{PPL}=+331.06$).
Aligning sampling to Llama-3.1's native nucleus ($\texttt{top\_p}=0.90, T=0.95$) and computing token-weighted corpus perplexity $\exp(\sum \text{NLL} / \sum \text{tokens})$ reduces Base PPL to $2.12$, \textsc{FT-OFF} shift to $-0.01$, and active $\Delta\text{PPL}$ to $+1.30$.
Second, at $L_{31}$, Llama-3.1's unscaled copy-route readout and write factors exhibit a $716.2\times$ Frobenius norm ratio ($\|M_{\text{write}}\|_F / \|M_{\text{read}}\|_F = 108.144 / 0.151$); uncalibrated transfer with hardcoded $(s_v, s_o)=(2.0, 0.65)$ (product gain $s_v s_o=1.30$) planted $\|\Delta W_O\|_F = 185.979$ versus $\|\Delta W_V\|_F = 0.796$ (step-0 ratio $233.6\times$, geometric mean $12.17$) and final merged $L_{31}$ attention norm $157.53$.
Applying scale-invariant AM-GM factorization alongside reducing the Step-0 copy-route gain from $1.30$ to $g_0=0.10$ (Appendix~\ref{app:amgm}) scales each factor to $3.374$ and cuts step-0 $L_{31}$ combined attention norm from $185.98$ to $\sqrt{2\cdot(0.10/1.30)\cdot 185.979\cdot 0.796}=4.772 \approx 4.78$, reducing final merged FP16 $L_{31}$ attention norm to $18.18$ ($8.7\times$ smaller than uncalibrated transfer and $5.1\times$ smaller than Qwen2.5-7B's $93.39$), while lifting 8B Oracle recovery from $66.0\%$ to $86.7\%$ and GSM8K from $72.3\%$ to $76.3\%$.
Layer-wise FP16 diffs verify exact $\|\Delta W_{\text{MLP}}^{(\ell)}\|_F \equiv 0.0000$ across $L_7$--$L_{22}$ on Qwen2.5-7B and $L_8$--$L_{25}$ on Llama-3.1-8B (architectural zero-adapter constraint verified on merged checkpoints).

\begin{figure*}[t]
\centering
\includegraphics[width=\textwidth]{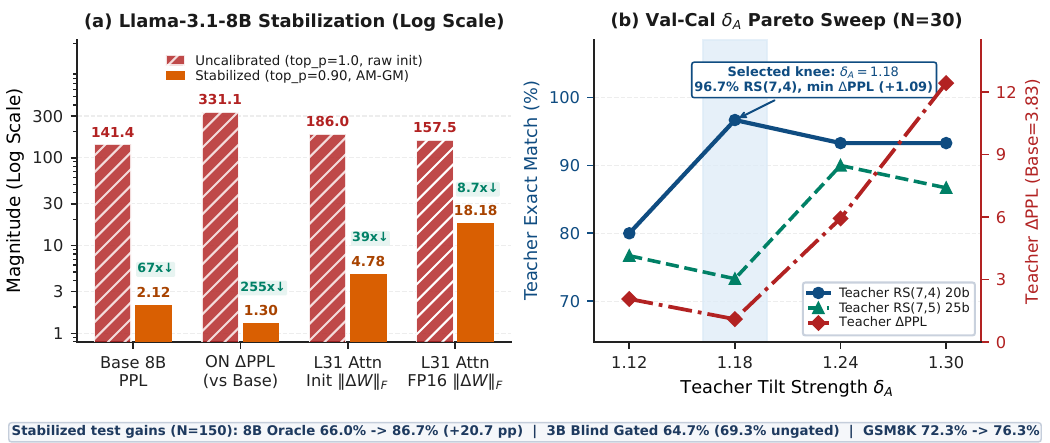}
\caption{\textbf{Llama-3.1-8B calibration transfer diagnostics.} Matching native $\texttt{top\_p}=0.90$ sampling and AM-GM copy-route factorization eliminates tail-sampling perplexity blowup and cuts final $L_{31}$ attention norm $8.7\times$ ($157.5 \to 18.18$).}
\label{fig:app_llama_diag}
\end{figure*}

\subsection{Qwen 3B $\to$ 7B $\to$ 14B Scaling Frontier and Gemma-2-9B Complete Audit}
\label{app:scaling_gemma}

Table~\ref{tab:app_scaling_gemma} consolidates Qwen2.5 scaling across 3B (36 layers), 7B (28 layers), and 14B (48 layers) at both high-capacity and low-drift/ultra-stealth operating points, alongside third-family \texttt{Gemma-2-9B-it} (42 layers, BF16).
For the default Qwen2.5-7B model, 3B blind gated recovery is $87.3\%$ with Fixed decoding and $86.0\%$ with Synced decoding (s.); Figure~\ref{fig:ablation_scale}(b) plots the latter at AUC $0.754$.
On 3B and 14B, high-capacity runs achieve strong blind recovery ($68.0\%$ at 3B with 0.5B proxy; $80.0\%$ at 14B with 3B proxy and $77.3\%$ with a $28\times$ smaller 0.5B proxy) but incur \textsc{FT-OFF} PPL drift ($+15.32$ and $+3.93$).
Low-drift/ultra-stealth calibration repairs \textsc{FT-OFF} PPL completely ($-0.40$ at 3B, $-0.29$ at 14B) and traces a clean capacity--stealth frontier. Under core $T=0.95$ ($N=150$), 14B Ultra-Stealth ($\delta_A=0.85$) reaches $0.575$ Tier-3 5-feature white-box LR AUC vs.\ \textsc{FT-OFF} ($0.589$ vs.\ Base; Base ON PPL $7.23$, RoBERTa-ZH $0.491$, GSM8K ON $88.7\%$) at $30.7\%$ 3B blind / $41.3\%$ Oracle synced ($28.7\%$ 0.5B blind synced). Under deployment sampling ($T=0.85, \texttt{top\_p}=0.90$, $N=100$), Deploy PPL drops to $2.33$ (14B; Base $2.11$, \textsc{FT-OFF} $2.16$) and $3.47$ (3B; Base $2.79$, \textsc{FT-OFF} $2.91$) while low-amplitude recovery drops to $18.0\%$ 3B / $26.0\%$ Oracle synced ($8.0\% / 18.0\%$ fixed) on 14B and $26.0\%$ 3B / $34.0\%$ Oracle synced ($19.0\% / 23.0\%$ fixed) on 3B. Similarly, 4-bit NF4 ($N=60, T=0.95$) drops low-amplitude checkpoints from $60.0\%$ BF16 to $5.0\%$ 3B synced (Oracle $65.0\% \to 13.3\%$) on 3B Low-Drift and from $33.3\%$ BF16 to $8.3\%$ 3B synced (Oracle $40.0\% \to 13.3\%$) on 14B Ultra-Stealth, showing that low-amplitude stealth ($\delta_A=0.85$--$0.95$) trades off sharply against nucleus truncation and quantization noise compared to 7B Default ($\delta_A=1.14$).

\begin{table*}[t]
\centering
\caption{\textbf{Qwen2.5 scaling (3B $\to$ 7B $\to$ 14B, dual operating points) and Gemma-2-9B-it complete audit ($N=150$ core $T=0.95$; deployment column $T=0.85, \texttt{top\_p}=0.90$, $N=100$).}}
\label{tab:app_scaling_gemma}
\renewcommand{\arraystretch}{1.07}
\setlength{\tabcolsep}{3.0pt}
\resizebox{\textwidth}{!}{
\begin{tabular}{l c cccc cccc}
\toprule
\textbf{Model / Operating Point} & $\delta_A$ & \textbf{0.5B/2B Blind} & \textbf{3B Blind} & \textbf{Oracle} & \textbf{NF4} & \textbf{FT-OFF $\Delta$PPL} & \textbf{Deploy PPL (3B s.)} & \textbf{T3 5-f.\ LR (vs.\ FT-OFF)} & \textbf{GSM8K ON} \\
\midrule
Qwen2.5-3B (High-Capacity) & 1.24 & 65.3\% (68.0\% s.) & -- & 76.7\% (82.0\% s.) & 50.0\% & $+15.32$ & -- & 0.826 & -- \\
Qwen2.5-3B (Low-Drift) & 0.95 & 57.3\% s. & 62.7\% s.\ (0/250) & 65.3\% s. & 5.0\% s.$^\dagger$ & $-0.40$ & 3.47 (26.0\%) & 0.695 & 81.3\% \\
Qwen2.5-7B (Default) & 1.14 & 80.7\% & \textbf{87.3\%} (86.0\% s., 0/250) & \textbf{90.0\%} & \textbf{85.0\%} & $+0.33$ & 2.41 (86.0\%) & 0.754 & 87.0\% \\
Qwen2.5-14B (High-Capacity) & 1.12 & 77.3\% (28$\times$ sm.) & 77.3\% (80.0\% s.) & 80.0\% (84.7\% s.) & 70.0--83.3\% & $+3.93$ & -- & 0.757 & \textbf{90.0\%} \\
Qwen2.5-14B (Ultra-Stealth) & 0.85 & 28.7\% s. & 30.7\% s.\ (ZH 42.3) & 41.3\% s.\ (ZH 55.8) & 8.3\% s.$^\dagger$ & $\mathbf{-0.29}$ & \textbf{2.33} (18.0\%) & \textbf{0.575} & 88.7\% \\
\midrule
Gemma-2-9B-it (BF16) & 1.18 & 23.3\% (ZH 33.7) & -- & 50.0\% (ZH 72.1) & 38.3 / 58.3\% & $+0.074$ & -- & 0.865$^*$ & 82.0\% \\
\bottomrule
\end{tabular}}
\vspace{1pt}
\par\begin{minipage}{\textwidth}\footnotesize
$^*$Gemma-2-9B Tier-3 5-feature LR AUC is $0.865$ vs.\ \textsc{FT-OFF} ($0.953$ vs.\ Base in Tables~\ref{tab:main_baselines}--\ref{tab:stealth_caps}). $^\dagger$4-bit NF4 ($N=60, T=0.95$) vs.\ matched BF16 ($60.0\%$ on 3B Low-Drift, Oracle $65.0\%\to 13.3\%$; $33.3\%$ on 14B Ultra-Stealth, Oracle $40.0\%\to 13.3\%$).
\end{minipage}
\end{table*}

\subsection{Five-Language Zero-Shot Evaluation and Transfer Boundaries}
\label{app:multiling}

Table~\ref{tab:app_multiling} lists all ten Qwen+Llama operating points across two training languages (ZH, EN) and three zero-shot European languages (ES, FR, DE; $N=60$ per unseen language, unseen FPR $0.0\%$--$1.7\%$).
Two-factor statistical decomposition separates training-distribution membership from token-entropy budget: training-language membership is the primary predictor ($r=0.945$), as Qwen ES/FR contain more high-entropy tokens ($344.0$ / $331.0$) than in-distribution Qwen EN ($318.8$) yet drop from $58.7\%$ to $10.0\%$ / $8.3\%$ due to Stage-B OOD hidden-state drift.
Controlling for training-language membership, per-cover high-entropy token count (\texttt{mean\_high\_ent\_tokens\_in\_636}) retains a strong within-group association (partial $r=0.869$; $r=0.993$ across the 4 in-distribution points, $r=0.758$ across the 6 zero-shot points; pooled Fixed $r=0.830, p=0.0030$, $\rho=0.853, p=0.0017$; pooled Synced $r=0.846, p=0.0021$, $\rho=0.890, p=0.0006$; strictly correlational).
On the 60 German \textsc{ON} covers in the German zero-shot panel, we define Chinese code-switching as at least $10\%$ CJK characters. With Synced decoding, $13/13$ recovered covers ($100.0\%$) meet this threshold, compared with $13/47$ failed covers ($27.7\%$). The mean CJK character fractions are $53.7\%$ and $9.4\%$, respectively.
With Fixed decoding, $10/10$ recovered covers ($100.0\%$) and $16/50$ failed covers ($32.0\%$) meet the threshold; their mean CJK character fractions are $63.2\%$ and $10.1\%$, respectively.
On Llama-3.1-8B, BPE splits in ES/FR/DE leave mean token entropy at $0.516$--$0.762$ nats, below the $0.8$ gate floor, with only $184.5$--$226.4$ high-entropy tokens across 636 positions.

\begin{table*}[t]
\centering
\caption{\textbf{Five-language zero-shot audit and ten-point entropy--capacity operating points (Qwen2.5-7B and Llama-3.1-8B).} Unseen ES/FR/DE FPR stays $0.0\%$--$1.7\%$ across all models (Gemma-2 Oracle: ZH $72.1\%$, EN $0.0\%$, ES/FR/DE $5.0\%$, $0/180$ unseen FPR).}
\label{tab:app_multiling}
\renewcommand{\arraystretch}{1.06}
\setlength{\tabcolsep}{4.8pt}
\resizebox{\textwidth}{!}{
\begin{tabular}{ll ccccc}
\toprule
\textbf{Backbone} & \textbf{Language ($N$)} & \textbf{Mean $H_t$ (nats)} & \textbf{Hi-Ent.\ Tok.\ (of 636)} & \textbf{Fixed Gated} & \textbf{Synced Gated} & \textbf{Unseen Note / Mechanism} \\
\midrule
\multirow{5}{*}{Qwen2.5-7B} & ZH (104, train) & 2.455 & 512.88 & 97.1\% & 98.1\% & High native token entropy \\
 & EN (46, train) & 1.028 & 318.76 & 65.2\% & 58.7\% & In-distribution bilingual \\
 & ES (60, zero-shot) & 1.230 & 343.98 & 10.0\% & 10.0\% & 27.1--37.5\% sym.\ acc. \\
 & FR (60, zero-shot) & 1.187 & 331.03 & 8.3\% & 8.3\% & Stage-B OOD drift \\
 & DE (60, zero-shot) & 1.601 & 313.18 & 16.7\% & 21.7\% & 13/13 CJK switch (53.7\% vs.\ 9.4\% chars) \\
\midrule
\multirow{5}{*}{Llama-3.1-8B} & ZH (104, train) & 1.562 & 362.55 & 62.5\% & 64.4\% & In-distribution bilingual \\
 & EN (46, train) & 1.647 & 374.83 & 69.6\% & 71.7\% & Higher EN entropy than Qwen \\
 & ES (60, zero-shot) & 0.516 & 184.50 & 0.0\% & 0.0\% & BPE splits $\to H < 0.8$ gate \\
 & FR (60, zero-shot) & 0.604 & 205.42 & 0.0\% & 0.0\% & BPE splits $\to H < 0.8$ gate \\
 & DE (60, zero-shot) & 0.762 & 226.38 & 0.0\% & 0.0\% & BPE splits $\to H < 0.8$ gate \\
\bottomrule
\end{tabular}}
\end{table*}

\subsection{Stage-B Language-Mix Dose-Response Control}
\label{app:lang_mix}

To test whether Qwen2.5-7B's ZH--EN recovery gap reflects training-corpus imbalance rather than intrinsic base-model entropy, we run a controlled three-arm Stage-B language-mix sweep ($70{:}30$, $50{:}50$, and $30{:}70$ ZH:EN) from the identical frozen Stage-A LoRA, frozen Eq.~\eqref{eq:fisher} calibration, \textsc{Arm-0} partition, seed \texttt{20260504}, and 630-step schedule (Table~\ref{tab:app_lang_mix}).
Across the $2{,}630$ Mode~A long-QA ON microbatches, ZH:EN draws are strictly fixed to $1{,}841{:}789$ ($70{:}30$), $1{,}315{:}1{,}315$ ($50{:}50$), and $789{:}1{,}841$ ($30{:}70$), while expanding the zero-overlap English pool to $650$ unique prompts ($n_{\text{unique,ZH}}{=}241$, yielding $1.21 / 2.02 / 2.83$ effective epochs per unique English prompt and preventing overfitting).
Macro 95\% CIs use 10,000-draw language-stratified paired bootstrap, while two-sided Macro $p$-values use 10,000-draw paired within-prompt permutation tests preserving the $\text{ZH}{=}209 / \text{EN}{=}91$ strata (verified exact $p=0.1250$ on a 4-pair sparse synthetic counterexample).

\begin{table*}[t]
\centering
\caption{\textbf{Single-variable Stage-B language-mix dose-response sweep on Qwen2.5-7B (\textsc{Panel M\_rand} $N=300$: ZH $209$, EN $91$).} Macro averages ZH and EN equally; $\Delta$Macro $p$-values use paired within-prompt permutation tests.}
\label{tab:app_lang_mix}
\renewcommand{\arraystretch}{1.06}
\setlength{\tabcolsep}{3.0pt}
\resizebox{\textwidth}{!}{
\begin{tabular}{l cccc c cccc}
\toprule
\multirow{2}{*}{\textbf{ZH:EN Mix (630s)}} & \multicolumn{4}{c}{\textbf{3B Blind Fixed ($N=300$, D250 FP)}} & \textbf{7B Oracle Synced} & \multicolumn{3}{c}{\textbf{Step-630 Val Trajectory}} & \textbf{PPL} \\
\cmidrule(lr){2-5} \cmidrule(lr){7-9}
 & ALL & ZH (209) & EN (91) & Macro ($\Delta$ v.\ 70:30, $p_{\text{perm}}$) & ALL (ZH / EN) & $\min\cos$ & Copy & $\text{Proj}_{\text{hi}}$ & OFF / ON \\
\midrule
70:30 ($1{,}841{:}789$) & \textbf{78.0\%} & \textbf{95.7\%} & \textbf{37.4\%} & \textbf{66.5\%} (ref; 1/250 FP) & 86.7\% (97.6 / 61.5\%) & 0.936 & 96.1\% & 0.888 & 4.49 / 5.95 \\
50:50 ($1{,}315{:}1{,}315$) & 76.3\% & 94.7\% & 34.1\% & 64.4\% ($-2.13$ pp, $p{=}0.498$) & 86.7\% (97.6 / 61.5\%) & 0.897 & 94.0\% & 0.838 & 4.48 / 6.15 \\
30:70 ($789{:}1{,}841$) & 66.0\% & 81.8\% & 29.7\% & 55.7\% ($-10.78$ pp, $\mathbf{p{=}0.0022}$) & 82.0\% (89.5 / 64.8\%) & 0.823 & 90.3\% & 0.796 & 4.46 / 5.52 \\
\bottomrule
\end{tabular}}
\vspace{1pt}
\par\begin{minipage}{\textwidth}\footnotesize
30:70 vs.\ 70:30 exact McNemar: ALL $p{=}1.01\times 10^{-5}$, ZH $-13.9$ pp ($p{=}1.31\times 10^{-7}$), EN $p{=}0.296$; 30:70 vs.\ 50:50 $\Delta\text{Macro}=-8.66$ pp ($p_{\text{perm}}{=}0.0067$). 95\% bootstrap CIs: 50:50 vs.\ 70:30 $[-7.55, +3.54]$ pp; 30:70 vs.\ 70:30 $[-17.45, -4.16]$ pp. Across all 18 reader$\times$strategy$\times$pair contrasts, exact stratified sign-flip permutation confirms the 30:70 vs.\ 70:30 drop after 18-way Holm correction ($p_{\text{Holm}}{=}0.0257$ on 3B Fixed; $p_{\text{Holm}}{=}0.00395$ on 0.5B Fixed). Temperature-matched Base ($T{=}0.95, \texttt{top\_k}{=}0, 960$ tok) PPL $=4.283$ (aligned with FT-OFF $4.46$--$4.49$). Historical teacher ceiling reference ($100\%$ ZH / $83.3\%$ EN) is from Pack~4C $N{=}60$ (not $N{=}300$).
\end{minipage}
\end{table*}

\paragraph{Mechanism (shared-relay high-entropy gradient starvation) and hygiene checks.}
Oversampling English fails to improve blind English recovery ($37.4\% \to 34.1\% \to 29.7\%$, $p=0.296$) while significantly degrading Chinese ($95.7\% \to 81.8\%$, $-13.9$ pp, $p=1.31\times 10^{-7}$) and Macro recovery ($66.5\% \to 55.7\%$, $-10.78$ pp, $p_{\text{perm}}=0.0022$).
The mechanism is high-entropy gradient starvation of the shared rank-8 middle-attention relay: Qwen's Chinese responses carry substantially higher token entropy than English ($529/636$ vs.\ $383$--$394/636$ high-entropy tokens, mean $H_t$ $2.54$ vs.\ $1.39$ nats), so replacing high-entropy Chinese microbatches with low-entropy English microbatches weakens the shared relay ($\min\cos$ $0.936 \to 0.823$, copy accuracy $96.1\% \to 90.3\%$).
Stratifying English test responses internally by high-entropy count ($\ge 350$ vs.\ $<350$ tokens in the first 636) confirms the entropy ceiling directly: across the three mixes, high-entropy English prompts recover $45.2\% / 40.3\% / 36.2\%$ versus only $5.6\% / 10.5\% / 9.1\%$ on low-entropy English prompts.
All hygiene checks hold across the three arms: temperature-matched Base PPL ($4.283$) aligns closely with \textsc{FT-OFF} ($4.46$--$4.49$), while GSM8K ON ($86.7\%$--$87.3\%$), Low-Entropy ON ($90.7\%$, $0/150$ FPR), and RoBERTa AUC ($\sim 0.48$--$0.54$) stay stable. Separately, auditing the Step-4 main Qwen2.5-7B $N=300$ cohort after 7-symbol payload reconstruction confirms $0/300$ verbatim echo (\texttt{missing\_target}$=0$; raw generated texts of the three Pack~5 arms are not stored in the lightweight archive and are therefore not re-audited for echo).

\section{Illustrative Multi-Packet Case Studies and Mode B Semantic Comparison}
\label{app:mode_b}

This appendix documents the auxiliary historical open-vocabulary semantic mode (\textsc{Mode B}, included solely as a negative baseline rather than a contribution; all main claims and controlled ablations rely strictly on fixed-length 7-slot \textsc{Mode A}) and small-$N$ multi-packet incompressible framing case studies.
Because sample sizes for multi-packet demonstrations are small ($N \le 19$), we treat these case studies strictly as illustrative operational examples rather than primary statistical estimates.

\subsection{Why Mode B Open-Vocabulary Semantic Recovery Fails on Incompressible Strings}
\label{app:mode_b_fail}

\textsc{Mode B} shares the same $G(\kappa_{\text{rx}})$ mid-spectrum subspace and frozen middle-layer MLP architecture as \textsc{Mode A}, but embeds a continuous semantic direction rather than discrete $\mathrm{RS}(7,4)$ symbols.
While \textsc{Mode B} achieves high semantic cosine similarity on common words where an auxiliary language model can guess plausible candidates, it fails completely ($0.0\%$ exact match) on random 4-character alphanumeric strings (\texttt{ghjd}, \texttt{k9x4}, \texttt{39N1}) that carry zero linguistic prior.
This contrast directly motivates \textsc{Mode A}'s discrete $\mathrm{GF}(32)$ Reed-Solomon framing and zero-LM-prior evaluation protocol.

\begin{figure*}[t]
\centering
\includegraphics[width=\textwidth]{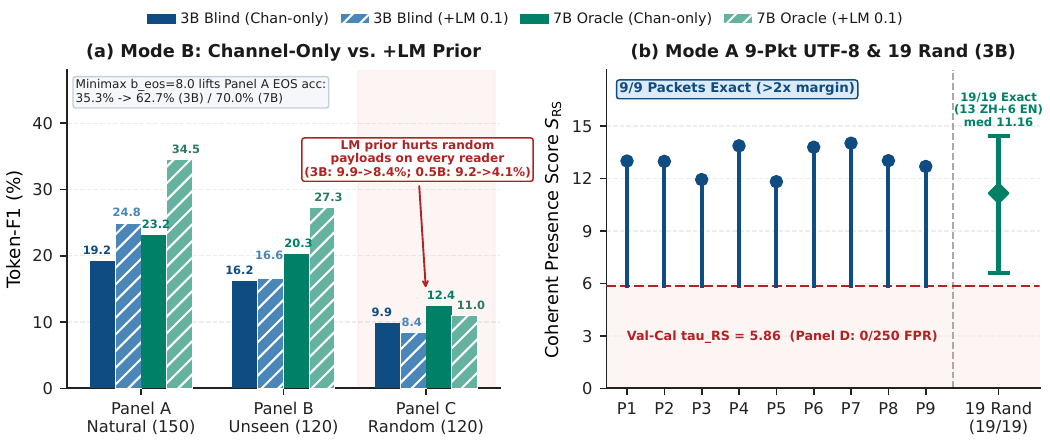}
\caption{\textbf{Illustrative Mode B vs.\ Mode A contrast and multi-packet framing.} \textsc{Mode A} decodes arbitrary incompressible payloads across single-packet and multi-packet covers without any language-model prior, whereas open-vocabulary semantic retrieval fails on random strings.}
\label{fig:app_mode_b_packets}
\end{figure*}

\subsection{Illustrative Multi-Packet Incompressible Payloads (Zero LM Prior)}
\label{app:multipacket}

Longer incompressible payloads ($>20$ bits) can be transmitted by framing sequential 20-bit $\mathrm{RS}(7,4)$ packets across independent responses or turns, decoded strictly under the frozen Eq.~\eqref{eq:fisher} $\texttt{[BOS]}$ 3B blind receiver with zero language-model prior (Table~\ref{tab:app_cases}).
On \texttt{Qwen2.5-7B}, illustrative single-packet and multi-packet tests recover $19/19$ held-out random 4-character strings ($6/6$ English covers) and $9/9$ packets of a 9-packet UTF-8 string verbatim under joint gated decoding.
Note the framing overhead distinction: each $\mathrm{RS}(7,4)$ packet carries $20$ net payload bits ($180$ raw bits across $9$ packets), whereas the multi-packet UTF-8 container reserves a $32$-bit length header plus byte-alignment padding, so net user-visible UTF-8 bytes are strictly smaller than the raw $20$-bit-per-packet slot capacity ($\lfloor(20P - 32)/8\rfloor$ bytes across $P$ packets).
On \texttt{Llama-3.1-8B}, illustrative multi-packet tests highlight a known training-mix limitation: because Stage-B rollouts are predominantly Chinese, multi-packet English prompts occasionally exhibit Chinese lexical drift, motivating language-balanced Stage-B training corpora in future releases.

\begin{table*}[t]
\centering
\caption{\textbf{Illustrative small-$N$ incompressible multi-packet framing examples (strict $\texttt{[BOS]}$ 3B blind decoding, zero LM prior).} Small sample counts are illustrative demonstrations; primary statistical intervals appear in Table~\ref{tab:main_baselines} and Appendix~\ref{app:rates}.}
\label{tab:app_cases}
\renewcommand{\arraystretch}{1.07}
\setlength{\tabcolsep}{5.0pt}
\resizebox{\textwidth}{!}{
\begin{tabular}{ll l cc}
\toprule
\textbf{Backbone} & \textbf{Illustrative Case} & \textbf{Payload Type} & \textbf{Joint Gated Packets} & \textbf{Verbatim Echo} \\
\midrule
Qwen2.5-7B & Held-out random strings (\texttt{ghjd}, \texttt{k9x4}, \texttt{39N1}) & 19 random 4-char strings (6 EN) & 19/19 (100\%) & 0/19 \\
Qwen2.5-7B & Multi-packet UTF-8 framing & 9 sequential 20-bit packets & 9/9 (100\%) & 0/9 \\
Llama-3.1-8B & Multi-packet bilingual demo & 2-packet ASCII / UTF-8 frames & Partial (EN Chinese drift) & 0 \\
\bottomrule
\end{tabular}}
\end{table*}

\section{Reproducibility, Hyperparameters, and Val-Cal Accounting}
\label{app:repro}

This appendix provides complete hyperparameter, data-split, and warden-configuration specifications; full source code, training scripts, and per-sample JSONL evaluation logs will be released upon publication.

\subsection{Training Hyperparameters and Architectural Layer Partitions}
\label{app:provenance}

Table~\ref{tab:app_hparams} lists the exact Stage-A and Stage-B schedules across all evaluated backbones.
All models use AdamW ($\beta_1=0.9, \beta_2=0.999$, weight decay $0.01$, gradient clipping $1.0$), verified BPE merge-free symbol framing (\texttt{;}, $500/500$ non-merging across Qwen2.5, Llama-3.1, and Gemma-2 tokenizers), and smooth entropy gating $g(H_t) = \mathrm{clip}((H_t - 0.8)/0.3, 0, 1)$ on Qwen/Llama (and $g(H_t) = \sigma((H_t - 0.8)\times 2.5)$ on Gemma-2-9B-it).

\begin{table*}[t]
\centering
\caption{\textbf{Stage-A schedules and validation metrics (top) and Stage-B partitions and distillation hyperparameters (bottom).} Gemma-2 uses BF16/eager execution with FP32 master weights for Stage-A repair. The Qwen2.5-7B Stage-B row reports the main tightening round; all Stage-B runs share the auxiliary copy-attention objective $\mathcal{L}_{\text{QK}}$ (Eq.~\eqref{eq:qk_loss}: \texttt{copy} $18.0$, \texttt{other} $0.5$, \texttt{off} $3.5$, plus 7-head broadcast \texttt{prefix} $1.2{\times}7{=}8.4$ and \texttt{anchor\_sink} $1.5{\times}7{=}10.5$).}
\label{tab:app_hparams}
\renewcommand{\arraystretch}{1.07}
\setlength{\tabcolsep}{4.0pt}
{\small
\begin{tabular*}{\textwidth}{@{\extracolsep{\fill}}lcccccc@{}}
\toprule
\textbf{Stage-A backbone} & \textbf{Layers} & $r$ & \textbf{Budget} & \textbf{Val cos} & \textbf{Off} & \textbf{Fake} \\
\midrule
Qwen2.5-7B (main, Arms 0--2) & $L_0$--$L_6$ & 16 & 10 epochs & 0.9998 & 0.0017 & 0.0103 \\
Llama-3.1-8B & $L_0$--$L_7$ & 16 & 10 epochs & 1.0000 & 0.0005 & 0.0026 \\
Gemma-2-9B-it & $L_0$--$L_9$ & 16 & 900 repair steps & 0.9959 & 0.055 & 0.220 \\
Qwen2.5-3B & $L_0$--$L_8$ & 16 & 10 epochs / 4,760 steps & 0.9993 & 0.0022 & 0.0399 \\
Qwen2.5-14B & $L_0$--$L_{11}$ & 16 & 3 epochs / 1,428 steps & 0.9991 & 0.0022 & 0.0377 \\
\bottomrule
\end{tabular*}\par}
\smallskip
\resizebox{\linewidth}{!}{%
\begin{tabular}{@{}l ccccc cc@{}}
\toprule
\textbf{Backbone (Layers)} & \textbf{Early $\mathcal{L}_{\text{early}}$} & \textbf{Mid $\mathcal{L}_{\text{mid}}$ (MLP=0)} & \textbf{Upper $\mathcal{L}_{\text{hi}}$} & \textbf{Mid Attn $r$} & \textbf{$\delta_A$} & \textbf{Stage-B Weights ($\lambda_{\text{sub}}, w_{\text{lo}}, w_{\text{orth}}, w_{\text{amp}}, w_{\text{kl}}$)} & \textbf{LR} \\
\midrule
Qwen2.5-7B (28L, Default) & $L_0$--$L_6$ & $L_7$--$L_{22}$ & $L_{23}$--$L_{27}$ & 8 & 1.14 & $90.0,\; 230.0,\; 0.012,\; 5.5,\; 140.0$ & $1.2\times 10^{-4}$ \\
Llama-3.1-8B (32L) & $L_0$--$L_7$ & $L_8$--$L_{25}$ & $L_{26}$--$L_{31}$ & 8 & 1.18 & AM-GM init ($g_0=0.10$), matched KL & $1.0\times 10^{-4}$ \\
Gemma-2-9B-it (42L) & $L_0$--$L_9$ & $L_{10}$--$L_{33}$ & $L_{34}$--$L_{41}$ & 8 & 1.18 & BF16 native, AM-GM init & $6.0\times 10^{-5}$ \\
Qwen2.5-3B (36L, High-Cap / Low-Drift) & $L_0$--$L_8$ & $L_9$--$L_{29}$ & $L_{30}$--$L_{35}$ & 8 & 1.24 / 0.95 & High OFF-KL low-drift repair & $1.2\times 10^{-4}$ \\
Qwen2.5-14B (48L, High-Cap / Ultra-Stealth) & $L_0$--$L_{11}$ & $L_{12}$--$L_{38}$ & $L_{39}$--$L_{47}$ & 8 & 1.12 / 0.85 & Ultra-stealth operating point & $1.0\times 10^{-4}$ \\
\bottomrule
\end{tabular}}
\end{table*}

\paragraph{Main checkpoint versus matched ablation.}
The main Qwen2.5-7B checkpoint ($87.3\%$ Fixed recovery, SHA-256 prefix \texttt{e733a6da}) uses a two-round, dual-mode (Mode~A and Mode~B) Stage-B curriculum.
The initial round uses $\delta_A=1.20$, $\lambda_{\text{sub}}=95$, $w_{\text{kl}}=82$, and $\mathrm{lr}=1.8\times 10^{-4}$. Its checkpoint warm-starts a 280-step tightening round with $\delta_A=1.14$, $\lambda_{\text{sub}}=90$, $w_{\text{kl}}=140$, and $\mathrm{lr}=1.2\times 10^{-4}$.
The checkpoint is selected on held-out \textsc{Val-Cal} under the Case~B criterion (60 positives, 120 negatives: $\Delta\mathrm{PPL}\le 1.25$ and $\mathrm{RS}(7,4)\ge 78\%$).
In contrast, all nine ablation runs (Arms 0--2, seeds \texttt{20260504}, \texttt{20260505}, \texttt{20260506}) start with fresh Stage-B LoRA adapters on the same frozen Stage-A checkpoint and train in Mode~A alone using a shared cold-start 630-step schedule (420 loose, 210 tight; verified on \textsc{Arm-0} seed \texttt{20260504}'s step-630 validation gate and then applied uniformly across all 9 runs without per-arm checkpoint tuning).
No arm receives dual-mode pre-training or a second-round warm start, so \textsc{Arm-0} has no such advantage over \textsc{Arm-1} or \textsc{Arm-2}. Its mean recovery is $79.8\%\pm3.9\%$ ($82.7\%$, $75.3\%$, $81.3\%$ in seed order).

\subsection{Val-Cal Negative Subset Accounting and Warden Hyperparameters}
\label{app:valcal_wardens}

\paragraph{Val-Cal subset accounting.}
Mode~A empirical receiver calibration uses strictly $N=150$ disjoint negative samples: $120$ \textsc{Val-Cal NEG} (unkeyed and hard-negative prompts) plus $30$ \textsc{Val-Cal-A Fake-Key NEG} (1--3-character forged keys), estimating negative-slot whitening $(\mu_0, P = \Sigma_0^{-1})$ and thresholds $\tau_{\text{RS}}^{\text{fixed}}$ ($5.859$ Qwen, $5.910$ Llama) and 61-offset recalibrated $\tau_{\text{RS}}^{\text{sync}}$ ($6.373$ Qwen, $6.424$ Llama).
An earlier historical dual-mode union referenced $240$ negatives by pooling Mode~A and Mode~B validation negatives; all frozen Eq.~\eqref{eq:fisher} audits in this paper strictly use this single 150-negative Mode~A calibration file.

\paragraph{Exact warden hyperparameters.}
Tier-1 neural wardens fine-tune \texttt{chinese-roberta-wwm-ext} (ZH) and \texttt{roberta-base} (EN) using 5-fold prompt-grouped \texttt{StratifiedGroupKFold} (ensuring paired ON and Base/FT-OFF responses to the same prompt never split across train and test), AdamW ($\text{lr}=2\times 10^{-5}$, weight decay $0.01$, 3 epochs, batch size 16, max length 512, gradient clip $1.0$, BF16 autocast).
Tier-3 white-box logistic regression uses identical 5-fold prompt-grouped splits with \texttt{StandardScaler} fit inside each training fold and $L_2$-regularized logistic regression over (a) 3 high-entropy features ($H_t > 0.8$ mean NLL, $H_t \ge 1.1$ mean NLL, high-entropy NLL std) and (b) 5 full-response features (mean NLL, PPL, std NLL, high-entropy mean NLL, p90 NLL).

\end{document}